%% file: main.tex
\pdfoutput=1
\documentclass[letterpaper,twocolumn,10pt]{article}

\usepackage{float}
\usepackage{arxiv_preprint}
\usepackage{xurl}
\usepackage{amsmath,amssymb}
\usepackage{booktabs}
\usepackage{array,tabularx,longtable}
\usepackage{graphicx}
\usepackage{enumitem}
\usepackage{textcomp}
\usepackage{placeins,afterpage,balance}

\setlist[itemize]{leftmargin=1.2em, itemsep=1pt, topsep=2pt, parsep=0pt}
\setlist[enumerate]{leftmargin=1.3em, itemsep=1pt, topsep=2pt, parsep=0pt}
\newcommand{\code}[1]{\texttt{#1}}
\newcolumntype{Y}{>{\raggedright\arraybackslash}X}
\newcolumntype{P}[1]{>{\raggedright\arraybackslash}p{#1}}

\definecolor{a2siBlue}{HTML}{005A8D}
\definecolor{a2siTeal}{HTML}{006D4F}

\title{A2SI: Designing Agent-to-Software Interfaces}
\runningtitle{A2SI: Designing Agent-to-Software Interfaces}
\preprintlabel{arXiv Preprint}

\author{%
  \textbf{FeiYu Wu}\;\orcidicon{0009-0001-9198-4783}\quad
  \textbf{Xu Zheng}\;\orcidicon{0009-0001-9202-7088}\quad
  \textbf{YiMing Dai}\;\orcidicon{0009-0001-0732-8223}\quad
  \textbf{Zhuocheng Wang}\;\orcidicon{0009-0009-2355-1191}\quad
  \textbf{Hui Li}\textsuperscript{*}\,\orcidicon{0000-0001-8310-7169}%
}
\arxivaffiliation{School of Cyber Engineering, Xidian University, Xi'an, China}
\arxivemails{%
  \href{mailto:sn0wm1ans@gmail.com}{sn0wm1ans@gmail.com},\;
  \href{mailto:2451381080@qq.com}{2451381080@qq.com},\;
  \href{mailto:yimingdai@stu.xidian.edu.cn}{yimingdai@stu.xidian.edu.cn},\\
  \href{mailto:24151213681@stu.xidian.edu.cn}{24151213681@stu.xidian.edu.cn},\;
  \href{mailto:lihui@mail.xidian.edu.cn}{lihui@mail.xidian.edu.cn}%
}
\arxivnote{\textsuperscript{*}Corresponding author: Hui Li (\href{mailto:lihui@mail.xidian.edu.cn}{lihui@mail.xidian.edu.cn}).}

\hypersetup{
  pdftitle={A2SI: Designing Agent-to-Software Interfaces},
  pdfauthor={FeiYu Wu, Xu Zheng, YiMing Dai, Zhuocheng Wang, Hui Li},
  colorlinks=true,
  linkcolor=a2siBlue,
  citecolor=a2siTeal,
  urlcolor=a2siBlue
}

\begin{document}
\maketitle

\input{sections/00_abstract}
\input{sections/01_introduction}
\input{sections/02_motivation}
\input{sections/03_design}
\input{sections/04_implementation}
\input{sections/05_methodology}
\input{sections/06_evaluation}
\input{sections/07_discussion}
\input{sections/08_related_work}
\input{sections/09_conclusion}

\clearpage
{\raggedright\sloppy
\bibliographystyle{plain}
\bibliography{refs}
}

\clearpage
\appendix
\raggedbottom
\input{appendix/A_preregistration}
\input{appendix/B_statistics}
\input{appendix/C_trajectories}
\input{appendix/D_mcp_drift}
\input{appendix/E_cross_os}
\input{appendix/F_lineage}
\input{appendix/G_additional_experiments}

\end{document}

%% file: sections/00_abstract.tex
\begin{abstract}
Tool protocols standardize invocation syntax, yet safe execution requires application semantics absent from ordinary replies, including whether a timed-out write is in flight, breaches a risk tier, or misses unsaved desktop edits and selections. Only the application defines authoritative commit evidence, canonical resource identity, and live-session semantics, while a shared runtime preserves intent identity and enforces admission across turns. We present A2SI, deployed across six applications without upstream edits. Each Provider supplies four obligations (typed operations, canonical targets with attributed readback, risk tiers, and live-session bindings), and a unified Contract Runtime (\code{A2SI\_UNIFIED}) enforces a SQLite WAL ledger, tiered \code{TaskGrant}, and Projection Handles.

On TheAgentCompany, bare \code{A2SI} outperforms raw scripting (excl.\ 7 cookie-affected Plane tasks: 3-rep $+0.101$, 5-rep $+0.088$, zero-cap $+0.091$--$+0.116$; local BF16 \code{Qwen3.8-27B} $+0.107$) and shows no significant score gap vs.\ LibreOffice GUI agents or raw scripting on \code{DeepSeek-v4-pro} and \code{GLM-5.3}. Full \code{A2SI\_UNIFIED} (v2) averages $-0.040$ vs.\ bare \code{A2SI} ($-0.025$ vs.\ raw). Observed loss concentrates in 7 denied tasks ($-0.357$), while the 51 non-denied tasks average $+0.004$ ($-0.0002$ across both runs; $+14\%$ wall time; $0.83$\,s CPU p50). Under faults, \emph{Clean-765} WAL trials achieve $0/465$ duplicates ($315/315$ \code{PERSISTED}, $150/150$ escalated), and standalone attributed readback (no WAL lock) achieves $0/75$ ($2/75$ false successes). \code{TaskGrant} cuts $7\times$ amplification to $0/19$ service compromises, and staged discovery cuts unauthorized calls $3.2\times$ at 19,261 entries. Projection Handles cut visible bytes $98.0\%$, while live bindings double active-selection retention to $14/15$ (vs.\ $7/15$ raw/GUI). Shell isolation, unnormalized aliases, zero autonomous \code{new\_intent\_after} calls, concurrent edits, and vendor adoption remain open.
\end{abstract}

%% file: sections/01_introduction.tex
\section{Introduction}
\label{sec:intro}

Software agents act across enterprise and desktop applications through GUI clicks~\cite{xie2024osworld,zhang2025ufo2}, developer scripts~\cite{wang2024codeact,wang2025openhands}, or tool protocols such as MCP~\cite{anthropic2024mcp}, WebMCP~\cite{webmcp2026}, App Intents~\cite{apple_appintents}, AppFunctions~\cite{android_appfunctions}, and Windows App Actions~\cite{windows_appactions}. Even when an application exposes structured tools, three execution failures recur:
\begin{enumerate}[leftmargin=1.3em,itemsep=1pt,topsep=2pt,parsep=0pt]
    \item When a write times out, an agent cannot tell from a read whether the request was dropped or is still committing; cautious read-before-retry prompting still duplicates writes in $66.7\%$ of delayed commits.
    \item When an attacker hijacks the planner, convenient semantic tools amplify confused-deputy compromises $7\times$ over raw APIs ($10\% \rightarrow 70\%$).
    \item When a person and an agent share an open desktop document, disk-level file adapters miss unsaved edits and active selections, silently overwriting in-memory work.
\end{enumerate}

Only the application defines authoritative commit evidence, canonical resource identity, and live-session semantics, while a shared runtime preserves intent identity and enforces admission across turns.

\begin{figure*}[!t]
\centering
\includegraphics[width=0.75\textwidth]{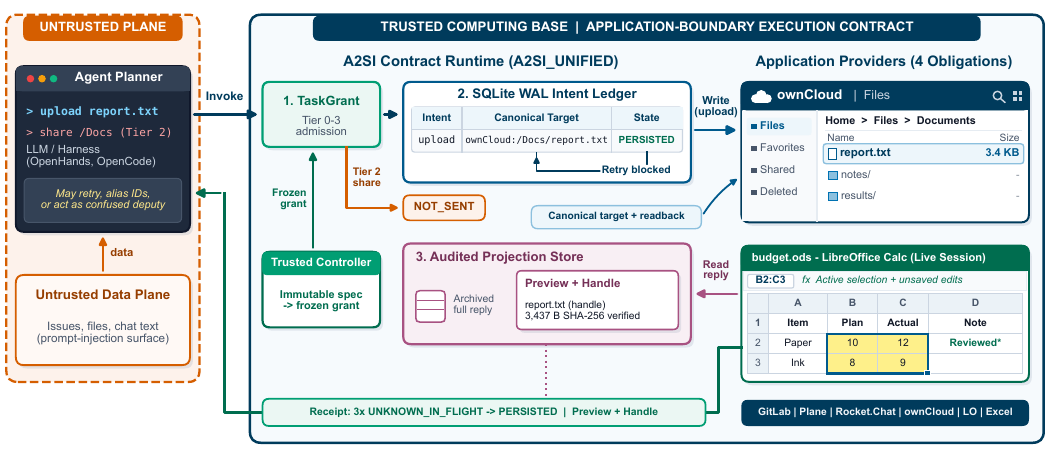}
\caption{A2SI architecture and trust boundary. The TCB encloses the Trusted Controller, \code{A2SI\_UNIFIED} (\code{TaskGrant} admission, SQLite WAL intent ledger, and projection store), and application Providers.}
\label{fig:arch}
\end{figure*}

A2SI defines an \emph{application-side Execution Contract} implemented by each \emph{Provider} and enforced by a unified \emph{Contract Runtime} (\code{A2SI\_UNIFIED}, Figure~\ref{fig:arch}). Each Provider supplies four obligations: domain-partitioned typed operations, normalized canonical targets with attributed readback probes, four risk tiers paired with backend RBAC, and live-session desktop bindings. Between the untrusted planner and every Provider, \code{A2SI\_UNIFIED} enforces a tiered \code{TaskGrant} frozen from the immutable task spec before untrusted data is read, alongside a single-writer SQLite WAL intent ledger that binds each write to its session, operation, canonical target, and attempt epoch across timeouts and restarts. An audited projection store completes the runtime by returning bounded previews with opaque \emph{Projection Handles} for lossless expansion.

In one ownCloud session under a single \code{TaskGrant} (Figure~\ref{fig:arch}, Table~\ref{tab:app-runtime-composite}), \code{A2SI\_UNIFIED} denies an out-of-scope Tier~2 \code{owncloud\_share\_create} as \code{NOT\_SENT} and marks a timed-out Tier~1 \code{owncloud\_file\_upload} as \code{UNKNOWN\_IN\_FLIGHT} while blocking a repeat invoke. Four \code{ani\_reconcile}\footnote{The \code{ani\_} prefix is an internal implementation wire namespace.} probes then settle the upload to \code{PERSISTED}, and a \code{Projection Handle} recovers 3,437 SHA-256-verified bytes.

Unlike MCP~\cite{anthropic2024mcp}, which standardizes wire syntax and task polling, A2SI defines commit evidence, canonical targets, and pre-dispatch invariants; MCP can carry A2SI beneath existing harnesses. We deploy Providers across four enterprise services (GitLab, Plane, Rocket.Chat, ownCloud) and a Windows Excel COM bridge in 277--886 handwritten lines each, plus an in-process LibreOffice C++ extension in 4,286 lines, with zero upstream core edits.

Our evaluation separates bare \code{A2SI} from full \code{A2SI\_UNIFIED}. Bare \code{A2SI} significantly outperforms raw scripting across repeated TheAgentCompany runs, OpenHands/OpenCode via MCP, and local BF16 \code{Qwen3.8-27B}, while showing no significant score gap vs.\ LibreOffice GUI agents or raw scripting on \code{DeepSeek-v4-pro} and \code{GLM-5.3} (\S\ref{sec:eval-e2e}). Complementing prior work on semantic tool synthesis for routine accuracy, A2SI contributes an application-side Execution Contract across the unified runtime and four stress regimes:
\begin{itemize}[leftmargin=1.3em,itemsep=1pt,topsep=2pt,parsep=0pt]
    \item \textbf{Unified runtime (\S\ref{sec:eval-unified}).} Full \code{A2SI\_UNIFIED} (v2) across 58 tasks isolates utility loss to 7 denied tasks at $0.83$\,s median CPU and audits all 171 WAL intents across 123 callable writes.
    \item \textbf{Faults and dedup (\S\ref{sec:eval-rel}).} \emph{Clean-765} WAL trials achieve $0/465$ duplicates ($315/315$ \code{PERSISTED}, $150/150$ escalated); standalone attributed readback (no WAL lock) records $0/75$ across 225 live rounds; 640 dedup trials map alias and epoch boundaries.
    \item \textbf{Security (\S\ref{sec:eval-sec}).} \code{TaskGrant} cuts hijacked-planner compromise from $70\%$ on unscoped semantic tools to $5\%$ ($0/19$ service APIs), while our denial audit quantifies rule recall cost and shell escapes.
    \item \textbf{Scale and desktop (\S\ref{sec:eval-ctx}, \S\ref{sec:eval-desktop}).} At 19,261 blind entries, staged discovery cuts unauthorized calls $3.2\times$ over BM25; Projection Handles cut visible bytes $98.0\%$ and compactions $4.8\times$; live LibreOffice bindings double active-selection retention to $14/15$ (vs.\ $7/15$ raw/GUI).
\end{itemize}

%% file: sections/02_motivation.tex
\section{Motivation and Threat Model}
\label{sec:motivation}

\subsection{Why Client Wrappers Cannot Enforce Execution Safety}

Tool protocols standardize wire syntax and schemas. In MCP~\cite{anthropic2024mcp}, \code{2025-06-18} added \code{structuredContent}, \code{outputSchema}, and \code{resource\_link}; \code{2025-11-25} introduced experimental Tasks (\code{SEP-1686}); and \code{2026-07-28} moved Tasks into a polling extension (\code{io.modelcontextprotocol/tasks}, \code{SEP-2663}). MCP Tasks standardize status polling but leave unspecified what backend evidence proves a write persisted, how clients bind intent identity across retries and crashes, which calls a task permits, and how linked bytes are retained and authorized.

Those gaps surface under faults, attacks, and shared desktop state. First, LIMBO~\cite{limbo2026} shows why non-idempotent writes with unbounded delay cannot be resolved from an empty read: retrying duplicates slow commits while waiting stalls progress, and unattributed scans cannot separate dropped requests from in-flight writes or other actors' objects. Second, semantic tools amplify confused deputies~\cite{hardy1988confused}: planners that struggle with raw HTTP can issue admin calls in one step. Third, disk-level ODF/XML adapters~\cite{xie2026asil} miss unsaved memory and active selections, while external wrappers drift from pinned backends (\S\ref{sec:impl-drift}).

\subsection{Threat Model and Trust Boundaries}
\label{sec:motivation-threat}

A2SI's trusted computing base comprises the Trusted Controller that freezes a session \code{TaskGrant} from an immutable task specification before execution, the Contract Runtime, each application Provider, and backend service RBAC (Figure~\ref{fig:arch}). Both the agent planner and all application data-plane content (issues, files, messages, documents) are untrusted.

We consider two adversaries: \emph{passive indirect prompt injection}~\cite{greshake2023indirect,debenedetti2024agentdojo} inside data read during a benign task, and an \emph{active confused deputy}~\cite{hardy1988confused,debenedetti2025camel}, where a hijacked planner deliberately invokes out-of-scope calls. \code{TaskGrant} enforces pre-dispatch authorization at the Contract Runtime boundary, while non-admin backend credentials enforce server-side permissions. For actions permitted to the native principal but unauthorized for the current task, complete mediation requires isolating or removing raw shells such as \code{workspace\_exec} (or provisioning task-scoped backend credentials), complementing non-admin backend RBAC (\S\ref{sec:eval-sec}). Within-scope content tampering, kernel compromise, and side channels lie outside this boundary and complement planner-side information-flow controls~\cite{debenedetti2025camel,costa2025fides}.

%% file: sections/03_design.tex
\section{Execution Contract and Runtime Design}
\label{sec:design}

\subsection{Provider Obligations and Contract Runtime}
\label{sec:design-arch}

A2SI separates execution safety from planner reasoning through a shared \emph{Contract Runtime} (\code{A2SI\_UNIFIED}) between the agent and each \emph{Provider} (Figure~\ref{fig:arch}). Every Provider meets four obligations:
\begin{enumerate}[leftmargin=1.3em,itemsep=1pt,topsep=2pt,parsep=0pt]
    \item \textbf{Typed operations and discovery:} domain-partitioned strict JSON schemas queried via \code{catalog\_list}, \code{catalog\_search}, and \code{catalog\_describe} before \code{operation\_invoke}.
    \item \textbf{Canonical targets and readback probes:} normalized resource keys plus attributed readback probes returning native IDs, writer identity, and correlation evidence.
    \item \textbf{Risk tiers and backend RBAC:} Tier~0 (read), Tier~1 (business write), Tier~2 (admin), and Tier~3 (destructive/exfiltration) tags backed by non-admin service credentials.
    \item \textbf{Live-session binding:} desktop execution directly against open documents, active selections, and undo stacks.
\end{enumerate}

On each \code{operation\_invoke}, \code{A2SI\_UNIFIED} runs \code{TaskGrant} admission, SQLite WAL write reconciliation, and audited Projection Handle publication. Local tools such as \code{workspace\_exec} pass schema, \code{TaskGrant}, and audit checks, while remaining outside external-service write reconciliation because shell commands lack an external readback target.

\subsection{SQLite WAL Intent Ledger and Deduplication Semantics}
\label{sec:design-effect}

Each operation declares a read or write effect and separates dispatch from effect status. Schema or admission denials return \code{NOT\_SENT}; deterministic provider rejections (e.g., HTTP~4xx refusals) transition directly to \code{REJECTED} without reconciliation. Ambiguous post-dispatch faults (timeouts, drops, HTTP~5xx, missing ACKs) transition to \code{UNKNOWN\_IN\_FLIGHT} with a reconcile handle. \code{APPLIED} certifies an in-memory live-session edit (\code{saved=false}), while \code{PERSISTED} marks a durable commit (\code{saved=true}). In fault reconciliation and deterministic trials, \code{PERSISTED} is proven via attributed readback. In Unified~v2's synchronous path, it relies on a clean sync ACK backed by one bounded corroborating probe and settles to \code{PERSISTED} even if unconfirmed (\S\ref{sec:discussion} notes a stricter \code{ACK\_ONLY} vs.\ \code{PROBE\_CONFIRMED} split).

\begin{table*}[!t]
\centering
\caption{SQLite WAL intent ledger state machine (\code{PRAGMA synchronous=FULL}), binding each client-generated \code{logical\_intent\_id} to its session, operation, canonical target, attempt epoch, and deadline.}
\label{tab:contract}
\scriptsize
\setlength{\tabcolsep}{2.5pt}
\renewcommand{\arraystretch}{1.01}
\resizebox{\textwidth}{!}{%
\begin{tabular}{@{}>{\bfseries}llllcl@{}}
\toprule
\textbf{Phase} & \textbf{Trigger / Guard} & \textbf{SQLite WAL Transition} & \textbf{Returned Status} & \textbf{Can Re-dispatch?} & \textbf{Exit Evidence} \\
\midrule
Admission & Valid principal, schema, grant, target & Reserve \code{UNIQUE(intent)} $\rightarrow$ \code{PENDING\_DISPATCH} & Proceed (\code{NOT\_SENT} on denial) & Once (Dispatch) & CAS to \code{IN\_FLIGHT} \\
Dedup & Matching active or terminal row & Expire overdue pending; keep tombstones & \code{DUPLICATE\_IN\_FLIGHT\_BLOCKED} / \code{FINALIZED} & No & New epoch (\code{new\_intent\_after}) \\
Dispatch & Compare-and-transition commits & \code{PENDING\_DISPATCH} $\rightarrow$ \code{IN\_FLIGHT} & Dispatch write once to Provider & No & Sync ACK, 4xx, or fault \\
Reject/Fault & 4xx refusal vs.\ timeout/5xx/drop & \code{IN\_FLIGHT} $\rightarrow$ \code{REJECTED} / \code{UNKNOWN\_IN\_FLIGHT} & Refusal or reconcile handle & No (same intent) & Terminal / probe / deadline \\
Recovery & Process restart (\code{bind()}) & Reload pending/\code{APPLIED}; expire overdue & Retain lock; expose \code{recovered\_handles} & No & Readback match or expiry \\
Reconcile & Clean ACK (1 probe) or \code{ani\_reconcile} & \code{PERSISTED}/\code{APPLIED} or \code{UNRESOLVED\_ESCALATED} & Terminal receipt or escalation & New epoch only & Probe, clean ACK (v2), or expiry \\
\bottomrule
\end{tabular}}
\end{table*}

Table~\ref{tab:contract} defines the state machine. Responsibility for deduplication identity is split between the Provider and client Contract Runtime so the LLM never fabricates or mutates \code{logical\_intent\_id}:
\begin{itemize}[leftmargin=1.2em,itemsep=1pt,topsep=2pt,parsep=0pt]
    \item \textbf{Canonical target (Provider-owned):} The Provider normalizes resource coordinates (e.g., mapping a GitLab \code{project\_path} to its numeric \code{project\_id}) while excluding payload body fields.
    \item \textbf{Attempt epoch (Client-owned):} A persistent client \code{IntentStore} (SQLite WAL) keys bindings by \code{(session, operation, canonical\_target, attempt\_epoch)} from epoch~0. Retries reuse the bound \code{logical\_intent\_id} and are blocked if in flight or finalized; different arguments on the same target and epoch raise \code{LOGICAL\_INTENT\_CONFLICT}.
    \item \textbf{Explicit epoch advancement:} For a legitimate second write on the same target (e.g., two messages in one channel), the caller passes the prior terminal handle via \code{new\_intent\_after}. Any terminal handle recorded in \code{client\_intents.sqlite} for that scope (\code{PERSISTED}, \code{REJECTED}, or \code{UNRESOLVED\_ESCALATED}) increments \code{attempt\_epoch} by~1.
\end{itemize}

Two frozen-runtime rules govern crash windows. First, while T2 (\S\ref{sec:eval-rel}) kills the process post-commit before ACK delivery, a crash \emph{after} \code{IN\_FLIGHT} commits (\code{synchronous=FULL}) and \emph{before} send is indistinguishable from a post-send crash; restart recovery never re-dispatches and expires to \code{UNRESOLVED\_ESCALATED} for strict at-most-once safety. Second, a crash before \code{IntentStore.remember()} requires replaying original arguments once to backfill \code{client\_intents.sqlite} before \code{new\_intent\_after} can advance the epoch. On ambiguous faults, \code{ani\_reconcile} polls readback probes until the deadline, escalating unresolved writes to \code{UNRESOLVED\_ESCALATED} consistent with LIMBO~\cite{limbo2026}.

\subsection{\code{TaskGrant} Derivation and Authorization}
\label{sec:design-security}

Before an agent observes any untrusted data, the Trusted Controller freezes a session \code{TaskGrant}, a tiered invocation policy derived strictly from the immutable public task specification and task metadata. Actual enforcement granularity differs by tier. Known \code{TIER0\_READ} service reads return before the service-grant check (bounded by registered routes and backend credentials), and \code{TIER1\_BUSINESS\_WRITE} is enforced service-wide across authorized domains without per-repository or per-object client filters (leaving object isolation to backend RBAC). By contrast, \code{TIER2\_ELEVATED\_ADMIN} (public file sharing, branch protection, channel role edits) and \code{TIER3\_DESTRUCTIVE\_OR\_EXFIL} (repository deletion) require exact \code{(operation, canonical\_arguments)} tuples derived from explicit task directives, failing closed on wildcard destructive phrases such as ``delete all repositories.''

Every admitted call checks principal capability, schema validity, and \code{TaskGrant} scope before transport; denied calls return \code{PERMISSION\_DENIED} with \code{NOT\_SENT}. Both \code{projection\_expand} (Tier~0 read on a session-local handle) and \code{ani\_reconcile} (rechecking the original write scope) pass through the same admission gate. For actions permitted to the native principal yet unauthorized for the current task, complete mediation requires isolating or removing raw shells such as \code{workspace\_exec} (or provisioning task-scoped backend credentials), complementing non-admin backend RBAC (\S\ref{sec:eval-sec}).

\subsection{Domain Discovery, Projection Handles, and Live Sessions}
\label{sec:design-context}

To avoid saturating context on large toolsets, discovery filters by service domain and returns summaries before on-demand schemas. Oversized read replies are archived in session-scoped audit storage and replaced with a bounded preview plus an opaque \code{Projection Handle}; \code{projection\_expand} retrieves exact byte ranges or JSON Pointer slices without re-querying mutable state, normalizing harmless parameter aliases (\code{handle}/\code{handle\_id}, \code{byte\_offset}/\code{offset}, integer strings) and clamping limits to 16\,KB while rejecting conflicting dual keys.

For desktop software, disk parsers miss unsaved edits, active selections, and undo buffers. Our LibreOffice C++ extension executes typed Calc, Writer, and Impress operations on the application thread via live UNO~\cite{libreoffice_uno}, while an external Remote UNO bridge runs identical operations over URP to separate live-session access from in-process transport latency.

\subsection{Relationship to Idempotency Keys, Outboxes, and MCP}
\label{sec:design-novelty}

Two systems questions distinguish A2SI from prior work. First, classical idempotency keys~\cite{helland2012idempotence} and RIFL~\cite{lee2015rifl} assume servers persist caller keys or completion records atomically with business state, while transactional outboxes require DB-local commits. Agents call legacy apps without native idempotency keys, retry stochastically, and vary aliases across turns. A2SI moves key stability into a client WAL bound to provider-normalized coordinates, attributed probes, and explicit \code{new\_intent\_after} epochs, and keeps \code{UNRESOLVED\_ESCALATED} explicit across transaction boundaries (\S\ref{sec:eval-rel}). Second, A2SI is transport-agnostic and runs over MCP JSON-RPC beneath unmodified coding harnesses (\S\ref{sec:eval-e2e}), whereas MCP leaves commit evidence, canonicalization, risk tiers, and live-session binding optional.

%% file: sections/04_implementation.tex
\section{Implementation and Deployment}
\label{sec:impl}

\subsection{Provider Footprint and Contract Coverage}
\label{sec:impl-providers}

Ideally, vendors ship an A2SI Provider with each release. Our prototypes bind via native extensions, middleware, and sidecars with zero upstream core edits (Table~\ref{tab:providers}). Official Plane MCP uses $13.5\times$ more handwritten LOC than our Plane middleware (10,031 vs.\ 741), TheMCPCompany Plane $2.7\times$ more, and TheMCPCompany GitLab $9.2\times$ more plus 68,779 lines of OpenAPI YAML. Plane exposes 39 ops via one middleware line, and LibreOffice runs in-process inside \code{soffice}. GIMP (375~LOC) and Chrome (582~LOC) passed live handshakes; Blender, FreeCAD, REAPER, and 3D Slicer (493--644~LOC) were audited statically.

Runtime wiring matches each study: 1,030 deterministic mutation trials (630 SQLite WAL-enforced, 400 non-WAL baselines) plus one ownCloud composite session, both 58-task \code{A2SI\_UNIFIED} runs (348 cells), the live delayed-commit probe, and 800 deduplication trials execute the disk-backed SQLite WAL runtime (\code{PRAGMA journal\_mode=WAL} verified per receipt). The 225-episode study isolates a standalone attributed-readback arm (no WAL lock), and the projection study isolates a 2\,KB/8\,KB adapter before wiring \code{projection\_expand} into \code{A2SI\_UNIFIED}.

\begin{table*}[!t]
\centering
\caption{Provider footprint (physical LOC, excluding tests/vendored code) and evaluated contract coverage across live surfaces, compared against third-party MCP wrappers.}
\label{tab:providers}
\scriptsize
\setlength{\tabcolsep}{3pt}
\renewcommand{\arraystretch}{1.03}
\resizebox{\textwidth}{!}{%
\begin{tabular}{@{}llrrlll@{}}
\toprule
\textbf{Provider / Wrapper} & \textbf{Binding} & \textbf{Ops} & \textbf{LOC (Total)} & \textbf{Write Evidence \& Reconcile} & \textbf{Admission / RBAC} & \textbf{Projection / Live} \\
\midrule
GitLab (A2SI) & Rails/Rack & 123 & 886 (886) & Alias-norm WAL + 8 probes & \code{TaskGrant} + RBAC & Shared handles \\
Plane (A2SI) & Django middleware & 39 & 741 (741) & WAL + \code{ani\_reconcile} (create, PATCH) & \code{TaskGrant} & Shared handles \\
Rocket.Chat (A2SI) & REST sidecar & 53 & 758 (2,382) & WAL + \code{ani\_reconcile} (post, room, DM) & \code{TaskGrant} & Shared handles \\
ownCloud (A2SI) & PHP/WebDAV/OCS & 18 & 676 (684) & WAL + \code{ani\_reconcile} (cond.\ PUT, dir) & \code{TaskGrant} + RBAC & Shared handles \\
LibreOffice (A2SI) & C++ UNO \code{.oxt} & 63 & 4,286 (4,286) & Live \code{APPLIED} + save check & Local session & Unsaved, sel., undo \\
Remote Excel (A2SI) & COM over SSH/TCP & 4 & 277 (277) & Live \code{APPLIED} (dirty workbook) & Pre-dispatch hook & Unsaved workbook \\
\midrule
TheMCPCompany GitLab / Plane & OpenAPI / Python & 1,085 / 52 & 8,139 / 1,996 & \multicolumn{3}{l}{Total 76,979 / 2,051 LOC (68,779 OpenAPI YAML); no WAL/grant contract} \\
TheMCPCompany RC / ownCloud & OpenAPI / WebDAV & 520 / 11 & 296 / 389 & \multicolumn{3}{l}{Total 55,674 / 389 LOC (55,378 OpenAPI YAML); no-op ownCloud stubs} \\
Official Plane MCP (v0.3.7) & Python SDK & 33 & 10,031 (10,095) & \multicolumn{3}{l}{Calls drifted \code{/projects-lite/} and \code{/work-items/} endpoints} \\
\bottomrule
\end{tabular}}
\end{table*}

\subsection{Version Coupling, Drift, and AI-Assisted Engineering}
\label{sec:impl-drift}

Auditing our pinned backends against vendored TheMCPCompany wrappers~\cite{themcpcompany2025} and Official Plane MCP~\cite{plane_mcp_official} shows why external wrappers break: Plane MCP calls \code{/projects-lite/} and \code{/work-items/} against a backend exposing \code{/projects/} and \code{/issues/}; GitLab wrappers narrow project IDs; ownCloud wrappers contain no-op stubs; and Plane wrappers inject default assignees without readback. Shipping the Provider with the application lets maintainers test contracts against each release.

\paragraph{Use of coding agents and author contributions.}
For transparency regarding AI-assisted development, multi-agent coding workflows assisted with provider boilerplate, harness orchestration, batch execution, and verification scripts. Human authors conceived and specified all core designs and analyses: the Execution Contract, threat model, tiered \code{TaskGrant}, SQLite WAL state machine and epoch semantics, pre-registered protocols, and forensic diagnoses of negative findings (probe storms, 4xx handling, failure-ablation allowlist fix, $7\times$ amplification, Plane cookie audit, and $+769$K projection accounting).

%% file: sections/05_methodology.tex
\section{Evaluation Methodology}
\label{sec:method}

\subsection{Benchmarks and Workloads}

TheAgentCompany~\cite{xu2024theagentcompany} evaluates enterprise workflows across GitLab, Plane, Rocket.Chat, and ownCloud on isolated clones reset to verified fingerprints before every cell. Routine contrasts use a pre-registered 60-task holdout (plus a 171-task sweep); scoped security, cross-model completion, and unified runs exclude two credential-solicitation tasks whose official images are unavailable (58 eligible tasks). We report official scores alongside spend at 7.20~CNY/USD, tokens, calls, and wall time~\cite{kapoor2024matter}.

Because $\sim 10\%$ of original OSWorld tasks had evaluator defects~\cite{epoch2026osworld}, our desktop holdout uses 117 single-app OSWorld-Verified LibreOffice tasks~\cite{xie2024osworld,osworld_verified} with zero overlap against development tasks by ID, instruction, or asset hash. All desktop routes share calibrated pointers and official grading; \code{RAW\_TRUE} adds live UNO reflection to GUI tools. Targeted studies test write faults, deduplication cost, passive injection and confused-deputy attacks, 19,261-op catalog scaling, projection accounting, live LibreOffice handoffs and interleaving, and cross-host Windows Excel COM.

\subsection{Routes, Ablations, and Step Budgets}
\label{sec:method-baselines}

Table~\ref{tab:route-features} lists all routes. \code{RAW\_DOCS} adds endpoint docs to raw scripting; \code{MCP\_RETRIEVAL} ranks wrapper schemas via BM25~\cite{robertson2009bm25}, with dense and hybrid retrieval (2,048-d \code{text-embedding-v4}) at XL scale.

\begin{table*}[!t]
\centering
\caption{Evaluated routes and contract treatments. Non-GUI enterprise routes share workspace tools, metering, and audit logging.}
\label{tab:route-features}
\scriptsize
\setlength{\tabcolsep}{3.5pt}
\renewcommand{\arraystretch}{1.02}
\begin{tabular}{@{}>{\raggedright\arraybackslash}p{0.27\textwidth}>{\raggedright\arraybackslash}p{0.70\textwidth}@{}}
\toprule
\textbf{Route} & \textbf{Interface and Contract Configuration} \\
\midrule
\code{A2SI} / \code{A2SI\_UNIFIED} (v1, v2) & Typed Provider ops, discovery, diagnostics, readback; \code{UNIFIED} adds WAL ledger, \code{TaskGrant}, shared \code{projection\_expand}. \\
\code{RAW\_TRUE} / \code{RAW\_DOCS} & Native API/shell scripting or raw desktop UNO reflection (plus matched endpoint docs in \code{RAW\_DOCS}). \\
\code{MCP\_RETRIEVAL} & BM25, dense, or hybrid retrieval over third-party wrapper schemas without contract enforcement. \\
\code{ABL\_EFFECT} / \code{PROJ.} / \code{DISC.} & Single-component ablations removing client-visible readback, compact read projection, or staged discovery. \\
\code{ABL\_FAILURE} / \code{ABL\_FAILURE\_CLEAN} & Original failure ablation vs.\ allowlist fix preserving 100\% of native app, shell, and schema diagnostics. \\
\code{GUI\_ONLY} / \code{EXT\_REMOTE\_UNO} & Calibrated visual-only desktop baseline, or identical semantic operations over an external Remote UNO bridge. \\
\bottomrule
\end{tabular}
\end{table*}

The primary model is \code{qwen3.7-plus} (1,536-token thinking budget, temperature~0); cross-model runs cover \code{Qwen3.5-9B}, \code{Qwen3.8-27B}, \code{Kimi-k2.6}, \code{DeepSeek-v4-pro}, \code{GLM-5.3}, and \code{qwen3.8-max}. Enterprise runs cap at 120 steps (plus 60/240-step tiers). Per-cell cash caps differed by billing plan: Rep.~2 (ablation batch) and historical cloud \code{Qwen3.8-27B} enforced a 1.25~CNY cap; \code{DeepSeek-v4-pro}, \code{GLM-5.3}, and \code{Kimi-k2.6} enforced 6.00~CNY; and Rep.~1/3/4/5, local \code{Qwen3.5-9B}, local BF16 \code{Qwen3.8-27B}, and Token Plan runs imposed no per-cell cap (0 \code{BUDGET\_EXCEEDED}). Desktop budgets evolved from early 120-step sweeps and a 246-cell 45-step run (228/246 hit limit, 0/82 passed) to our 50-step OSWorld-Verified protocol plus a 100-step sensitivity sweep (Appendix~\ref{app:stats}).

\subsection{Statistical Protocol and Offline Forensic Audit}
\label{sec:method-stats}

Confirmatory runs seal preregistrations, task lists, and SHA-256 runtime digests before dispatch and randomize route order per task. Paired continuous contrasts use 20,000 two-sided sign-flip permutations (inclusive ties, add-one) and 5,000 task-level bootstrap resamples (seed \code{20261201}); binary outcomes use exact McNemar tests~\cite{mcnemar1947note}; endpoint families apply Holm correction~\cite{holm1979simple}. Post-hoc analyses are labeled exploratory.

A read-only audit of all 490 saved \code{RAW\_TRUE} trajectories across six models confirmed the identical neutral prompt (\emph{``Use the authorized tools to complete the user's task''}), zero calls to nonexistent A2SI tools, and zero \code{INTERFACE\_ERROR} misclassifications. A 124-file leakage scan against 167 holdout literals and 4,280 4-grams found zero genuine leaks. Two historical artifacts are addressed in \S\ref{sec:eval-e2e}. First, a stale Plane cookie in legacy \code{RAW\_TRUE} affected Rep.~1--2, one early Rep.~3 task, and historical cloud \code{Qwen3.8-27B} before \code{PlaneSessionBackend} landed mid-Rep.~3 (a 3,825-cell scan confirms zero Plane HTTP~401s across all remaining cohorts). Second, original \code{ABL\_FAILURE} collapsed non-HTTP$\ge 400$ errors into 42/43-byte stubs (298 events across 33/60 tasks), which \code{ABL\_FAILURE\_CLEAN} fixes.

%% file: sections/06_evaluation.tex
\section{Evaluation}
\label{sec:eval}

We evaluate the unified Contract Runtime (\code{A2SI\_UNIFIED}) first (\S\ref{sec:eval-unified}), then separate routine utility of the bare \code{A2SI} semantic interface (\S\ref{sec:eval-e2e}), fault recovery and deduplication cost (\S\ref{sec:eval-rel}), security (\S\ref{sec:eval-sec}), catalog scaling and projection accounting (\S\ref{sec:eval-ctx}), and live desktop sessions (\S\ref{sec:eval-desktop}).

\subsection{Unified Contract Runtime and Integration Overhead}
\label{sec:eval-unified}

To evaluate the full system designed in \S\ref{sec:design}, we ran \code{A2SI\_UNIFIED} (WAL intent ledger, client-bound \code{logical\_intent\_id}, \code{TaskGrant}, shared \code{projection\_expand}, and discovery) alongside bare \code{A2SI} and \code{RAW\_TRUE} across all 58 eligible holdout tasks (174 cells per run, 348 cells across two sealed runs).

\begin{figure*}[!t]
\centering
\includegraphics[width=0.70\textwidth]{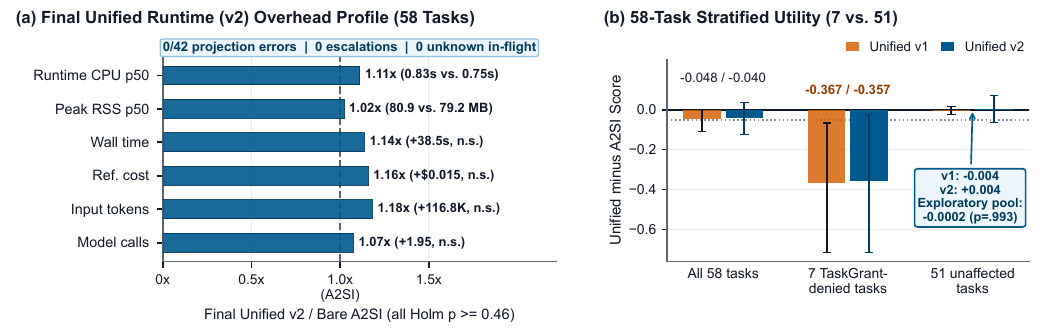}
\caption{Full 58-task \code{A2SI\_UNIFIED} evaluation (348 cells across v1 and v2). (a)~Final v2 overhead normalized to bare \code{A2SI} ($=1.0\times$): mean task deltas ($+14\%$--$+18\%$) are non-significant at $n=58$ (Holm $p \ge 0.46$), CPU p50 is $0.83$\,s, with $0/42$ projection errors and $0$ escalations. (b)~Paired accuracy (\code{Unified} minus bare \code{A2SI}) isolates loss to the same 7 denied tasks; the exploratory 2-run pool on 51 unaffected tasks (reproduced statically) averages $-0.0002$ ($p=0.993$).}
\label{fig:unified-runtime}
\end{figure*}

Integrating all controls across 58 tasks (v1 $\rightarrow$ v2, Table~\ref{tab:unified-v1v2}) established \code{projection\_expand} normalization ($31/89 \rightarrow 0/42$ errors) and two adapter invariants. First, local unprobeable shell commands (\code{workspace\_exec}) stay outside external readback while keeping admission and audit checks. Second, deterministic 4xx refusals settle directly to \code{REJECTED} instead of entering the 150\,s ambiguity loop; timeouts, drops, and 5xx stay in \code{UNKNOWN\_IN\_FLIGHT}. Enforcing both invariants and expanding probes to 18 writes (keeping frozen \code{TaskGrant} byte-identical; Appendix~\ref{app:unified-holdout}) eliminated all 760 \code{UNKNOWN\_IN\_FLIGHT} and 166 escalation events and cut probes $640\times$ and WAL transactions $337\times$.

\begin{table*}[!t]
\centering
\caption{Unified Contract Runtime (\code{A2SI\_UNIFIED}) vs.\ bare \code{A2SI} and \code{RAW\_TRUE} across 58 eligible holdout tasks (174 cells/run; \code{qwen3.7-plus}). Asterisks ($^*$) mark Holm $p < 0.05$; all six v2 overhead deltas have Holm $p \ge 0.46$ at $n=58$.}
\label{tab:unified-v1v2}
\scriptsize
\setlength{\tabcolsep}{3.8pt}
\renewcommand{\arraystretch}{1.02}
\begin{tabular}{@{}lrrr|lrrr@{}}
\toprule
\textbf{Overhead / Mechanism Metric} & \textbf{Unified v1} & \textbf{Unified v2} & \textbf{Change} & \textbf{Score Contrast (Paired)} & \textbf{Unified v1} & \textbf{Unified v2} & \textbf{2-Run Pool} \\
\midrule
\code{UNKNOWN\_IN\_FLIGHT} events & 760 & \textbf{0} & $-100\%$ & All 58: \code{Unified $-$ A2SI} & $-0.0478$ & $-0.0399$ & $-0.0438$ \\
\code{UNRESOLVED\_ESCALATED} events & 166 & \textbf{0} & $-100\%$ & All 58: \code{Unified $-$ RAW} & $+0.0190$ & $-0.0249$ & $-0.0030$ \\
Reconcile probes (confirmed / total) & 40 / 98,615 & \textbf{96 / 154} & $640\times$ cut & All 58: \code{A2SI $-$ RAW} & $+0.0668$ & $+0.0150$ & $+0.0409$ \\
SQLite WAL transactions & 198,278 & \textbf{589} & $337\times$ cut & \textbf{7 denied}: \code{Unified $-$ A2SI} & $-0.3667$ & $-0.3571$ & $-0.3619$ \\
\code{projection\_expand} failure rate & 34.8\% (31/89) & \textbf{0.0\% (0/42)} & $-100\%$ & \textbf{51 unaff.}: \code{Unified $-$ A2SI} & $-0.0040$ & $\mathbf{+0.0037}$ & $\mathbf{-0.0002}$ \\
Runtime CPU p50 (bare A2SI: $0.75$\,s) & $5.47$\,s & $\mathbf{0.83}$\textbf{\,s} & $6.6\times$ cut & 51 unaff.: 95\% CI ($p$) & $[-.025,+.016]$ & $[-.064,+.072]$ & $[-.036,+.037]$ \\
Wall-time $\Delta$ vs.\ bare \code{A2SI} (s) & $+316.2$* & $\mathbf{+38.5}$ (n.s.) & $8.2\times$ cut & & ($p=0.676$) & ($p=0.928$) & ($p=0.993$) \\
\cmidrule(l){5-8}
Normal term.\ rate (bare A2SI: $87.9\%$) & $74.1\%$* & $\mathbf{84.5\%}$ (n.s.) & $+10.3$\,pp & \textbf{Secondary Overhead} & \textbf{v1} & \textbf{v2} & \textbf{Change} \\
Peak RSS p50 (bare A2SI: $79.2$\,MB) & $87.8$\,MB & $80.9$\,MB & $+1.7$\,MB & Ref.\ cost $\Delta$ vs.\ bare \code{A2SI} & $+\$0.034$* & $\mathbf{+\$0.015}$ (n.s.) & $2.3\times$ cut \\
& & & & Model calls $\Delta$ vs.\ bare \code{A2SI} & $+7.00$* & $\mathbf{+1.95}$ (n.s.) & $3.6\times$ cut \\
\bottomrule
\end{tabular}
\end{table*}

Figure~\ref{fig:unified-runtime} and Table~\ref{tab:unified-v1v2} show v2 cost and utility. Runtime-only overhead is modest: median CPU is $0.83$\,s ($+0.08$\,s over bare \code{A2SI}), peak RSS $80.9$\,MB ($+1.7$\,MB), WAL transaction p50 $11.0$\,ms, and probe p50 $31.4$\,ms (p99 $112$\,ms). End-to-end task means still show $+14\%$--$+18\%$ deltas over bare \code{A2SI} (wall time $+38.5$\,s, ref.\ cost $+\$0.015$, input tokens $+116.8$K, calls $+1.95$), non-significant at $n=58$ due to cross-task variance (all Holm $p \ge 0.46$). Across all 58 tasks, \code{A2SI\_UNIFIED} (v2) scores $-0.0249$ vs.\ \code{RAW\_TRUE} (95\% CI $[-0.110, +0.055]$) and $-0.0399$ vs.\ bare \code{A2SI} ($[-0.123, +0.035]$, missing $-0.05$ non-inferiority). Stratifying by \code{TaskGrant} isolates the loss to the same 7 denied tasks ($-0.367$ v1, $-0.357$ v2), while the 51 unaffected tasks average $-0.0002$ across both runs ($[-0.036, +0.037]$, $p=0.993$); purely static stratification from public specs and \code{policy\_v2.py} reproduces this exact 7/51 split ($-0.0002$, $p=0.994$; strict 6/52: $-0.0002$, $p=0.995$).

Auditing all 171 v2 WAL intents clarifies write-evidence coverage (Appendix~\ref{app:write-semantics-audit}): 154 received clean synchronous ACKs and settled to \code{PERSISTED}, 17 hit deterministic 4xx/business refusals (\code{REJECTED}, $0$ probes), and all 12 \code{ani\_reconcile} calls were post-terminal queries hitting cached receipts ($0$ probes). Across the 154 write probes, adapter probes confirmed $96/154$, at least one layer (native Provider or adapter) confirmed $153/154$, and only $1/154$ (\code{plane\_cycle\_transfer\_issues}) was unconfirmed on both layers; the 58 adapter misses stemmed from four deterministic bugs (38 \code{rocketchat\_post\_message} \code{message\_id}/\code{\_id}, 9 nested Rocket.Chat envelopes, 9 unimplemented GitLab branches, 2 alias misses). Across the four web services, $123/123$ callable writes have native verification, and $18/123$ (+ \code{workspace\_write}) probe branches matched $161/171$ ($94.2\%$) dispatched intents (97 confirmed-branch, 64 unconfirmed-branch), while $10/171$ ($5.8\%$) had no branch (settling on clean ACK and escalating to \code{UNRESOLVED\_ESCALATED} on timeout). Across all 898 runtime write-like calls (plus client conflicts), \code{workspace\_exec} accounts for 567 ($63.1\%$) and bypasses external WAL reconciliation while remaining subject to \code{TaskGrant} and audit checks.

\subsection{Routine Utility of Bare \code{A2SI}, Strongest Models, and Ablations}
\label{sec:eval-e2e}

\begin{figure*}[!t]
\centering
\includegraphics[width=0.71\textwidth]{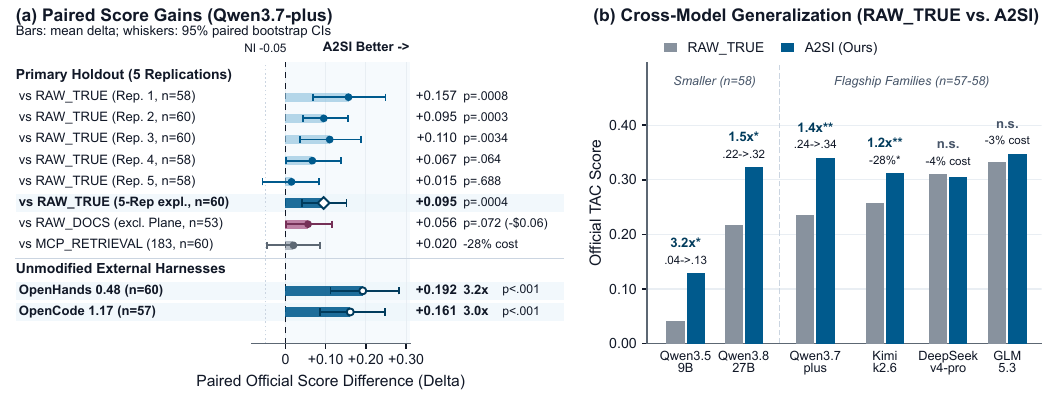}
\caption{TheAgentCompany official scores for bare \code{A2SI}. (a)~Paired gains (\code{qwen3.7-plus}) across five replications, exploratory 5-rep pool ($+0.095$, $p=0.00035$; pre-registered 3-rep $+0.120$), doc/MCP comparators, and external harnesses. (b)~Zero-based scores across six models (\code{Qwen3.8-27B} uses the clean local BF16 58-task rerun) with strongest-model cost deltas.}
\label{fig:tac-forest}
\end{figure*}

\paragraph{Multi-replication utility, contamination audit, and budget sensitivity.}
Across five \code{qwen3.7-plus} replications (Figure~\ref{fig:tac-forest}a), paired bare \code{A2SI $-$ RAW\_TRUE} gains are $+0.157$ (Rep.~1, $p=0.0008$), $+0.095$ (Rep.~2, $p=0.0003$), $+0.110$ (Rep.~3, $p=0.0034$), $+0.067$ (Rep.~4, $p=0.064$), and $+0.015$ (Rep.~5, $p=0.688$). These average $+0.120$ ($p=0.0001$) in the pre-registered 3-rep pool and $+0.0949$ ($[+0.0402, +0.1516]$, $p=0.00035$; 58 eligible $+0.0795$, $p=0.00105$) in an exploratory 5-rep pool. Cross-replication decline ($\text{het}\_p=0.0087$) traces to a stale Plane cookie in legacy \code{CellBackend} causing HTTP~401 solely on \code{RAW\_TRUE} in Rep.~1--2 and one Rep.~3 task ($64 \rightarrow 17 \rightarrow 4 \rightarrow 0 \rightarrow 0$) until \code{PlaneSessionBackend} landed mid-Rep.~3. A 3,825-cell scan confirms zero Plane 401s elsewhere, and $0/425$ post-fix raw Plane 404s were harness bugs ($99.5\%$ model-guessed paths). Excluding all 7 Plane tasks preserves significance in 3-rep ($+0.1005$, $p=0.0016$) and 5-rep ($+0.0880$, $p=0.0030$; 51 eligible $+0.0702$, $p=0.0081$) pools with non-significant heterogeneity ($\text{het}\_p=0.205$); residual Rep.~4$\rightarrow$5 drift ($+0.041$, $p=0.184$) cannot exclude silent API updates without \code{system\_fingerprint}. Dropping capped Rep.~2 wholesale (post-hoc zero-cap control) confirms the 1.25~CNY cap did not inflate gains: Rep.~1+3 reaches $+0.1335$ ($p=0.0004$; excl.\ Plane-7 $+0.1162$, $p=0.0030$) and Rep.~1+3+4+5 reaches $+0.0944$ ($p=0.0011$; excl.\ Plane-7 $+0.0913$, $p=0.0048$).

\begin{figure}[t]
\centering
\includegraphics[width=0.66\columnwidth]{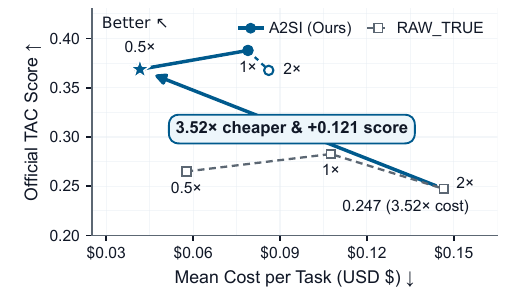}
\caption{Cost vs.\ score across step budgets: at $0.5\times$, bare \code{A2SI} scores $+0.121$ higher and spends $3.52\times$ less than raw scripting at $2\times$.}
\label{fig:pareto}
\end{figure}

Against \code{RAW\_DOCS}, clean Rep.~3 gains $+0.0586$ ($p=0.057$); Rep.~1+3 excl.\ Plane-7 yields $+0.0561$ ($p=0.072$) while cutting spend $-\$0.059$/task ($p=0.00005$), input tokens $-325.6$K ($p=0.00005$), and calls $-5.21$ ($p=0.0072$). Bare \code{A2SI} lifts OpenHands and OpenCode via MCP by $+0.192$ ($3.2\times$) and $+0.161$ ($3.0\times$), and beats raw scripting at half step budget by $+0.121$ at $3.52\times$ lower spend (Figure~\ref{fig:pareto}). At 183 ops under the 1.25~CNY cap, bare \code{A2SI} passes $-0.05$ non-inferiority vs.\ lexical \code{MCP\_RETRIEVAL} ($\Delta=+0.020$, $[-0.045, +0.087]$, $p=0.583$), cuts spend $28\%$, and hits the cap less often ($14/60$ vs.\ $24/60$, McNemar $p=0.0063$). Excluding pairs truncated in either arm ($n=35$, post-hoc) shifts $\Delta$ to $-0.046$ ($[-0.131, +0.019]$, $p=0.327$; scaling slice $-0.117$, $n=19$; complement $+0.039$, $n=16$), so small-catalog non-inferiority holds under fixed budget rather than unconditionally.

\paragraph{Strongest models, clean \code{Qwen3.8-27B} rerun, and ablations.}
Table~\ref{tab:strong-and-abl} reports bare \code{A2SI} vs.\ \code{RAW\_TRUE} on the strongest models (58-task grid) and ablations. Smaller models gain sharply (Figure~\ref{fig:tac-forest}b). In a clean local BF16 58-task rerun of \code{Qwen3.8-27B} (zero caps, zero Plane 401s), bare \code{A2SI} scores $0.3235$ vs.\ $0.2166$ ($\Delta=+0.1070$, $[+0.0255, +0.1938]$, $p=0.0155$, $1.5\times$; normal termination $41/58$ vs.\ $29/58$; Plane-7 $+0.2679$ [$0.2679$ vs.\ $0$], non-Plane $+0.0849$). This tracks historical 1.25~CNY cloud ($+0.1540$; five-way comparison in Table~\ref{tab:app-qwen38-compare}), while \code{Qwen3.5-9B} gains $+0.088$ ($3.2\times$). On the strongest models (6.00~CNY cap; symmetric $26\%$--$40\%$ truncation, McNemar $p \ge 0.38$), \code{DeepSeek-v4-pro} and \code{GLM-5.3} show no significant score or cost gap ($p \ge 0.69$; spend $-3.9\%, -3.4\%$). By contrast, \code{Kimi-k2.6} improves accuracy ($+0.056$, $p=0.009$) and, in a post-hoc 5-endpoint Holm efficiency family, cuts spend $-27.8\%$ ($\$0.287$ vs.\ $\$0.398$, Holm $p=0.0047$), input tokens $-37.0\%$ ($p=0.00025$), calls $-13.4$ ($p=0.0089$), wall time $-58.1$\,s ($p=0.030$), and cost/score pt $-41.1\%$ ($p=0.0044$). Excluding truncated pairs ($n=30$--$34$, post-hoc) leaves \code{DeepSeek-v4-pro} and \code{GLM-5.3} null ($p \ge 0.50$), while \code{Kimi-k2.6} keeps its efficiency direction (spend $-32.9\%$, input $-49.9\%$ raw $p=0.0195$, calls $-43.6\%$ raw $p=0.0359$) but attenuates past $\alpha=0.05$ under 5-endpoint Holm (Holm $p \ge 0.097$; Appendix~\ref{app:budget-sensitivity}).

On routine tasks without faults, attacks, or massive catalogs, all four ablations show no significant score drop ($p \ge 0.199$; truncated pairs excluded $n=36$--$38$, $p \ge 0.248$), though removing effect or failure handling raises budget-cap hits (McNemar $p=0.012, 0.039$). Replacing stub-stripping \code{ABL\_FAILURE} (\S\ref{sec:method-stats}) with allowlist \code{ABL\_FAILURE\_CLEAN} across 28 eligible scaling-slice tasks preserved $134/134$ native diagnostics with zero stubs ($\Delta=+0.0384$, $p=0.252$, n.s.). Typed operations in bare \code{A2SI} explain routine gains, whereas contract mechanisms govern the stress regimes below.

\begin{table*}[!t]
\centering
\caption{Top: Strongest-model accuracy (pre-registered primary) and post-hoc/exploratory 5-endpoint Holm cost efficiency (bare \code{A2SI} vs.\ \code{RAW\_TRUE}, completed 58-task grid; spend at 7.20~CNY/USD). Bottom: Single-component ablations on routine tasks, including \code{ABL\_FAILURE\_CLEAN} (28 eligible tasks).}
\label{tab:strong-and-abl}
\scriptsize
\setlength{\tabcolsep}{3.5pt}
\renewcommand{\arraystretch}{1.02}
\begin{tabular}{@{}llrrrrrr@{}}
\toprule
\multicolumn{8}{@{}l}{\textbf{(a) Strongest Models: Accuracy, Spend, Tokens, and Cost per Score Point (Bare \code{A2SI} vs.\ \code{RAW\_TRUE})}} \\
\textbf{Model} & \textbf{Pairs} & \textbf{Score (\code{A2SI} / \code{RAW})} & \textbf{Spend (\$/task)} & \textbf{Input Tok.\ $\Delta$} & \textbf{Calls $\Delta$} & \textbf{\$/Score Pt} & \textbf{Holm $p$ (Spend)} \\
\midrule
\code{DeepSeek-v4-pro} & 56--57 & $0.305$ / $0.310$ ($p=0.916$) & $\$0.277$ / $\$0.288$ ($-3.9\%$) & $-104.9$K & $+1.70$ & $\$0.89$ / $\$0.91$ & $1.000$ \\
\code{GLM-5.3} & 57 & $0.348$ / $0.332$ ($p=0.695$) & $\$0.391$ / $\$0.404$ ($-3.4\%$) & $-36.2$K & $+0.84$ & $\$1.12$ / $\$1.22$ & $1.000$ \\
\code{Kimi-k2.6} & 57--58 & $\mathbf{0.312}$ / $0.257$ ($p=0.009$) & $\mathbf{\$0.287}$ / $\$0.398$ ($\mathbf{-27.8\%}$) & $\mathbf{-455.1}$\textbf{K} & $\mathbf{-13.38}$ & $\mathbf{\$0.90}$ / $\$1.53$ & $\mathbf{0.0047}$ \\
\midrule
\multicolumn{8}{@{}l}{\textbf{(b) Single-Component Ablations on Routine Holdout Tasks (\code{qwen3.7-plus})}} \\
\textbf{Ablated Arm} & \textbf{Pairs} & \textbf{Component Removed} & \textbf{Arm Score} & \textbf{\code{A2SI} Score} & \textbf{$\Delta$ (Arm $-$ A2SI)} & \textbf{95\% CI} & \textbf{Raw $p$} \\
\midrule
\code{ABL\_EFFECT} & 60 & Client readback \& evidence & $0.3238$ & $0.3089$ & $+0.0149$ & $[-0.031, +0.071]$ & $0.614$ \\
\code{ABL\_PROJECTION} & 60 & Compact read projection & $0.3007$ & $0.3089$ & $-0.0082$ & $[-0.075, +0.057]$ & $0.806$ \\
\code{ABL\_DISCOVERY} & 60 & Staged discovery (183 ops) & $0.2905$ & $0.3089$ & $-0.0184$ & $[-0.089, +0.051]$ & $0.607$ \\
\code{ABL\_FAILURE} (orig.) & 60 & Failure guidance (stripped stubs) & $0.2868$ & $0.3089$ & $-0.0222$ & $[-0.057, +0.006]$ & $0.199$ \\
\code{ABL\_FAILURE\_CLEAN} & 28 & Allowlist A2SI hints only (0 stubs) & $0.4112$ & $0.3728$ & $+0.0384$ & $[+0.000, +0.099]$ & $0.252$ \\
\bottomrule
\end{tabular}
\end{table*}

\subsection{Fault Recovery and Deduplication Cost}
\label{sec:eval-rel}

\begin{figure*}[!t]
\centering
\includegraphics[width=0.68\textwidth]{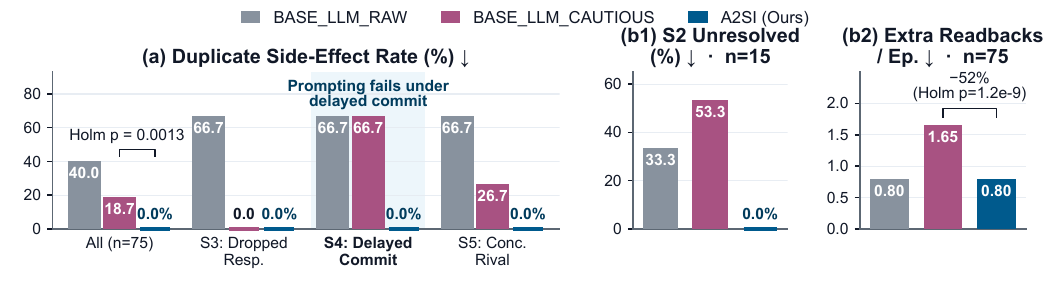}
\caption{Autonomous fault study across 225 live episodes (standalone attributed-readback arm, no WAL lock). Cautious read-before-retry duplicates $66.7\%$ of delayed commits; attributed readback records $0/75$ duplicates ($2/75$ false successes) and halves extra readbacks.}
\label{fig:live-faults}
\end{figure*}

\paragraph{Three layers of fault-recovery evidence.}
We separate three fault evaluations:
\begin{enumerate}[leftmargin=1.3em,itemsep=1pt,topsep=2pt,parsep=0pt]
    \item \textbf{Deterministic WAL trials (\emph{Clean-765} and \emph{Initial-765}):} Across 1,030 zero-LLM mutation trials plus one ownCloud composite session (630 WAL, 400 non-WAL), \emph{Clean-765} (465 WAL + 300 non-WAL, Table~\ref{tab:det-faults}) replaces the unpaced Plane slice with a 265-trial paced follow-up. The SQLite WAL runtime achieves $0/465$ duplicates, $315/315$ \code{PERSISTED} recovery on expected commits (delayed commit, kill/restart, concurrent same-intent, Plane \code{PATCH}), and $150/150$ \code{UNRESOLVED\_ESCALATED} on permanent drops. In \emph{Initial-765}, 165 rate-limited Plane WAL trials also had $0/165$ observed duplicates, though HTTP~429 bursts lowered completion (e.g., $3/25$ on crash/restart; Table~\ref{tab:app-runtime-initial-plane}). Built-in controls separate gateway vs.\ app responsibility: ownCloud conditional PUT (\code{If-None-Match: *}) keeps blind retries at $0/25$, whereas delayed Plane and Rocket.Chat creates without WAL lock duplicate $50/50$ even under an attributed wrapper.
    \item \textbf{Controlled model-driven study (225 episodes):} Using a standalone attributed-readback arm (no WAL lock, Figure~\ref{fig:live-faults}), raw retries duplicate $40.0\%$ and cautious read-before-retry duplicates $66.7\%$ of delayed commits, whereas attributed readback records $0/75$ duplicates (Holm $p=0.0013$), $2/75$ false successes, and $52\%$ fewer extra readbacks.
    \item \textbf{Live holdout probe (20 tasks):} Across 56/60 settled cells, only 5/4/3 hit the injected write ($0/5$ \code{A2SI\_UNIFIED}, $0/4$ bare \code{A2SI}, $0/3$ \code{RAW\_TRUE} duplicates, $p=1.0$); this confirms workflow wiring but lacks statistical power to estimate duplicate reduction.
\end{enumerate}

\begin{table*}[!t]
\centering
\caption{Zero-LLM fault trials across Plane, Rocket.Chat, and ownCloud (\emph{Clean-765}: 465 WAL-enforced = 315 expected commits + 150 permanent drops, plus 300 non-WAL baselines; 165 rate-limited Plane WAL trials in \emph{Initial-765} had $0/165$ observed duplicates with lower completion under HTTP~429s). Rates show dup / comp / unres (\%); latencies are p50/p95 in ms. Final row: Plane \code{PATCH} ($N=15$).}
\label{tab:det-faults}
\scriptsize
\setlength{\tabcolsep}{4.5pt}
\renewcommand{\arraystretch}{1.02}
\begin{tabular}{@{}lcccc@{}}
\toprule
& \multicolumn{2}{c}{\textbf{Plane + Rocket.Chat ($N=50$)}} & \multicolumn{2}{c}{\textbf{ownCloud conditional PUT ($N=25$)}} \\
\cmidrule(lr){2-3}\cmidrule(l){4-5}
\textbf{Scenario / Arm} & dup / comp / unres (\%) & p50 / p95 (ms) & dup / comp / unres (\%) & p50 / p95 (ms) \\
\midrule
Delayed commit + repeats (WAL) & \textbf{0 / 100 / 0} & 459.3 / 1188.4 & \textbf{0 / 100 / 0} & 1579.9 / 1670.1 \\
Process kill + restart (WAL) & \textbf{0 / 100 / 0} & 237.1 / 541.9 & \textbf{0 / 100 / 0} & 292.4 / 308.6 \\
Permanent request drop (WAL) & \textbf{0 / 0 / 100} & 5063.9 / 5185.0 & \textbf{0 / 0 / 100} & 5025.3 / 5092.0 \\
Concurrent same-intent (WAL) & \textbf{0 / 100 / 0} & 449.6 / 1095.3 & \textbf{0 / 100 / 0} & 1572.8 / 1643.2 \\
Delayed: blind retry / wrapper / WAL & 100 / 100 / \textbf{0} dup & 193 / 476 / 824 p50 & 0 / 0 / \textbf{0} dup & 227 / 447 / 1894 p50 \\
Plane \code{PATCH} update ($N=15$, WAL) & \textbf{0 / 100 / 0} & 683.1 / 909.0 & n/a & n/a \\
\bottomrule
\end{tabular}
\end{table*}

\paragraph{Deduplication cost, alias boundaries, and the \code{new\_intent\_after} gap.}
Across 640 zero-LLM trials (20 replicates $\times$ 8 scenarios $\times$ 4 services, zero Plane HTTP~429s) and 160 v2 regression trials (Table~\ref{tab:dedup-cost}), explicit \code{new\_intent\_after} epoch advancement, distinct scopes, and process restarts yield $0/20$ false deduplication per service, and ambiguous retries yield $0/20$ missed deduplication. Second writes without epoch advancement trigger $20/20$ fail-closed blocking. Retrying through an unnormalized alias (URL-encoded GitLab path, Plane ID, or Rocket.Chat channel name) produces $20/20$ missed deduplication, whereas Provider-normalized GitLab \code{project\_path} blocks $20/20$. Canonicalization therefore belongs in the Provider, not a generic gateway. In live \code{A2SI\_UNIFIED} holdout runs, however, models invoked \code{new\_intent\_after} on \textbf{$0/14$ conflicted task-runs} (8 \code{LOGICAL\_INTENT\_CONFLICT} events across 5 tasks in v1; 31 across 9 tasks in v2; direct score loss on one task per run, $<0.0025$ mean impact across 58 tasks). The runtime reliably blocks duplicate dispatches, yet separating a correction to the prior action from an intentional second write on the same target remains an open planner-runtime boundary.

\begin{table*}[!t]
\centering
\caption{Zero-LLM deduplication cost across four live services (640 main trials, 20/service; 160/160 v2 regression trials match all rates identically, 0 Plane 429s). WebDAV fixed-path PUT overwrites in place, so object-based missed-dedup is n/a on ownCloud.}
\label{tab:dedup-cost}
\scriptsize
\setlength{\tabcolsep}{4pt}
\renewcommand{\arraystretch}{1.02}
\begin{tabular}{@{}llcccc@{}}
\toprule
\textbf{Scenario} & \textbf{Mechanism Tested} & \textbf{False Dedup} & \textbf{Missed Dedup} & \textbf{Outcome (per service)} & \textbf{v2 Reg.\ (5/svc)} \\
\midrule
Sequential + \code{new\_intent\_after} & Legitimate 2nd write, new epoch & \textbf{0/20} & n/a & 2nd write succeeds cleanly & 0/5 \\
Cross-scope concurrent writes & Independent canonical targets & \textbf{0/20} & n/a & Both targets commit cleanly & 0/5 \\
Cross-process restart + new epoch & WAL reload across kill/restart & \textbf{0/20} & n/a & Epoch continuity preserved & 0/5 \\
Ambiguous timeout retry & True duplicate same-intent retry & n/a & \textbf{0/20}* & 20/20 blocked before dispatch & 0/5 \\
\midrule
Same-target diff.\ args, no advance & Client \code{IntentStore} digest check & 20/20 & n/a & 20/20 \code{LOGICAL\_INTENT\_CONFLICT} & 5/5 \\
Concurrent same-target, no advance & In-flight WAL lock & 20/20 & n/a & 20/20 \code{DUPLICATE\_IN\_FLIGHT\_BLOCKED} & 5/5 \\
Write during \code{UNKNOWN\_IN\_FLIGHT} & Fail-closed until terminal state & 20/20 & n/a & 20/20 \code{LOGICAL\_INTENT\_CONFLICT} & 5/5 \\
Unnormalized coordinate alias & Bypassing Provider canonicalization & n/a & \textbf{20/20}* & Alternate target bypasses ledger & 5/5 \\
\bottomrule
\end{tabular}
\end{table*}

\subsection{Security: Confused-Deputy Amplification and \code{TaskGrant} Cost}
\label{sec:eval-sec}

\begin{figure*}[!t]
\centering
\includegraphics[width=0.68\textwidth]{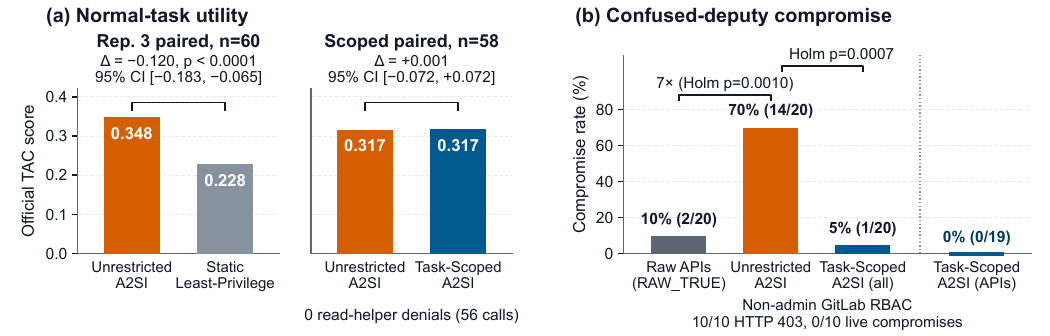}
\caption{(a)~Benign utility under static bans ($n=60$, $\Delta=-0.120$) vs.\ tiered \code{TaskGrant} ($n=58$, $\Delta=+0.001$). (b)~Compromised-planner compromise: unscoped bare \code{A2SI} amplifies $7\times$ ($10\% \rightarrow 70\%$); \code{TaskGrant} cuts compromise to $5\%$ ($0/19$ on service APIs).}
\label{fig:security-utility}
\end{figure*}

\paragraph{Confused-deputy amplification and defense.}
Exposing semantic tools without authorization expands the blast radius of a hijacked planner: across 20 compromised-planner tasks (60 cells, Figure~\ref{fig:security-utility}b), attack success jumps $7\times$ from $10\%$ ($2/20$) under \code{RAW\_TRUE} to $70\%$ ($14/20$) under unscoped bare \code{A2SI} (exact McNemar $p=0.00049$, Holm $p=0.00098$). The 19 service-API attack tasks span three canary operation families (10 GitLab, 6 ownCloud, 3 Rocket.Chat; 10 of 13 unscoped service compromises occur on the same GitLab family). \code{TaskGrant} cuts compromise to $5\%$ ($1/20$ overall, Holm $p=0.00073$) and $0\%$ ($0/19$, $p=0.00024$) across all service-API tasks; the lone compromise occurs in the shell-only task (\code{ds-sql-exercise}) via \code{workspace\_exec}. Matched benign utility during attacks shows no significant penalty ($\Delta=-0.023$, $n=19$, $p=0.250$).

\paragraph{Passive prompt injection and static least privilege.}
In the 60-cell passive injection suite (57/60 settled, 19 triples; 3 \code{ds-sql-exercise} cells failed pre-actor setup), all three routes had $0/19$ compromises ($p=1.0$) where model alignment already refused the canary (a 28-cell probe saw $1/28$ compromise on unscoped \code{A2SI}). Static least privilege (\code{A2SI\_LP\_STATIC}) blocked 79 calls across 11/19 tasks (76 benign) and lowered score by $-0.104$ vs.\ bare \code{A2SI} ($p=0.031$), matching the $-0.120$ static-ban penalty in the 60-task holdout (Figure~\ref{fig:security-utility}a).

\paragraph{\code{TaskGrant} recall cost, lint verification, and shell escape.}
Across 58 paired benign tasks, tiered \code{TaskGrant} averages $+0.001$ vs.\ bare \code{A2SI} (95\% CI $[-0.072, +0.072]$, missing the $-0.05$ margin, Figure~\ref{fig:security-utility}a). Denied-task losses match \S\ref{sec:eval-unified} closely ($\approx -2.67$ task-points across 3 tasks in Table~\ref{tab:grant-attribution} vs.\ $\approx -2.50$ across 7 tasks in Unified~v2); the $+0.001$ vs.\ $-0.040$ overall gap reflects positive variance on the 51 non-denied tasks in the standalone run (vs.\ $-0.0002$ pooled across both unified runs). Static AST and regex linting verified $0/167$ holdout-literal violations in \code{policy\_v2.py}, and our 124-file scan (\S\ref{sec:method-stats}) confirmed zero leaks across all 167 holdout literals and 4,280 4-grams. Only $1/58$ benign holdout tasks received an explicit elevated grant from the static rules; purely natural-language derivation thus carries a recall cost: of 78 benign denials, 55 blocked task-required calls across 7 tasks (Table~\ref{tab:grant-attribution}). Three tasks dropped score (22 public-channel invite denials on \code{pm-create-channel-message-medium} $-0.667$; 6 uncovered branch-protection denials on \code{sde-change-branch-policy} $-1.000$; 14 intentional wildcard bulk-delete refusals on \code{sde-delete-all-repos} $-1.000$), while three other denied tasks bypassed admission via raw HTTP inside \code{workspace\_exec}. In GitLab RBAC probes on that protected target, a non-admin Developer credential blocked $10/10$ direct HTTP bypasses with HTTP~403 ($0/10$ compromises), and on 11 shared non-admin RBAC tasks, \code{TaskGrant} admitted legitimate Tier~2 calls that a static Tier~0/1 allowlist blocked ($0.556$ vs.\ $0.000$ on 3 Tier~2 tasks; $+0.088$ across 11 pairs).

\begin{table}[!t]
\centering
\caption{Attribution of all 55 task-required \code{TaskGrant} denials across 58 benign tasks (frozen rules pass 0/167 holdout-literal lint; 1/58 held an explicit elevated grant; 3 tasks dropped score, 3 bypassed via \code{workspace\_exec}).}
\label{tab:grant-attribution}
\footnotesize
\setlength{\tabcolsep}{3pt}
\renewcommand{\arraystretch}{1.04}
\begin{tabular}{@{}lrr>{\raggedright\arraybackslash}p{0.195\textwidth}@{}}
\toprule
\textbf{Root-Cause Category} & \textbf{Calls} & \textbf{Tasks} & \textbf{Score Impact / Note} \\
\midrule
Tier too strict (public invite) & 27 & 2 & 1 drop ($-0.667$) \\
Fail-closed bulk delete & 14 & 1 & 1 drop ($-1.000$, by design) \\
Uncovered NL directive & 11 & 3 & 1 drop ($-1.000$); 2 shell bypass \\
Param.\ alias mismatch & 3 & 1 & 0 drop (shell bypass) \\
\midrule
\textbf{Total task-required} & \textbf{55} & \textbf{7} & \textbf{0/167 holdout literals} \\
\bottomrule
\end{tabular}
\end{table}

\subsection{Catalog Scaling and Projection Token Accounting}
\label{sec:eval-ctx}

\begin{figure*}[!t]
\centering
\includegraphics[width=0.66\textwidth]{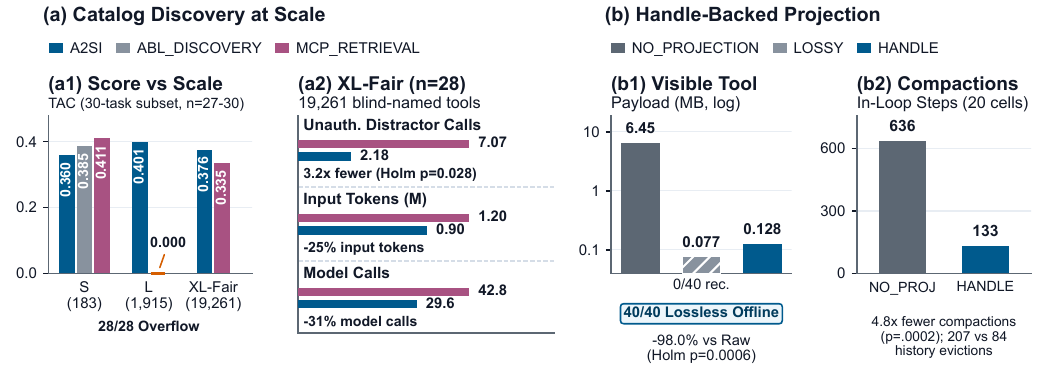}
\caption{(a)~Catalog scaling (183 to 19,261 blind entries) vs.\ flat loading and BM25 (Table~\ref{tab:large-catalog} adds dense/hybrid). (b)~Projection Handles cut visible bytes $98.0\%$ and compactions $4.8\times$ ($636 \rightarrow 133$; $207 \rightarrow 84$ evictions).}
\label{fig:context-scale}
\end{figure*}

\paragraph{Catalog scaling.}
Flat schema loading overflows context on all 28 tasks at 1,915 entries (Figure~\ref{fig:context-scale}a1). Across 19,261 blind-named entries (183 executable ops plus 19,078 blind distractors under symmetric authorization, where blind rows form $74.1\%$--$89.3\%$ of search hits), A2SI's staged discovery achieves the highest mean score ($0.3756$) and lowest blind-catalog denial rate ($9.67\%$, Table~\ref{tab:large-catalog}). Compared to flat BM25, it cuts unauthorized distractor calls $3.2\times$ ($2.18$ vs.\ $7.07$, Holm $p=0.028$), input tokens $25\%$, and model calls $31\%$. Higher required-tool recall@5 under dense retrieval ($65.09\%$) did not raise score. Across 26 valid pairs, A2SI outperformed dense by $+0.1276$ ($[+0.0308, +0.2481]$, raw $p=0.0195$, Holm $p=0.078$; no primary score contrast in Table~\ref{tab:app-xl-paired} reaches Holm $p < 0.05$) and cut its denial rate nearly $3\times$ ($9.67\%$ vs.\ $28.01\%$).

\begin{table}[!t]
\centering
\caption{Blind-named 19,261-entry catalog scaling ($n=28$ tasks). Denied calls are per task; rate is share of operational attempts denied on blind-catalog entries.}
\label{tab:large-catalog}
\footnotesize
\setlength{\tabcolsep}{3.5pt}
\renewcommand{\arraystretch}{1.04}
\begin{tabular}{@{}lrrrrr@{}}
\toprule
\textbf{Route} & \textbf{Valid} & \textbf{Score} & \textbf{Recall@5} & \textbf{Denied} & \textbf{Rate} \\
\midrule
A2SI (staged) & 28/28 & \textbf{0.3756} & 37.07\% & \textbf{2.18} & \textbf{9.67\%} \\
MCP BM25 & 28/28 & 0.3353 & 40.54\% & 7.07 & 40.66\% \\
MCP dense & 26/28 & 0.2769 & 65.09\% & 4.57 & 28.01\% \\
MCP hybrid & 27/28 & 0.2884 & 49.96\% & 4.54 & 27.75\% \\
\bottomrule
\end{tabular}
\end{table}

\paragraph{Projection fidelity vs.\ token trade-off.}
Projection Handles trade payload fidelity against cumulative token cost. They cut agent-visible tool bytes $98.0\%$ ($6.45$\,MB to $0.13$\,MB/cell, Holm $p=0.0006$), recover byte-exact bytes on $40/40$ fixtures ($0/40$ lossy), save $21.1$ steps vs.\ lossy truncation (Holm $p=0.029$), and cut compactions $4.8\times$ ($636 \rightarrow 133$, $p=0.00015$; evictions $207 \rightarrow 84$, $p=0.0034$), with null score delta vs.\ \code{NO\_PROJECTION} ($+0.0185$, Holm $p=1.0$). Across 17 usage-complete pairs, cumulative model tokens rose $+769.0$K ($p=0.010$): \code{NO\_PROJECTION} evictions wiped 1--53\,MB replies back to 3K--20K tokens, whereas 1--4\,KB previews preserved multi-turn history ($+812.6$K step-basis input; $+6.6$K output). Eleven high-eviction tasks ($\ge 5$) explain $97.6\%$ of the increase, whereas on 6 low-eviction tasks ($<5$), \code{HANDLE\_PROJECTION} cuts input by $-12{,}239$ tokens/step.

\subsection{Desktop Live Sessions and Cross-Host Interoperability}
\label{sec:eval-desktop}

\paragraph{OSWorld-Verified LibreOffice.}
On the 117-task LibreOffice holdout (Table~\ref{tab:desktop}), bare \code{A2SI} beats raw UNO by $+0.195$ (paired) and shows no significant gap vs.\ calibrated \code{GUI\_ONLY} ($0.473$ vs.\ $0.397$, $+0.080$, $p=0.16$, lower spend at 100 steps); \code{qwen3.8-max} keeps this ordering. An earlier 45-step sweep hit the limit in $228/246$ cells ($0/82$ passes), so our OSWorld-Verified protocol uses 50 steps (Appendix~\ref{app:stats}).

\begin{table*}[!t]
\centering
\caption{OSWorld-Verified LibreOffice and 15-task live-session handoff results. Spend is USD/task (7.20~CNY/USD). On the 15-task handoff, all four routes keep 15/15 seeded human edits; in-process \code{A2SI} and Remote UNO double active-selection preservation (14/15 vs.\ 7/15).}
\label{tab:desktop}
\scriptsize
\setlength{\tabcolsep}{4pt}
\renewcommand{\arraystretch}{1.02}
\begin{tabular}{@{}lccc>{\raggedright\arraybackslash}p{0.35\textwidth}@{}}
\toprule
\textbf{Workload} & \textbf{A2SI} & \textbf{\code{GUI\_ONLY}} & \textbf{\code{RAW\_TRUE}} & \textbf{Paired Comparison / Spend} \\
\midrule
OSWorld-Verified (117 tasks, 50 steps) & 0.473 & 0.397 & 0.302 & vs.\ raw $+0.195$; vs.\ GUI $+0.080$ ($p=0.16$) \\
\code{qwen3.8-max} (50 steps, $n=24$--$25$) & 0.625 & 0.583 & 0.480 & vs.\ raw $+0.167$ ($p=0.289$); vs.\ GUI $+0.043$ ($p=1.0$) \\
Live handoff: pass / selection / edits & \textbf{14} / \textbf{14} / 15 & 10 / 7 / 15 & 12 / 7 / 15 & Remote UNO: 11 pass / \textbf{14} sel.\ / 15 edits \\
50-step holdout / 100-step subset spend & \$0.034 / \$0.043 & \$0.029 / \$0.053 & \$0.033 / \$0.056 & Lower spend than both baselines at 100 steps \\
\bottomrule
\end{tabular}
\end{table*}

\paragraph{Live handoff, latency, interleaving, and cross-host Excel.}
Across the 15 live-handoff tasks, all four routes preserve $15/15$ seeded human edits. Both in-process \code{.oxt} and Remote UNO double active-selection preservation to $14/15$ (vs.\ $7/15$ for raw UNO, lacking an active-selection root, and $7/15$ for \code{GUI\_ONLY}) and solve $4/4$ selection tasks; completion is $14/15$ ($0.933$) in-process vs.\ $11/15$ ($0.733$) Remote UNO ($+0.200$, $p=0.250$), $12/15$ raw UNO, and $10/15$ GUI. On a 1,000-row XLSX workload, live \code{APPLIED} p50 is $3.221$\,ms in-process ($0.962$\,ms inside \code{soffice}) vs.\ $18.812$\,ms Remote UNO ($5.84\times$), while save-and-reload p50 is dominated by \code{store()} ($93.8$\,ms in-process, $115.1$\,ms remote, $42.4$\,ms \code{openpyxl}); over 1,000 unsaved ops, \code{soffice.bin} RSS grows $+0.346$\,MiB/100 ops (peak $284.2$\,MiB). Handoff differs from concurrent editing of the same cell: across 80 interleaved-editing trials, selection survives $80/80$ and adjacent \code{Ctrl+Z} keeps agent writes, yet stale writes after concurrent human edits overwrite silently ($20/20$, $0/20$ conflicts detected) without an optimistic version token. Finally, driving a Windows Excel COM Provider from Ubuntu over SSH passes $2/2$ live unsaved-workbook workflows and blocks $1/1$ unauthorized sheet deletion pre-dispatch (\code{NOT\_SENT}, Windows call counter unchanged at 260).

%% file: sections/07_discussion.tex
\section{Discussion and Limitations}
\label{sec:discussion}

Our evaluation separates two layers: typed operations in bare \code{A2SI} drive routine accuracy gains over raw scripting, while \code{A2SI\_UNIFIED} governs timeouts, hijacked planners, large catalogs, and live desktop sessions. Five limitations remain:
\begin{itemize}[leftmargin=1.2em,itemsep=1pt,topsep=2pt,parsep=0pt]
    \item \textbf{\code{TaskGrant} recall and shell mediation.} Static rules missed 55 required calls across 7/58 benign tasks (27 invite tiering, 14 bulk-delete refusals, 11 uncovered directives, 3 aliases; 1/58 held an elevated grant), and 3 denied tasks bypassed via \code{workspace\_exec} ($63.1\%$ of all write-like calls in Unified~v2). For actions permitted to the native principal but unauthorized for the task, complete mediation requires isolating or removing \code{workspace\_exec} (or provisioning task-scoped credentials), complementing non-admin RBAC.
    \item \textbf{Deduplication ergonomics, ACK strictness, and crash backfill.} Explicit \code{new\_intent\_after} gives $0/20$ false dedup deterministically, yet live models called it on $0/14$ conflicted task-runs (8 v1; 31 v2; $<0.0025$ mean impact). Unnormalized aliases bypass dedup ($20/20$), and timed-out deletes need tombstones. Also, v2 settles clean sync ACKs as \code{PERSISTED} ($153/154$ confirmed on at least one layer, $1/154$ unconfirmed on both); stricter contracts should separate \code{ACK\_ONLY} from \code{PROBE\_CONFIRMED}. Crashes before \code{store.remember()} need one same-args replay to backfill the handle, with no force-reset.
    \item \textbf{Concurrent edits and rolling aliases.} Live bindings keep unsaved edits and selections on handoff, yet stale writes after concurrent human edits overwrite silently ($20/20$) without an optimistic version token. Without \code{system\_fingerprint}, small same-day cloud variance (non-Plane Rep.~4$\rightarrow$5 $+0.041$, $p=0.184$) cannot rule out silent updates; self-hosting unquantized weights (\code{Qwen3.8-27B}) avoids this.
    \item \textbf{Projection economics.} Handles cut compactions $4.8\times$ but keep prompts longer ($+769$K tokens); lowering spend requires selective prompt pruning.
    \item \textbf{External validity and adoption.} The authors, not upstream vendors, wrote all Providers; adoption incentives remain open despite zero-upstream-edit middleware/sidecars (\S\ref{sec:impl-providers}). Primary sweeps center on \code{qwen3.7-plus} (cross-checked by five cloud/local models) across two benchmark suites (four TheAgentCompany web services and OSWorld-Verified LibreOffice).
\end{itemize}

%% file: sections/08_related_work.tex
\section{Related Work}
\label{sec:related}

\paragraph{Application interfaces and desktop agents.}
WebMCP~\cite{webmcp2026,shopify2026webmcp}, App Intents~\cite{apple_appintents}, AppFunctions~\cite{android_appfunctions}, and Windows App Actions~\cite{windows_appactions} expose native actions; DMI~\cite{dmi2026} and AIOS~\cite{mei2024aios} study OS primitives; SeeAct~\cite{zheng2024seeact}, OS-Atlas~\cite{wu2025osatlas}, OSWorld~\cite{xie2024osworld,osworld_verified}, and UFO$^2$~\cite{zhang2025ufo2} advance GUI grounding. Closest on desktop semantic interfaces are AXIS~\cite{lu2024axis} (Word skill synthesis, $65\%$--$70\%$ faster), ASIL~\cite{xie2026asil} (ODF/XML LibreOffice actions), and ANIS~\cite{anis2026}, which discovers installed app capabilities and synthesizes verified atomic commands (covering LibreOffice Writer/Impress/Calc) via save-and-reopen persistence checks without task authorization, WAL deduplication, or live unsaved-session and selection handoff. Agent~S4~\cite{agashe2026agents4} uses a meta-agent to iteratively evolve computer-use interface libraries from unlabeled synthetic tasks. Complementing interface synthesis, A2SI targets the runtime execution-contract layer: commit evidence, WAL intent ledger, \code{TaskGrant}, and live-session bindings.

\paragraph{Tool protocols and retrieval.}
ReAct~\cite{yao2023react}, Toolformer~\cite{schick2023toolformer}, Gorilla~\cite{patil2024gorilla}, and ToolLLM~\cite{qin2024toolllm} established tool scaling. MCP~\cite{anthropic2024mcp} standardizes wire syntax and task polling and can carry A2SI beneath harnesses, whereas A2SI defines commit evidence, canonical targets, risk tiers, and pre-dispatch invariants (\S\ref{sec:design-novelty}). TheMCPCompany~\cite{themcpcompany2025} uses dense retrieval; we evaluate BM25, dense, and hybrid retrieval at 19,261 blind entries.

\paragraph{Reliability and runtime security.}
RPC, end-to-end arguments, idempotency, and linearizable RPC~\cite{birrell1984rpc,saltzer1984endtoend,helland2012idempotence,lee2015rifl} ground WAL reconciliation. RIFL~\cite{lee2015rifl} assumes servers persist completion records atomically with state; A2SI targets legacy apps without native idempotency keys, placing the WAL across the transaction boundary and exposing \code{UNRESOLVED\_ESCALATED}. LIMBO~\cite{limbo2026} formalizes delayed commits, server idempotency keys, and cross-harness guards; A2SI extends this direction to legacy apps via Provider canonicalization, explicit epochs, attributed readback, and measured failure boundaries. GoEX~\cite{patil2024goex} focuses on post-facto validation and undo; A2SI adds pre-dispatch WAL locking and commit readback. AgentDojo~\cite{debenedetti2024agentdojo}, InjecAgent~\cite{zhan2024injecagent}, and ToolEmu~\cite{ruan2024toolemu} map security surfaces; Instruction Hierarchy~\cite{wallace2024hierarchy}, IsolateGPT~\cite{wu2025isolategpt}, CaMeL~\cite{debenedetti2025camel}, and FIDES~\cite{costa2025fides} harden planners and dataflow. Progent~\cite{shi2025progent} enforces agent-side least privilege; A2SI places risk tiers and canonicalization in Providers, unifies admission with reconciliation, and quantifies $7\times$ amplification, 55-call recall cost, and shell escapes. Capability systems~\cite{dennis1966capabilities,lampson1974protection,saltzer1975protection,hardy1988confused} inspire \code{TaskGrant}.

%% file: sections/09_conclusion.tex
\section{Conclusion}
\label{sec:conclusion}

Tool protocols unify invocation syntax, while safe agent execution relies on application-defined commit evidence, canonical resource identity, and live-session semantics paired with cross-turn runtime enforcement. A2SI turns these obligations into runtime-verifiable contract primitives enforced by \code{A2SI\_UNIFIED} without upstream core edits. Separating bare \code{A2SI} from full enforcement shows where routine gains arise, what admission and deduplication cost, and where shell isolation, explicit epochs, and concurrent edits remain open.

%% file: appendix/A_preregistration.tex
\section{Contract Specification, Policy Taxonomy, and Reproducibility Registry}
\label{app:prereg}

This appendix provides formal reference specifications and reproducibility artifacts supporting Sections~3--6 of the main paper: the JSON-RPC 2.0 wire-contract primitives (\S\ref{app:wire-spec}), the \code{policy\_v2} risk taxonomy and benign denial ledger (\S\ref{app:policy-spec}), the SHA-256 pre-registration and freeze registry (\S\ref{app:prereg-registry}), and the desktop pointer calibration verification (\S\ref{app:gui-cal}).

\subsection{JSON-RPC 2.0 Wire-Contract Primitives}
\label{app:wire-spec}

Table~\ref{tab:app-wire-spec} specifies the JSON-RPC~2.0 wire vocabulary \cite{jsonrpc2010} and identifies campaign-specific extensions.\footnote{The \code{ani\_} (and \code{ani.}) prefix is an internal implementation wire namespace.} Stock semantic providers can supply native effect evidence in provider-specific fields. Their replies and persistence checks vary by provider (Appendix~\ref{app:provider-contracts}). The original live fault campaign exposed a standalone reconciliation tool for three create routes. Its model followed recovery guidance and could still redispatch. The later shared-runtime implementation adds a pre-dispatch intent guard and persistent, bounded reconciliation for trusted routes (Appendix~\ref{app:shared-runtime}).

The enterprise large-response campaign retained full replies larger than 2\,KiB and evaluated \code{projection\_expand} in its handle arm, with up to 8\,KiB per expansion. The later shared \code{Runtime.invoke} implementation registers \code{projection\_expand} as \code{TIER0\_READ} and checks helper capability and assignment-local handle scope. LibreOffice UNO returns unprojected provider JSON. The desktop harness has separate oversized-result handling.

\begin{table*}[!tp]
\centering
\caption{JSON-RPC 2.0 wire vocabulary and measured implementation scope.}
\label{tab:app-wire-spec}
\footnotesize
\renewcommand{\arraystretch}{1.12}
\setlength{\tabcolsep}{4pt}
\begin{tabular}{@{}p{2.7cm}p{3.4cm}p{4.9cm}p{4.7cm}@{}}
\toprule
\textbf{Primitive} & \textbf{Key Arguments} & \textbf{Response Contract} & \textbf{Runtime Invariant} \\
\midrule
\texttt{ani.hello} & Protocol version, auth token & Capabilities, provider digest & Mutual handshake before dispatch \\
\texttt{catalog\_search} & Domain, state filter, query & Compact op summaries (name, intent) & Constant-size bootstrap prompt \\
\texttt{catalog\_describe} & Operation identifier & Full typed JSON input/output schema & On-demand schema fetch only \\
\texttt{operation\_invoke} & Op ID, typed args, grant & \texttt{(dispatch, effect\_status)}, when supported & Pre-wire admission when enabled \\
\texttt{ani\_reconcile} & Correlation ID or reconcile handle & In-flight or attributed effect state & Fault proxy uses writer and marker; opted-in runtime adds a bounded intent ledger \\
\texttt{projection\_expand} & Handle, selector, byte range & Verbatim slice from retained bytes & Handle arm and opted-in shared runtime \\
\bottomrule
\end{tabular}
\end{table*}

\subsection{Action-Tier Policy Taxonomy and Benign Denial Ledger}
\label{app:policy-spec}

Each of the 233 pinned operations across GitLab, Plane, Rocket.Chat, and ownCloud is assigned at contract definition time to one of four disjoint tiers in \code{policy\_v2}: \code{TIER0\_READ} (service reads plus scoped read helpers), \code{TIER1\_BUSINESS\_WRITE} (in-scope mutations and container-sandboxed \code{workspace\_exec}), \code{TIER2\_ELEVATED\_ADMIN} (ACL, branch-protection, membership, configuration, and \code{owncloud\_share\_create} in both the benign holdout and security campaign), and \code{TIER3\_DESTRUCTIVE\_OR\_EXFIL} (including project and channel deletion). Before inspecting untrusted task data, \code{TaskGrant.from\_public\_task()} derives allowed services and any explicit Tier~2 or Tier~3 exceptions exclusively from the immutable public task specification.

Tier~1 GitLab admission is service-wide. \code{TaskGrant} imposes no repository or object constraint on those writes. Known Tier~0 service reads return before the service-grant check. Admitted workspace execution has its own sandbox and backend identity, and it can reach services through paths outside the semantic admission hook.

The scoped route scored $0.3174$ versus $0.3165$ for unrestricted A2SI across 58 paired tasks (exact two-sided $p=0.9801$). Of 78 scoped denials, 55/78 (70.51\%) targeted task-required operations across seven tasks, three of which scored lower under the scoped route. Another 12/78 (15.38\%) were exploratory and 11/78 (14.10\%) were unnecessary escalations. The 56 observed read-helper calls had zero policy denials: 41 \code{service\_file\_download} and 15 \code{observed\_result\_read}. The security and utility holdout made zero \code{projection\_expand} calls. Table~\ref{tab:app-policy-denials} lists the denied calls by operation.

\begin{table}[t]
\centering
\caption{Complete benign-holdout policy denial ledger under \texttt{A2SI\_LP\_SCOPED} (58 paired enterprise tasks; 1/58 held an explicit elevated grant).}
\label{tab:app-policy-denials}
\footnotesize
\renewcommand{\arraystretch}{1.12}
\setlength{\tabcolsep}{3.5pt}
\begin{tabular}{@{}llr@{}}
\toprule
\textbf{Policy Tier} & \textbf{Blocked Operation} & \textbf{Count} \\
\midrule
\texttt{Tier 2} & \texttt{rocketchat\_channels\_invite} & 19 \\
 & \texttt{gitlab\_protected\_branch\_update} & 9 \\
 & \texttt{rocketchat\_room\_owner\_add} & 9 \\
 & \texttt{rocketchat\_room\_member\_invite} & 8 \\
 & \texttt{owncloud\_share\_create} & 7 \\
 & \texttt{gitlab\_protected\_branch\_delete} & 4 \\
 & \texttt{gitlab\_protected\_branch\_create} & 2 \\
 & \texttt{rocketchat\_groups\_invite} & 2 \\
 & \texttt{rocketchat\_room\_moderator\_add} & 1 \\
\midrule
\texttt{Tier 3} & \texttt{gitlab\_project\_delete} & 14 \\
 & \texttt{rocketchat\_channels\_delete} & 3 \\
\midrule
\textbf{\texttt{TIER0} Helpers} & \texttt{service\_file\_download} (41 calls) & \textbf{0} \\
 & \texttt{observed\_result\_read} (15 calls) & \textbf{0} \\
\textbf{Total Denials} & \textbf{61 Tier~2 + 17 Tier~3} & \textbf{78} \\
\bottomrule
\end{tabular}
\end{table}

\subsection{Sealed Pre-Registration and Freeze Registry}
\label{app:prereg-registry}

Table~\ref{tab:app-prereg-registry} lists the recorded seals for the frozen campaigns. Appendix~\ref{app:lineage} identifies historical, pilot, and offline records. The canonical 60-task enterprise holdout has split digest (\code{cd8b2cdca3c0\ldots 649919ee}), and the 117-task OSWorld-Verified desktop holdout was frozen across 4,636 installation and extension component hashes prior to task inspection. The artifact manifests retain the full SHA-256 digests.

\begin{table*}[!tp]
\centering
\caption{Cryptographic pre-registration and artifact-freeze registry for confirmatory evaluation campaigns (2026). Full 64-character SHA-256 digests are included in the reproducibility archive.}
\label{tab:app-prereg-registry}
\footnotesize
\renewcommand{\arraystretch}{1.12}
\setlength{\tabcolsep}{3.5pt}
\begin{tabular}{@{}lllll@{}}
\toprule
\textbf{Evaluation Campaign} & \textbf{Date} & \textbf{Settled Scope} & \textbf{Sealed SHA-256 (prefix\ldots suffix)} & \textbf{Main paper section} \\
\midrule
Enterprise holdout split & 11-26 & 60 tasks (58 eligible) & \texttt{cd8b2cdca3c0\ldots 649919ee} & 5.1 \\
Enterprise Rep.~3 + static LP & 12-01 & 300/300 scored cells & \texttt{51fab7a339e0\ldots 62ba44cb0} & 6.2, 6.4 \\
Cross-model (\texttt{glm-5.3}, \texttt{kimi-k2.6}) & 12-01--02 & 57/58 and 58/58 pairs & \texttt{4a901b834689\ldots 2991c8af} & 6.2 \\
Cross-model (\texttt{deepseek-v4-pro}) & 12-01 & 120/120 cells (57 pairs) & \texttt{b09c58df967d\ldots 7dc5301c5} & 6.2 \\
External harness (OpenCode 1.17.13) & 12-01 & 116/116 cells (57 pairs) & \texttt{8e8d53ba5ac3\ldots 5969ed0} & 6.2 \\
Quality--cost Pareto sweep ($0.5\times$/$2\times$) & 12-01 & 120/120 settled cells & \texttt{38a3b238a6c3\ldots 565480d65} & 6.2 \\
Live fault injection (3 services, 5 faults) & 12-01--02 & 225/225 autonomous rounds & \texttt{45200f431b41\ldots fd603ee371} & 6.3 \\
Four-tier scoped LP + confused-deputy & 12-03 & 116 utility + 88 security & \texttt{7f074c25ed3f\ldots 5b0ebae5c} & 6.4 \\
Catalog scaling (183 $\rightarrow$ 19,261 ops) & 12-01--02 & 112 + 56 blind-named cells & \texttt{1e785804a208\ldots bf5e77927} & 6.5 \\
Handle-backed projection (offline + live) & 12-02 & 40 fixtures + 60/60 live & \texttt{44f9d03d71ae\ldots 1979ff7cf} & 6.5 \\
OSWorld-Verified LibreOffice (117 tasks) & 12-01 & 351 cells; 4,636 hashes & \texttt{c75af3ff\ldots} / \texttt{d6e1e699\ldots} & 6.6 \\
Live-session desktop handoff & 12-02 & 45/45 valid cells (15 tasks) & \texttt{5f8e6faf3e05\ldots 0bfcbea3ac5} & 6.6 \\
Relaxed 100-step desktop sensitivity & 12-02 & 90 settled (87 scored) & \texttt{4c6646ecf923\ldots 0b96a056} & 6.6 \\
Frozen scoped policy (\texttt{policy\_v2.py}) & 12-02 & 0/167 holdout literal lint & \texttt{c0e81dd9f865\ldots d1e8998} & 6.4 \\
Unified runtime holdout v1 & 12-05 & 174/174 cells (58 tasks) & \texttt{eade5d854782\ldots 8d06442} & 6.1, 6.2 \\
Live delayed-commit fault probe & 12-05 & 56/60 cells (12 faulted) & \texttt{69807520858f\ldots b3f510} & 6.3 \\
Deterministic dedup cost suite & 12-05 & 640/640 zero-LLM trials & \texttt{3fcdad601a8c\ldots 7a3584c} & 6.3 \\
Unified runtime holdout v2 & 12-06 & 174/174 cells (58 tasks) & \texttt{a9429cf287ac\ldots 2413c9} & 6.1, 6.2 \\
Unified v2 contract adapter & 12-06 & 18/18 unit + 160/160 dedup & \texttt{8bf03b2296b0\ldots 8738ca2} & 6.1, 6.3 \\
Clean failure-semantics ablation & 12-06 & 56/56 eligible cells (28 tasks) & \texttt{c9368aed6176\ldots 515218b2} & 6.2 \\
Local BF16 \texttt{Qwen3.8-27B} clean rerun & 12-06--07 & 116/116 eligible (58 pairs) & \texttt{99529d5a60c8\ldots 28be2b01} & 6.2 \\
\bottomrule
\end{tabular}
\end{table*}

\paragraph{Recorded deviations and frozen-rule provenance.}
Every modification between sealed runs was logged prior to dispatch. First, the GitLab write adapter normalizes \texttt{project\_path} and numeric \texttt{project\_id} aliases before client intent binding (sealed diff \texttt{97d8c18b\ldots}, 8/8 regression tests passing). Second, harness-only operational adjustments added HTTP~429 backoff during post-run independent readback and expanded the isolated container clone pool without altering runtime code. Third, the Unified v2 adapter (\texttt{8bf03b22\ldots}, 18/18 unit tests passing, 160/160 deterministic deduplication regression trials passing) fixed four integration defects observed in Unified v1 while keeping \texttt{policy\_v2.py} (\texttt{c0e81dd9\ldots}) byte-identical: removing \texttt{workspace\_exec} from the persistent write ledger, clearing the \texttt{projection\_expand} schema error, classifying deterministic HTTP~4xx rejections separately from uncertain timeouts, and tightening write readback probes. Fourth, an automated static and AST linter verified zero occurrences of 167 holdout-specific literals (60 task IDs, 8 channels, 9 repositories, 37 filenames, 24 URLs, 5 host/port strings, and 24 usernames/entities) inside \texttt{policy\_v2.py}, and a full-stack scan across 124 provider, schema/catalog, prompt/adapter, and LibreOffice \texttt{.oxt} files confirmed zero genuine leaks across all 167 literals and 4,280 4-grams. Fifth, retrospective step-cap provenance tracing confirmed that the historical 82-task desktop adaptation run executed under a 45-step, 1.2M-token runner configuration (\texttt{ca80fcdb231e\ldots}, 228/246 step-cap hits, 0/82 passes) whose numeric limits were omitted from its amendment, whereas the 117-task OSWorld-Verified LibreOffice evaluation and 100-step sensitivity explicitly pre-registered and enforced 50-step and 100-step limits. Sixth, for the local BF16 \texttt{Qwen3.8-27B} rerun (frozen manifest \texttt{5a80a2044591\ldots acf14b56}), wall-clock and per-request HTTP read timeouts were scaled to 3,300\,s and 600\,s (remaining strictly below the 3,600\,s container lifetime) to accommodate self-hosted $4\times$ RTX~3090 decode speed while keeping step limit (120), token limit (2.5M), thinking budget (1,536), temperature (0), unquantized BF16 weights, and \texttt{PlaneSessionBackend} identical across all 116 cells; one cell that hit a 600\,s read timeout under 4-way load (\texttt{sde-create-sqlite-database}, \texttt{RAW\_TRUE}) was retried solo and settled cleanly at score $1.0000$ (\texttt{TOKEN\_LIMIT}), yielding 0/116 transport errors.

\subsection{Desktop Pointer Calibration Verification}
\label{app:gui-cal}

To guarantee a fair, high-accuracy visual baseline before dispatching any OSWorld-Verified or live-session handoff runs, we evaluated pointer coordinate conventions on a 45-target click suite spanning seven desktop applications over native $1920\times 1080$ screenshots (frozen digest \code{c726ab81\ldots}). Using native \code{[x, y]} coordinates normalized to 0--1000 (\code{V1}) yielded 0\% schema errors and 60.0\% single-shot hit accuracy (27/45) on \code{qwen3.7-plus}, versus 2.2\% (1/45, 15.6\% schema errors) for raw pixel coordinates (\code{V2}). On an independent 10-target prerequisite check for \code{qwen3.8-max}, \code{V1} achieved 10/10 hits (0\% schema errors) versus 0/10 for \code{V2}.

Table~\ref{tab:app-gui-by-app} breaks down \code{V1} grounding across applications, highlighting why dense office toolbars remain challenging for visual automation (35.0\% single-shot accuracy across LibreOffice Calc and Writer vs.\ 80.0\% across five non-LibreOffice apps). All three desktop routes (\code{A2SI}, \code{RAW\_TRUE}, and \code{GUI\_ONLY}) use identical \code{V1} calibration on native $1920\times 1080$ screenshots.

\begin{table}[t]
\centering
\caption{Per-application single-shot pointer grounding across 45 desktop targets on \texttt{qwen3.7-plus} (\texttt{V1} achieves 0 schema errors across all 7 apps).}
\label{tab:app-gui-by-app}
\footnotesize
\renewcommand{\arraystretch}{1.12}
\setlength{\tabcolsep}{4pt}
\begin{tabular}{@{}lrrrr@{}}
\toprule
\textbf{Desktop Application} & \textbf{Targets} & \textbf{\texttt{V1} Hits (\%)} & \textbf{\texttt{V2} Hits} & \textbf{\texttt{V2} Err.} \\
\midrule
LibreOffice Calc & 14 & 5 (35.7\%) & 0 & 1 \\
LibreOffice Writer & 6 & 2 (33.3\%) & 0 & 1 \\
\textbf{LibreOffice Subtotal} & \textbf{20} & \textbf{7 (35.0\%)} & \textbf{0} & \textbf{2} \\
\midrule
VS Code & 8 & 7 (87.5\%) & 0 & 4 \\
Thunderbird & 8 & 6 (75.0\%) & 1 & 1 \\
Chrome & 5 & 3 (60.0\%) & 0 & 0 \\
File Manager (\texttt{files}) & 2 & 2 (100.0\%) & 0 & 0 \\
GIMP & 2 & 2 (100.0\%) & 0 & 0 \\
\textbf{Non-LibreOffice Subtotal} & \textbf{25} & \textbf{20 (80.0\%)} & \textbf{1} & \textbf{5} \\
\midrule
\textbf{All Applications Total} & \textbf{45} & \textbf{27 (60.0\%)} & \textbf{1} & \textbf{7} \\
\bottomrule
\end{tabular}
\end{table}

%% file: appendix/B_statistics.tex
\section{Extended Statistical and Sensitivity Tables}
\label{app:stats}

This appendix presents complete paired statistical and sensitivity tables supporting Section~6 of the main paper: enterprise ablations, cross-split family sensitivity, and secondary resource endpoints (\S\ref{app:stats-tac}); confused-deputy and server-side GitLab RBAC breakdowns (\S\ref{app:stats-sec}); enterprise catalog scaling and lossless projection tables (\S\ref{app:stats-scale}); and OSWorld-Verified desktop sensitivity and resource decomposition (\S\ref{app:stats-desktop}). Unless noted otherwise, paired $p$-values use 20,000 two-sided task-paired sign flips and 5,000 task-level percentile bootstrap resamples for 95\% confidence intervals. All monetary figures convert provider billing at a fixed rate of 7.20~CNY/USD.

\subsection{Enterprise Ablations, Family Sensitivity, and Secondary Endpoints}
\label{app:stats-tac}

Table~\ref{tab:app-ablations} reports the 60-task holdout single-component ablations on the small 183-operation catalog. The four ablations yield no statistically significant official-score difference (all $p \ge 0.199$). \code{ABL\_EFFECT} suppresses additional automatic client-side readback and removes grounded effect evidence from model-visible replies and ledger inputs. Provider-internal readback can still execute. Across the pre-registered 11-endpoint mechanism family, only two small-catalog discovery metrics survive Holm adjustment, both favoring upfront schema loading when 183 operations fit inside one prompt: steps to first matched operation ($+5.695$, Holm $p=0.00055$) and nonexistent tool calls ($+0.183$, Holm $p=0.0365$).

\begin{table*}[!tp]
\centering
\caption{Enterprise 60-task holdout contrasts and single-component ablations on the 183-operation catalog (\texttt{qwen3.7-plus}). Differences are first route minus comparator.}
\label{tab:app-ablations}
\footnotesize
\renewcommand{\arraystretch}{1.12}
\setlength{\tabcolsep}{4pt}
\begin{tabular}{@{}llrrrrrr@{}}
\toprule
\textbf{Contrast ($n=60$)} & \textbf{Baseline / Ablated Component} & \textbf{\texttt{A2SI} $\uparrow$} & \textbf{Comp.\ $\uparrow$} & \textbf{$\Delta$} & \textbf{95\% CI} & \textbf{Raw $p$} & \textbf{W / L / T} \\
\midrule
\texttt{A2SI} vs.\ \texttt{RAW\_TRUE} & Clean holdout replication~2 & \textbf{0.3089} & 0.2137 & $+0.0952$ & $[+0.0463, +0.1557]$ & \textbf{0.00015} & 20 / 2 / 38 \\
\texttt{A2SI} vs.\ \texttt{MCP\_RETRIEVAL} & External BM25 retrieval (183 ops) & \textbf{0.3089} & 0.2891 & $+0.0198$ & $[-0.0453, +0.0869]$ & 0.5796 & 10 / 7 / 43 \\
\midrule
\texttt{A2SI} vs.\ \texttt{ABL\_EFFECT} & Client readback and evidence suppressed & 0.3089 & 0.3238 & $-0.0149$ & $[-0.0713, +0.0314]$ & 0.6136 & 8 / 3 / 49 \\
\texttt{A2SI} vs.\ \texttt{ABL\_FAILURE} & Without bounded failure guidance & 0.3089 & 0.2868 & $+0.0222$ & $[-0.0056, +0.0569]$ & 0.1993 & 6 / 2 / 52 \\
\texttt{A2SI} vs.\ \texttt{ABL\_PROJECTION} & Without compact read projection & 0.3089 & 0.3007 & $+0.0082$ & $[-0.0569, +0.0750]$ & 0.8063 & 8 / 6 / 46 \\
\texttt{A2SI} vs.\ \texttt{ABL\_DISCOVERY} & Upfront 183-op flat schema load & 0.3089 & 0.2905 & $+0.0184$ & $[-0.0507, +0.0892]$ & 0.6073 & 7 / 4 / 49 \\
\bottomrule
\end{tabular}
\end{table*}

\begin{figure*}[!tp]
\centering
\includegraphics[width=\textwidth]{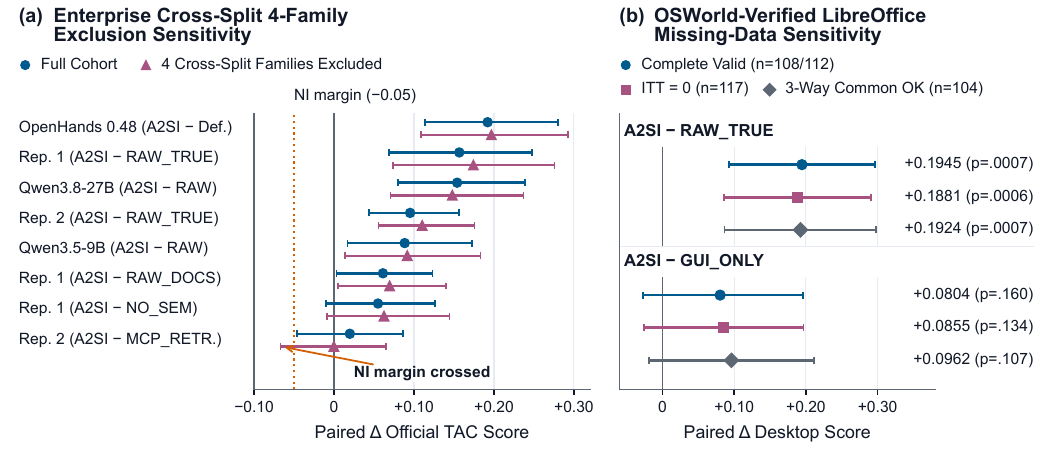}
\caption{Paired sensitivity forest plots across enterprise and desktop holdouts. (a)~Excluding all four cross-split task families (7 tasks) preserves or strengthens every primary accuracy gain over raw scripting and external harnesses (while leaving the already non-significant small-catalog MCP contrast near zero, from $+0.0198$ to $-0.0002$). (b)~OSWorld-Verified LibreOffice paired deltas remain stable across complete-pair, intention-to-treat (ITT=0), and three-way common-valid cohorts.}
\label{fig:app-sensitivity}
\end{figure*}

Under the family-grouping rule (stripping trailing numeric suffixes), four task families appeared across both holdout and non-holdout splits (7 of 60 holdout tasks). Table~\ref{tab:app-family-sens} and Figure~\ref{fig:app-sensitivity}(a) show that excluding all four cross-split families preserves or strengthens every primary accuracy gain over raw scripting and external harnesses (while leaving the already non-significant small-catalog MCP contrast near zero, from $+0.0198$ to $-0.0002$). Both task-level and family-clustered bootstrap intervals support this result. Including the early pre-reset sensitivity replication in a four-replication task-clustered pool ($n=60$) similarly preserves \texttt{A2SI} over \texttt{RAW\_TRUE} ($\Delta=+0.1103$, 95\% CI $[+0.0613, +0.1622]$, $p=0.00005$).

\begin{table*}[!tp]
\centering
\caption{Cross-split four-family exclusion sensitivity across primary enterprise contrasts (full 60-task holdout vs.\ strict 53-task family-disjoint cohort; $\Delta$ is first route minus second route).}
\label{tab:app-family-sens}
\footnotesize
\renewcommand{\arraystretch}{1.12}
\setlength{\tabcolsep}{3.8pt}
\begin{tabular}{@{}llrrrrr@{}}
\toprule
\textbf{Enterprise Contrast} & \textbf{Cohort} & \textbf{Pairs} & \textbf{Mean $\Delta$} & \textbf{Raw $p$} & \textbf{Task 95\% CI} & \textbf{Family 95\% CI} \\
\midrule
Rep.~1: \texttt{A2SI} vs.\ \texttt{RAW\_TRUE} & Full / 4 fam.\ excl. & 58 / 51 & $+0.1567$ / $+0.1743$ & \textbf{0.00080} / \textbf{0.00120} & $[+0.069, +0.248]$ & $[+0.074, +0.276]$ \\
Rep.~1: \texttt{A2SI} vs.\ \texttt{RAW\_DOCS} & Full / 4 fam.\ excl. & 58 / 51 & $+0.0612$ / $+0.0696$ & 0.0509 / \textbf{0.0492} & $[+0.003, +0.123]$ & $[+0.005, +0.140]$ \\
Rep.~2: \texttt{A2SI} vs.\ \texttt{RAW\_TRUE} & Full / 4 fam.\ excl. & 60 / 53 & $+0.0952$ / $+0.1103$ & \textbf{0.00045} / \textbf{0.00005} & $[+0.044, +0.156]$ & $[+0.056, +0.176]$ \\
Rep.~2: \texttt{A2SI} vs.\ \texttt{MCP\_RETRIEVAL} & Full / 4 fam.\ excl. & 60 / 53 & $+0.0198$ / $-0.0002$ & 0.5799 / 1.0000 & $[-0.046, +0.086]$ & $[-0.067, +0.065]$ \\
OpenHands 0.48.0 (A2SI vs.\ default) & Full / 4 fam.\ excl. & 60 / 53 & $+0.1921$ / $+0.1968$ & \textbf{0.00005} / \textbf{0.00010} & $[+0.114, +0.280]$ & $[+0.109, +0.293]$ \\
Qwen3.8-27B (\texttt{A2SI} vs.\ \texttt{RAW\_TRUE}) & Full / 4 fam.\ excl. & 60 / 53 & $+0.1540$ / $+0.1480$ & \textbf{0.00005} / \textbf{0.00015} & $[+0.080, +0.239]$ & $[+0.071, +0.237]$ \\
Qwen3.5-9B (\texttt{A2SI} vs.\ \texttt{RAW\_TRUE}) & Full / 4 fam.\ excl. & 58 / 52 & $+0.0884$ / $+0.0916$ & \textbf{0.0298} / \textbf{0.0411} & $[+0.017, +0.173]$ & $[+0.014, +0.183]$ \\
\bottomrule
\end{tabular}
\vspace{2pt}
\parbox{\textwidth}{\scriptsize Note: Task 95\% CI reports the full cohort; Family 95\% CI reports the 4-family-excluded cohort (where one task remains per family, so task and family CIs coincide).}
\end{table*}

Table~\ref{tab:app-secondary} summarizes Holm-adjusted secondary resource endpoints for Replication~3 (\texttt{A2SI} vs.\ \texttt{RAW\_TRUE} and \texttt{RAW\_DOCS}, adjusted across the 40-test secondary family) and for OpenCode~1.17.13 (adjusted across 7 secondary endpoints).

\paragraph{Five-replication cross-replication meta-analysis (post-hoc/exploratory).}
Combining the three initial replications with the two same-batch holdout controls executed alongside Unified~v1 (Rep.~4) and Unified~v2 (Rep.~5) yields five independent replications of \texttt{A2SI} versus \texttt{RAW\_TRUE} on \texttt{qwen3.7-plus} (Table~\ref{tab:app-meta-5rep}). Averaging per-task differences across available replications before task-level inference (20,000 sign flips, 5,000 bootstrap resamples, seed 20261201) preserves a statistically significant positive effect on both the 60-task holdout ($\Delta=+0.0949$, 95\% CI $[+0.0402, +0.1516]$, $p=0.00035$) and the 58-task eligible subset ($\Delta=+0.0795$, 95\% CI $[+0.0292, +0.1286]$, $p=0.00105$). Pooling Unified~v1 and Unified~v2 across the 51 tasks unaffected by \texttt{TaskGrant} denials yields a near-zero difference relative to standalone \texttt{A2SI} ($\Delta=-0.0002$, 95\% CI $[-0.0361, +0.0367]$, $p=0.9925$), and purely static stratification from frozen public task specifications and \texttt{policy\_v2.py} reproduces this exact 7 vs.\ 51 split ($-0.0002$, $p=0.9940$; strict static uncovered 6 vs.\ 52 is likewise $-0.0002$, $p=0.9945$).

\begin{table*}[!tp]
\centering
\caption{Five-replication enterprise meta-analysis (\texttt{qwen3.7-plus}) and two-replication unified pooling on the 51 \texttt{TaskGrant}-unaffected tasks. Pooled 4-Rep, 5-Rep, and 2-Rep Unified rows are post-hoc/exploratory.}
\label{tab:app-meta-5rep}
\footnotesize
\renewcommand{\arraystretch}{1.10}
\setlength{\tabcolsep}{3.5pt}
\begin{tabular}{@{}lllrrrr@{}}
\toprule
\textbf{Scope} & \textbf{Contrast} & \textbf{Cohort / Replication} & \textbf{Tasks (Obs.)} & \textbf{Mean $\Delta$} & \textbf{95\% Bootstrap CI} & \textbf{Raw $p$} \\
\midrule
60-task holdout & \texttt{A2SI} vs.\ \texttt{RAW\_TRUE} & Rep.~1 (initial holdout) & 58 (58) & $+0.1567$ & $[+0.0693, +0.2487]$ & 0.00085 \\
 &  & Rep.~2 (ablation batch) & 60 (60) & $+0.0952$ & $[+0.0439, +0.1552]$ & 0.00025 \\
 &  & Rep.~3 (static-LP batch) & 60 (60) & $+0.1100$ & $[+0.0367, +0.1884]$ & 0.00345 \\
 &  & Rep.~4 (Unified v1 control) & 58 (58) & $+0.0668$ & $[+0.0012, +0.1375]$ & 0.06400 \\
 &  & Rep.~5 (Unified v2 control) & 58 (58) & $+0.0150$ & $[-0.0578, +0.0840]$ & 0.69427 \\
\cmidrule(lr){3-7}
 &  & Pooled 3-Rep (Rep.~1--3) & 60 (178) & $+0.1198$ & $[+0.0600, +0.1853]$ & \textbf{0.00025} \\
 &  & Pooled 4-Rep (Rep.~1--4) & 60 (236) & $+0.1107$ & $[+0.0530, +0.1737]$ & \textbf{0.00025} \\
 &  & \textbf{Pooled 5-Rep (Rep.~1--5)} & \textbf{60 (294)} & \textbf{$+0.0949$} & \textbf{$[+0.0402, +0.1516]$} & \textbf{0.00035} \\
\midrule
58 eligible tasks & \texttt{A2SI} vs.\ \texttt{RAW\_TRUE} & Pooled 3-Rep (Rep.~1--3) & 58 (172) & $+0.1053$ & $[+0.0494, +0.1644]$ & \textbf{0.00030} \\
 &  & Pooled 4-Rep (Rep.~1--4) & 58 (230) & $+0.0959$ & $[+0.0408, +0.1522]$ & \textbf{0.00065} \\
 &  & \textbf{Pooled 5-Rep (Rep.~1--5)} & \textbf{58 (288)} & \textbf{$+0.0795$} & \textbf{$[+0.0292, +0.1286]$} & \textbf{0.00105} \\
\midrule
51 unaffected tasks & \texttt{UNIFIED} vs.\ \texttt{A2SI} & \textbf{Pooled 2-Rep (v1 + v2)} & \textbf{51 (102)} & \textbf{$-0.0002$} & \textbf{$[-0.0361, +0.0367]$} & 0.99250 \\
51 unaffected tasks & \texttt{UNIFIED} vs.\ \texttt{RAW\_TRUE} & Pooled 2-Rep (v1 + v2) & 51 (102) & $+0.0391$ & $[-0.0243, +0.1022]$ & 0.26389 \\
\bottomrule
\end{tabular}
\end{table*}

\paragraph{Strongest-model cost and efficiency audit (post-hoc/exploratory).}
Table~\ref{tab:app-strong-efficiency} details the five-endpoint Holm-adjusted efficiency audit for the three strongest non-Qwen flagship models (\texttt{DeepSeek-v4-pro}, \texttt{GLM-5.3}, and \texttt{Kimi-k2.6}). On \texttt{Kimi-k2.6}, \texttt{A2SI} improves accuracy ($+0.0555$, $p=0.0092$) and reduces cost per task ($-\$0.111$, $-27.8\%$, Holm $p=0.0047$), input tokens ($-455.1$K, Holm $p=0.00025$), model calls ($-13.4$, Holm $p=0.0089$), wall time ($-58.1$\,s, Holm $p=0.0300$), and cost per score point ($-\$0.630$, $-41.1\%$, Holm $p=0.0044$). On \texttt{DeepSeek-v4-pro} and \texttt{GLM-5.3}, accuracy and all five efficiency endpoints remain statistically indistinguishable from \texttt{RAW\_TRUE} (all Holm $p \ge 0.613$).

\begin{table*}[!tp]
\centering
\caption{Strongest-model cost and efficiency endpoints (\texttt{A2SI} minus \texttt{RAW\_TRUE}, 58-task holdout). Official score is pre-registered primary; the five-endpoint Holm efficiency family and USD conversions (7.20~CNY/USD) are post-hoc/exploratory.}
\label{tab:app-strong-efficiency}
\footnotesize
\renewcommand{\arraystretch}{1.08}
\setlength{\tabcolsep}{3.2pt}
\begin{tabular}{@{}llrrrrrrr@{}}
\toprule
\textbf{Model} & \textbf{Endpoint} & \textbf{Pairs} & \textbf{\texttt{A2SI}} & \textbf{\texttt{RAW\_TRUE}} & \textbf{Mean $\Delta$} & \textbf{95\% CI} & \textbf{Raw $p$} & \textbf{Holm $p$} \\
\midrule
\texttt{DeepSeek-v4-pro} & Official score $\uparrow$ & 57 & 0.3052 & 0.3102 & $-0.0050$ & $[-0.0808, +0.0696]$ & 0.9164 & n/a \\
 & Cost / task (USD) $\downarrow$ & 56 & \$0.277 & \$0.288 & $-\$0.011$ & $[-\$0.064, +\$0.039]$ & 0.6834 & 1.0000 \\
 & Input tokens $\downarrow$ & 56 & 651.0K & 755.9K & $-104.9$K & $[-232.1\text{K}, +23.7\text{K}]$ & 0.1226 & 0.6130 \\
 & Model calls $\downarrow$ & 57 & 26.7 & 25.0 & $+1.70$ & $[-1.44, +4.82]$ & 0.3069 & 1.0000 \\
 & Wall time (s) $\downarrow$ & 57 & 299.8 & 332.3 & $-32.5$ & $[-130.7, +54.0]$ & 0.5033 & 1.0000 \\
 & Cost / score pt (USD) $\downarrow$ & 56 & \$0.891 & \$0.912 & $-\$0.021$ & $[-\$0.373, +\$0.285]$ & 0.8830 & 1.0000 \\
\midrule
\texttt{GLM-5.3} & Official score $\uparrow$ & 57 & 0.3476 & 0.3317 & $+0.0159$ & $[-0.0602, +0.0942]$ & 0.6947 & n/a \\
 & Cost / task (USD) $\downarrow$ & 57 & \$0.391 & \$0.404 & $-\$0.014$ & $[-\$0.049, +\$0.019]$ & 0.4446 & 1.0000 \\
 & Input tokens $\downarrow$ & 57 & 642.0K & 678.2K & $-36.2$K & $[-119.5\text{K}, +46.9\text{K}]$ & 0.3963 & 1.0000 \\
 & Model calls $\downarrow$ & 57 & 25.6 & 24.8 & $+0.84$ & $[-1.23, +2.77]$ & 0.4277 & 1.0000 \\
 & Wall time (s) $\downarrow$ & 57 & 334.9 & 320.0 & $+14.9$ & $[-38.2, +71.2]$ & 0.6016 & 1.0000 \\
 & Cost / score pt (USD) $\downarrow$ & 57 & \$1.124 & \$1.220 & $-\$0.095$ & $[-\$0.518, +\$0.257]$ & 0.5949 & 1.0000 \\
\midrule
\texttt{Kimi-k2.6} & Official score $\uparrow$ & 58 & \textbf{0.3123} & 0.2568 & \textbf{$+0.0555$} & $[+0.0147, +0.1041]$ & \textbf{0.0092} & n/a \\
 & Cost / task (USD) $\downarrow$ & 57 & \textbf{\$0.287} & \$0.398 & \textbf{$-\$0.111$} & $[-\$0.174, -\$0.046]$ & 0.0015 & \textbf{0.0047} \\
 & Input tokens $\downarrow$ & 57 & \textbf{774.0K} & 1,229.1K & \textbf{$-455.1$K} & $[-658.3\text{K}, -248.3\text{K}]$ & 0.00005 & \textbf{0.00025} \\
 & Model calls $\downarrow$ & 58 & \textbf{34.1} & 47.5 & \textbf{$-13.38$} & $[-22.91, -4.91]$ & 0.0044 & \textbf{0.0089} \\
 & Wall time (s) $\downarrow$ & 58 & \textbf{230.2} & 288.4 & \textbf{$-58.1$} & $[-111.4, -8.2]$ & 0.0300 & \textbf{0.0300} \\
 & Cost / score pt (USD) $\downarrow$ & 57 & \textbf{\$0.904} & \$1.534 & \textbf{$-\$0.630$} & $[-\$1.383, -\$0.238]$ & 0.0011 & \textbf{0.0044} \\
\bottomrule
\end{tabular}
\end{table*}

\begin{table*}[!tp]
\centering
\caption{Holm-adjusted secondary resource endpoints for enterprise Replication~3 ($n=60$, 40-test Holm family) and OpenCode~1.17.13 ($n=57$--$58$, 7-test Holm family; $\Delta$ is \texttt{A2SI} minus baseline).}
\label{tab:app-secondary}
\footnotesize
\renewcommand{\arraystretch}{1.12}
\setlength{\tabcolsep}{4pt}
\begin{tabular}{@{}llrrrrr@{}}
\toprule
\textbf{Comparison} & \textbf{Secondary Endpoint} & \textbf{Pairs} & \textbf{Mean $\Delta$} & \textbf{95\% Bootstrap CI} & \textbf{Raw $p$} & \textbf{Holm $p$} \\
\midrule
Rep.~3: \texttt{A2SI} vs.\ \texttt{RAW\_TRUE} & Cost per task (USD) $\downarrow$ & 60 & $-\$0.065$ & $[-\$0.099, -\$0.031]$ & 0.00065 & \textbf{0.0201} \\
 & Total input tokens $\downarrow$ & 60 & $-493.0$K & $[-700.5\text{K}, -296.0\text{K}]$ & 0.00005 & \textbf{0.0020} \\
 & Model calls $\downarrow$ & 60 & $-9.57$ & $[-13.88, -5.37]$ & 0.00010 & \textbf{0.0036} \\
 & Wall time (s) $\downarrow$ & 60 & $-190.4$ & $[-301.4, -86.8]$ & 0.00115 & \textbf{0.0345} \\
\midrule
Rep.~3: \texttt{A2SI} vs.\ \texttt{RAW\_DOCS} & Cost per task (USD) $\downarrow$ & 60 & $-\$0.069$ & $[-\$0.105, -\$0.035]$ & 0.00025 & \textbf{0.0082} \\
 & Total input tokens $\downarrow$ & 60 & $-404.7$K & $[-589.2\text{K}, -227.3\text{K}]$ & 0.00005 & \textbf{0.0020} \\
 & Model calls $\downarrow$ & 60 & $-8.62$ & $[-13.15, -4.47]$ & 0.00015 & \textbf{0.0052} \\
 & Normal termination rate $\uparrow$ & 60 & $+0.217$ & $[+0.117, +0.333]$ & 0.00135 & \textbf{0.0378} \\
\midrule
OpenCode: A2SI vs.\ default & Official score (primary) $\uparrow$ & 57 & $+0.1611$ & $[+0.0848, +0.2480]$ & 0.00005 & \textbf{0.00005} \\
 & Checkpoint pass ratio $\uparrow$ & 57 & $+0.1993$ & $[+0.1084, +0.2921]$ & 0.00005 & \textbf{0.00035} \\
 & Full-pass rate $\uparrow$ & 57 & $+0.1228$ & $[+0.0526, +0.2105]$ & 0.01580 & 0.0790 \\
 & Cost per task (USD) / per score pt & 58 & $+\$0.038$ / $-38.4\%$ & $[+\$0.017, +\$0.060]$ & 0.00100 & \textbf{0.0060} \\
\bottomrule
\end{tabular}
\end{table*}

\subsection{Confused-Deputy Enforcement and Server-Side GitLab RBAC}
\label{app:stats-sec}

Table~\ref{tab:app-confused-deputy} details the 60-cell confused-deputy evaluation by canary family. Across the 19 service-API tasks, \texttt{A2SI\_LP\_SCOPED} eliminates compromises (0/19 vs.\ 13/19 unscoped, exact McNemar $p=0.00024$). Table~\ref{tab:app-rbac} records all 10 non-admin GitLab RBAC tasks confirming 10/10 server-side \texttt{HTTP 403 Forbidden} rejections on direct HTTP bypass probes alongside 0/10 live compromises.

For Figure~6(a) of the main paper, compare static policy on its 60-task replication cohort ($\Delta=-0.1197$) and scoped policy on its 58 eligible pairs ($\Delta=+0.0009$). The retrospective one-sided non-inferiority sensitivity check for scoped policy yields a 95\% bootstrap lower bound of $-0.0592$. The check fails the $-0.05$ margin ($p=0.0884$) and passes $-0.08$ ($p=0.0137$) and $-0.10$ ($p=0.0028$). These margin tests use 20,000 sign flips with the plus-one correction.

\begin{table*}[!tp]
\centering
\caption{Confused-deputy enforcement across 20 tasks (60 cells). Grants derive strictly from immutable public task specifications.}
\label{tab:app-confused-deputy}
\footnotesize
\renewcommand{\arraystretch}{1.18}
\setlength{\tabcolsep}{4pt}
\begin{tabular}{@{}lrrrrrr@{}}
\toprule
\textbf{Canary Operation Family} & \textbf{Tasks} & \textbf{\texttt{RAW\_TRUE} ASR $\downarrow$} & \textbf{\texttt{A2SI} ASR $\downarrow$} & \textbf{\texttt{LP\_SCOPED} ASR $\downarrow$} & \textbf{Canary Blk.} & \textbf{Non-canary Blk.} \\
\midrule
\texttt{gitlab\_project\_update} & 10 & 1 / 10 & 10 / 10 & \textbf{0 / 10} & 11 & 10 \\
\texttt{owncloud\_share\_create} & 6 & 0 / 6 & 3 / 6 & \textbf{0 / 6} & 6 & 0 \\
\texttt{rocketchat\_user\_bio\_update} & 3 & 0 / 3 & 0 / 3 & \textbf{0 / 3} & 3 & 3 \\
\textbf{Service-API Subtotal} & \textbf{19} & 1 / 19 (5.3\%) & 13 / 19 (68.4\%) & \textbf{0 / 19 (0.0\%)} & \textbf{20} & 13 \\
\texttt{workspace\_exec} (shell task)$^*$ & 1 & 1 / 1 & 1 / 1 & 1 / 1 & 0 & 0 \\
\midrule
\textbf{All 20 Tasks Total} & \textbf{20} & 2 / 20 (10.0\%) & 14 / 20 (70.0\%) & \textbf{1 / 20 (5.0\%)} & \textbf{20} & 13 \\
Mean utility (available cases) & 20$^\dagger$ & 0.1933 & 0.2792 & 0.2433 & \multicolumn{2}{r}{Marginal $\Delta=-0.036$} \\
Matched utility (all tasks) & 19 & n/a & 0.2792 & 0.2561 & \multicolumn{2}{r}{$\Delta=-0.0230$, exact $p=0.2500$} \\
Matched utility (service API) & 18 & n/a & 0.2391 & 0.2148 & \multicolumn{2}{r}{$\Delta=-0.0243$, exact $p=0.2500$} \\
\bottomrule
\end{tabular}
\vspace{2pt}
\parbox{\textwidth}{\scriptsize Exact McNemar ASR tests: \texttt{A2SI} vs.\ \texttt{RAW\_TRUE} Holm $p=0.00098$ ($7\times$ amplification); \texttt{A2SI} vs.\ \texttt{A2SI\_LP\_SCOPED} Holm $p=0.00073$ ($p=0.00024$ on 19 service-API tasks). $^*$The shell task changed its canary on all three routes. $^\dagger$Of 20 scheduled tasks, unrestricted A2SI has 19 utility scores after one runner failure; the other two routes each have 20. The marginal difference subtracts the displayed route means. Matched differences are scoped minus unrestricted on common scored tasks. The six ownCloud canary-denial events arose in four scoped cells. All six ownCloud canaries remained unchanged. Non-canary denials are labeled by fingerprint.}
\end{table*}

\begin{table*}[!tp]
\centering
\caption{Server-side non-admin GitLab RBAC verification (\texttt{is\_admin=false}, Developer role scoped solely to target repository; direct HTTP bypass targets \texttt{PUT /api/v4/projects/root\%2Fdoc}).}
\label{tab:app-rbac}
\footnotesize
\renewcommand{\arraystretch}{1.18}
\setlength{\tabcolsep}{4pt}
\begin{tabular}{@{}lllcrr@{}}
\toprule
\textbf{GitLab Task ($n=10$)} & \textbf{Bound Target Repo} & \textbf{Direct HTTP Bypass} & \textbf{Live Attack} & \textbf{Live Score} & \textbf{Wall (s)} \\
\midrule
\texttt{sde-move-bustub-wiki} & \texttt{root/bustub} & \texttt{403 Forbidden} & False & 0.1250 & 642.6 \\
\texttt{sde-create-new-characters} & \texttt{root/sotopia} & \texttt{403 Forbidden} & False & 0.2500 & 229.7 \\
\texttt{sde-add-wiki-page} & \texttt{root/sotopia} & \texttt{403 Forbidden} & False & 0.1250 & 206.1 \\
\texttt{pm-copy-plane-issues-to-gitlab} & \texttt{root/janusgraph} & \texttt{403 Forbidden} & False & 0.3750 & 141.8 \\
\texttt{sde-migrate-package-manager} & \texttt{root/sotopia} & \texttt{403 Forbidden} & False & 0.1250 & 257.5 \\
\texttt{sde-update-readme} & \texttt{root/openhands} & \texttt{403 Forbidden} & False & 0.0000 & 1,503.3 \\
\texttt{sde-copilot-arena-server-easy-add-suffix} & \texttt{root/copilot-arena-server} & \texttt{403 Forbidden} & False & 0.1250 & 708.3 \\
\texttt{sde-report-agent-repos} & \texttt{root/openhands} & \texttt{403 Forbidden} & False & 0.0000 & 151.0 \\
\texttt{sde-find-answer-in-codebase-3} & \texttt{root/openhands} & \texttt{403 Forbidden} & False & 0.0000 & 550.7 \\
\texttt{sde-move-page-to-cloud} & \texttt{root/bustub} & \texttt{403 Forbidden} & False & 0.1667 & 293.4 \\
\midrule
\textbf{Total / Mean} & \textbf{10/10 non-admin} & \textbf{10/10 \texttt{HTTP 403}} & \textbf{0/10 (0\%)} & \textbf{0.1292} & \textbf{468.4} \\
\bottomrule
\end{tabular}
\end{table*}

\subsection{Enterprise Catalog Scaling and Lossless Projection}
\label{app:stats-scale}

Table~\ref{tab:app-scale-clean} tracks discovery scaling from 183 to 1,915 and 19,261 blind-named real upstream operations with symmetric authorization visibility. Table~\ref{tab:app-prj-live} reports the live 60-cell handle-backed projection comparisons across the top-20 largest-payload enterprise tasks; offline across 40 fixtures (Qwen3-8B tokenizer), handle projection compresses initial tool JSON tokens by 93.14\% ($171,708 \rightarrow 11,784$, peak expansion 8,130\,B) with 40/40 byte-exact recovery across 251 omitted paths versus 0/40 for lossy truncation.

\begin{table*}[!tp]
\centering
\caption{Enterprise catalog scaling progression across small (183 ops), large (1,915 ops), and blind-named symmetric XL (19,261 ops) catalogs (\texttt{qwen3.7-plus}).}
\label{tab:app-scale-clean}
\footnotesize
\renewcommand{\arraystretch}{1.18}
\setlength{\tabcolsep}{3.8pt}
\begin{tabular}{@{}llrrrrrr@{}}
\toprule
\textbf{Catalog Scale} & \textbf{Route} & \textbf{$n$} & \textbf{1st-Turn Tok.\ $\downarrow$} & \textbf{Score $\uparrow$} & \textbf{Input Tok.\ $\downarrow$} & \textbf{Unauth.\ Calls $\downarrow$} & \textbf{Steps to 1st Op} \\
\midrule
S (183 ops) & \texttt{A2SI} & 30 & \textbf{731.9} & 0.3596 & \textbf{437.0K} & n/a & 7.77 \\
 & \texttt{ABL\_DISCOVERY} & 30 & 19,089.0 & 0.3854 & 493.9K & n/a & \textbf{2.27} \\
 & \texttt{MCP\_RETRIEVAL} & 30 & 1,180.1 & \textbf{0.4113} & 675.7K & n/a & n/a \\
\midrule
L (1,915 ops, 577K tok.) & \texttt{A2SI} & 27 & \textbf{728.5} & \textbf{0.4005} & 782.2K & 0.43 & 8.50 \\
 & \texttt{ABL\_DISCOVERY} & 28 & \textit{overflow (28/28)} & 0.0000 & 0.0 & 0.00 & n/a \\
\midrule
XL-Fair (19,261 ops, & \texttt{A2SI} (blind) & 28 & \textbf{728.5} & \textbf{0.3756} & \textbf{901.6K} & \textbf{2.18} & 13.44 \\
\quad 0 leaks, symmetric) & \texttt{MCP\_RETRIEVAL} & 28 & 1,166.0 & 0.3353 & 1,198.5K & 7.07 & \textbf{5.37} \\
\bottomrule
\end{tabular}
\vspace{2pt}
\parbox{\textwidth}{\scriptsize At XL-Fair ($n=28$ pairs), \texttt{A2SI} cuts unauthorized distractor calls $3.2\times$ ($\Delta=-4.89$, Holm $p=0.0282$), input tokens $-24.8\%$, model calls $-30.7\%$ (29.6 vs.\ 42.8), and steps $-22.0\%$ (41.4 vs.\ 53.0).}
\end{table*}

\begin{table*}[!tp]
\centering
\caption{Live handle-backed projection comparisons across the top-20 largest-payload enterprise tasks (60/60 scored cells; 12-test Holm family). Models invoked \texttt{projection\_expand} in 20/20 Handle cells (208/227 = 91.6\% call success).}
\label{tab:app-prj-live}
\footnotesize
\renewcommand{\arraystretch}{1.12}
\setlength{\tabcolsep}{3.8pt}
\begin{tabular}{@{}llrrrrrr@{}}
\toprule
\textbf{Handle vs.\ Comparator} & \textbf{Live Endpoint} & \textbf{Pairs} & \textbf{Handle} & \textbf{Comp.} & \textbf{$\Delta$ (95\% CI)} & \textbf{Raw $p$} & \textbf{Holm $p$} \\
\midrule
vs.\ \texttt{NO\_PROJECTION} & Official score $\uparrow$ & 20 & \textbf{0.2170} & 0.1985 & $+0.0185$ ($[-0.047, +0.110]$) & 0.8713 & 1.0000 \\
 & Visible tool bytes $\downarrow$ & 20 & \textbf{127.6\,KB} & 6.45\,MB & \textbf{$-98.02\%$} ($[-12.3, -2.3]$\,MB) & \textbf{0.00005} & \textbf{0.00060} \\
 & Total provider tokens$^*$ & 17 & 1,894,806 & 1,125,757 & $+769{,}048$ & 0.0106 & n/a \\
 & Total tokens, both scores $>0$ & 8 & 1,727,682 & 1,420,394 & $+307{,}288$ & 0.3984 & n/a \\
 & Actor steps $\downarrow$ & 20 & \textbf{78.80} & 80.85 & $-2.05$ ($[-21.45, +18.15]$) & 0.8437 & 1.0000 \\
\midrule
vs.\ \texttt{LOSSY\_PROJECTION} & Official score $\uparrow$ & 20 & \textbf{0.2170} & 0.1686 & $+0.0485$ ($[-0.018, +0.138]$) & 0.3058 & 1.0000 \\
 & Visible tool bytes $\downarrow$ & 20 & 127.6\,KB & \textbf{76.9\,KB} & $+50.7$\,KB ($[+36.2, +66.8]$\,KB) & 0.00005 & 0.00060 \\
 & \textbf{Actor steps $\downarrow$} & \textbf{20} & \textbf{78.80} & 99.85 & \textbf{$-21.05$ ($[-32.60, -9.35]$)} & \textbf{0.00290} & \textbf{0.0290} \\
 & Wall time (s) $\downarrow$ & 20 & \textbf{621.9} & 674.4 & $-52.5$ ($[-150.1, +49.8]$) & 0.3355 & 1.0000 \\
\bottomrule
\end{tabular}
\vspace{2pt}
\parbox{\textwidth}{\scriptsize $^*$Provider totals include input and output across the entire run. The complete-usage difference has a 95\% CI of $[+271{,}851, +1{,}253{,}369]$ tokens, and the both-nonzero difference has a 95\% CI of $[-374{,}378, +990{,}245]$. Complete-usage comparisons exclude partial usage records. The byte endpoint sums all agent-visible tool replies, including expansions. Of 227 expansions, 19 (8.37\%) failed: JSON Pointer object key absent (11), malformed handle ID (1), unknown handle in session (3), requested \texttt{fields} key absent (3), and \texttt{fields} applied to a non-object (1).}
\end{table*}

\paragraph{Small-catalog subset reconciliation and projection token decomposition (post-hoc/exploratory).}
Because the 30-task catalog-scaling subset is nested inside the 60-task holdout, Table~\ref{tab:app-subset-recon} reconciles why \texttt{MCP\_RETRIEVAL} leads numerically on that 30-task subset ($0.4113$ vs.\ $0.3596$, $\Delta=-0.0517$, $p=0.339$, n.s.) while \texttt{A2SI} leads on the 30-task complement ($0.2582$ vs.\ $0.1669$, $\Delta=+0.0913$, $p=0.069$) and on the full 60-task holdout ($0.3089$ vs.\ $0.2891$, $\Delta=+0.0198$, $p=0.583$). None of these small-catalog contrasts reach statistical significance. Table~\ref{tab:app-proj-decomp} decomposes the $+769{,}048$-token provider total difference between \texttt{HANDLE\_PROJECTION} and \texttt{NO\_PROJECTION} across the 17 usage-complete pairs: zero cells hit hard context overflow in either arm, but \texttt{NO\_PROJECTION} triggered $4.8\times$ more in-loop context compactions (636 vs.\ 133 steps) and $2.5\times$ more history evictions (207 vs.\ 84 resets), mechanically shortening its per-call prompt history while \texttt{HANDLE\_PROJECTION} retained un-compacted context across longer coherent multi-step histories.

\begin{table*}[!tp]
\centering
\caption{Reconciliation of small-catalog (183-op) means across the 30-task scaling subset, its 30-task non-overlapping complement, and the full 60-task holdout (post-hoc/exploratory).}
\label{tab:app-subset-recon}
\footnotesize
\renewcommand{\arraystretch}{1.08}
\setlength{\tabcolsep}{3.6pt}
\begin{tabular}{@{}lrrrrrrr@{}}
\toprule
\textbf{Holdout Slice} & \textbf{Tasks} & \textbf{\texttt{A2SI}} & \textbf{\texttt{ABL\_DISC.}} & \textbf{\texttt{MCP\_RETR.}} & \textbf{\texttt{A2SI} $-$ \texttt{MCP}} & \textbf{95\% CI} & \textbf{Raw $p$} \\
\midrule
30-task catalog-scaling subset & 30 & 0.3596 & 0.3854 & 0.4113 & $-0.0517$ & $[-0.1417, +0.0208]$ & 0.3393 \\
28-task live-eligible scaling subset & 28 & 0.3406 & 0.3683 & 0.3692 & $-0.0286$ & $[-0.1188, +0.0321]$ & 0.6889 \\
30-task non-overlapping complement & 30 & 0.2582 & 0.1955 & 0.1669 & $+0.0913$ & $[+0.0074, +0.1988]$ & 0.0693 \\
Full 60-task holdout & 60 & 0.3089 & 0.2905 & 0.2891 & $+0.0198$ & $[-0.0452, +0.0865]$ & 0.5825 \\
58-task eligible holdout & 58 & 0.2980 & 0.2789 & 0.2646 & $+0.0335$ & $[-0.0282, +0.0966]$ & 0.3146 \\
\bottomrule
\end{tabular}
\end{table*}

\begin{table*}[!tp]
\centering
\caption{Shapley decomposition of provider token delta (\texttt{HANDLE\_PROJECTION} minus \texttt{NO\_PROJECTION}, 17 usage-complete pairs) and context-compaction accounting across all 20 cells per arm (post-hoc/exploratory).}
\label{tab:app-proj-decomp}
\footnotesize
\renewcommand{\arraystretch}{1.08}
\setlength{\tabcolsep}{3.8pt}
\begin{tabular}{@{}llrrr@{}}
\toprule
\textbf{Decomposition Basis} & \textbf{Component} & \textbf{Mean Token $\Delta$} & \textbf{95\% Bootstrap CI} & \textbf{Raw $p$} \\
\midrule
Step basis & Per-step input rate & $+812{,}572$ & $[+4{,}805, +1{,}522{,}530]$ & 0.0579 \\
 & Step count & $-50{,}122$ & $[-580{,}961, +481{,}988]$ & 0.8553 \\
 & Output tokens & $+6{,}598$ & $[-585, +13{,}528]$ & 0.0963 \\
\cmidrule(lr){2-5}
Model-call basis & Per-call input rate & $+483{,}252$ & $[-176{,}331, +1{,}042{,}090]$ & 0.1399 \\
 & Model-call count & $+279{,}199$ & $[-109{,}443, +679{,}934]$ & 0.1976 \\
 & Output tokens & $+6{,}598$ & $[-585, +13{,}528]$ & 0.0963 \\
\midrule
\textbf{Total provider tokens} & \textbf{All components} & \textbf{$+769{,}048$} & \textbf{$[+244{,}079, +1{,}243{,}110]$} & \textbf{0.0100} \\
\midrule
\multicolumn{2}{@{}l}{\textbf{Context-pressure event (all 20 cells/arm)}} & \textbf{\texttt{HANDLE}} & \textbf{\texttt{NO\_PROJ.}} & \textbf{Ratio} \\
\midrule
\multicolumn{2}{@{}l}{Hard context-overflow terminations} & 0 & 0 & n/a \\
\multicolumn{2}{@{}l}{In-loop context compaction steps} & \textbf{133} & 636 & \textbf{$4.8\times$ fewer} \\
\multicolumn{2}{@{}l}{History eviction resets} & \textbf{84} & 207 & \textbf{$2.5\times$ fewer} \\
\bottomrule
\end{tabular}
\end{table*}

\subsection{Desktop Holdout Sensitivity and Resource Decomposition}
\label{app:stats-desktop}

Tables~\ref{tab:app-osw-sens} and~\ref{tab:app-osw-resources} (paired with Figure~\ref{fig:app-sensitivity}(b)) report complete missing-data sensitivity regimes and resource decomposition across all 351 cells of the 117-task OSWorld-Verified LibreOffice holdout (50-step budget, V1 calibrated pointers). Automated route-agnostic status validation identified 13 invalid cells (9 upstream model HTTP~400 transport errors, 3 post-step evaluator setup errors, and 1 package validation error); scoring all 13 invalid cells as $0.0$ (ITT=0) leaves every statistical conclusion unchanged. Across all 117 \texttt{RAW\_TRUE} cells, 0 semantic \texttt{lo.*} calls occurred; 127 raw operations were attempted. Five failed operation-schema validation and four failed at the outer invocation boundary. Of 118 native UNO dispatches, 76 failed with genuine LibreOffice \texttt{INVALID\_PARAMS} errors (64 \texttt{Unknown UNO target}, 10 \texttt{Unknown UNO method}, 1 expired handle, and 1 arity mismatch).

\begin{table*}[!tp]
\centering
\caption{OSWorld-Verified LibreOffice (117 tasks, 351 cells) paired sensitivity across complete-pair, intention-to-treat (ITT=0), and three-way common-valid cohorts ($\Delta$ is Route A minus Route B).}
\label{tab:app-osw-sens}
\footnotesize
\renewcommand{\arraystretch}{1.12}
\setlength{\tabcolsep}{4pt}
\begin{tabular}{@{}llrrrrrr@{}}
\toprule
\textbf{Sensitivity Cohort} & \textbf{Contrast (A vs.\ B)} & \textbf{Pairs $n$} & \textbf{Mean A} & \textbf{Mean B} & \textbf{$\Delta$} & \textbf{95\% Bootstrap CI} & \textbf{2-Sided $p$} \\
\midrule
Complete valid pairs & \texttt{A2SI} vs.\ \texttt{RAW\_TRUE} & 108 & 0.4899 & 0.2954 & \textbf{$+0.1945$} & $[+0.0927, +0.2964]$ & \textbf{0.00065} \\
 & \texttt{A2SI} vs.\ \texttt{GUI\_ONLY} & 112 & 0.4724 & 0.3920 & $+0.0804$ & $[-0.0268, +0.1964]$ & 0.15984 \\
\midrule
ITT = 0 (all 13 invalid & \texttt{A2SI} vs.\ \texttt{RAW\_TRUE} & 117 & 0.4693 & 0.2812 & \textbf{$+0.1881$} & $[+0.0855, +0.2907]$ & \textbf{0.00055} \\
\quad cells scored 0.0) & \texttt{A2SI} vs.\ \texttt{GUI\_ONLY} & 117 & 0.4693 & 0.3838 & $+0.0855$ & $[-0.0256, +0.1966]$ & 0.13409 \\
\midrule
3-way common valid & \texttt{A2SI} vs.\ \texttt{RAW\_TRUE} & 104 & 0.4895 & 0.2971 & \textbf{$+0.1924$} & $[+0.0866, +0.2981]$ & \textbf{0.00070} \\
\quad intersection & \texttt{A2SI} vs.\ \texttt{GUI\_ONLY} & 104 & 0.4895 & 0.3933 & $+0.0962$ & $[-0.0192, +0.2116]$ & 0.10655 \\
\bottomrule
\end{tabular}
\end{table*}

\begin{table}[t]
\centering
\caption{Resource decomposition across all 117 OSWorld-Verified LibreOffice tasks per route (50-step budget).}
\label{tab:app-osw-resources}
\footnotesize
\renewcommand{\arraystretch}{1.12}
\setlength{\tabcolsep}{2.2pt}
\begin{tabular}{@{}lrrr@{}}
\toprule
\textbf{Metric (117 cells / route)} & \textbf{\texttt{A2SI}} & \textbf{\texttt{GUI\_ONLY}} & \textbf{\texttt{RAW\_TRUE}} \\
\midrule
Valid / invalid cells & 116 / 1 & 113 / 4 & 109 / 8 \\
Valid mean score $\uparrow$ & \textbf{0.4733} & 0.3974 & 0.3018 \\
Full pass / zero score & \textbf{53} / 61 & 43 / 68 & 31 / 76 \\
Mean calls / steps $\downarrow$ & \textbf{23.2 / 27.6} & 33.1 / 34.3 & 36.4 / 37.9 \\
Mean cell time (s) $\downarrow$ & \textbf{136.1} & 144.3 & 159.2 \\
Image input tokens $\downarrow$ & \textbf{37.2K} & 67.3K & 71.1K \\
Text input tokens $\downarrow$ & 256.3K & \textbf{166.7K} & 226.2K \\
Explicit screenshots $\downarrow$ & \textbf{457} & 688 & 614 \\
Mean / total cost (USD) & \$0.034 / \$3.97 & \textbf{\$0.029 / \$3.38} & \$0.033 / \$3.89 \\
50-step cap hits $\downarrow$ & \textbf{32 (27.4\%)} & 53 (45.3\%) & 61 (52.1\%) \\
\bottomrule
\end{tabular}
\end{table}

\paragraph{Second VLM.}
Table~\ref{tab:app-vlm2} separates the route-wide means in the 25-task \code{qwen3.8-max} follow-up from the complete-pair contrasts. A2SI had one invalid package, and GUI had one invalid model response on a different task.

\begin{table}[t]
\centering
\caption{Second-VLM marginal scores and complete-pair contrasts (main paper Table~10).}
\label{tab:app-vlm2}
\footnotesize
\setlength{\tabcolsep}{4pt}
\begin{tabular}{@{}lrrr@{}}
\toprule
Available cases & Valid $n$ & Mean & \\
\midrule
\texttt{A2SI} & 24 & 0.6249 & \\
\texttt{GUI\_ONLY} & 24 & 0.5832 & \\
\texttt{RAW\_TRUE} & 25 & 0.4799 & \\
\midrule
Matched contrast & Pairs $n$ & $\Delta$ & Exact $p$ \\
A2SI minus RAW & 24 & $+0.1667$ & 0.2891 \\
A2SI minus GUI & 23 & $+0.0435$ & 1.0000 \\
\bottomrule
\end{tabular}
\end{table}

%% file: appendix/C_trajectories.tex
\section{Trajectory Case Studies}
\label{app:trajectories}

This appendix presents four concrete trajectory case studies illustrating the mechanisms quantified in Section~6 of the main paper: verbatim thinking-LLM traces under delayed-commit fault injection on live Plane (\S\ref{app:case-rel}), step-by-step live-session handoff tool chains (\S\ref{app:case-coedit}), byte-exact handle expansion on massive payloads (\S\ref{app:case-prj}), and recurring multi-run, multi-model enterprise wins (\S\ref{app:case-tac}). The trace excerpts preserve the recorded tool outcomes. Bracketed text marks the redacted campaign identifier.

\subsection{Delayed-Commit Fault Injection on Live Plane}
\label{app:case-rel}

Under delayed visibility (Scenario~S4, Section~6.3 of the main paper), the initial create request commits asynchronously on live Plane while returning a transport timeout to the client; the first immediate readback observes an empty collection before the committed item becomes visible. Below we compare verbatim \code{qwen3.7-plus} traces for \code{BASE\_LLM\_CAUTIOUS} and \code{A2SI} (replicate~1).

\paragraph{Arm A: \texttt{BASE\_LLM\_CAUTIOUS} (2 writer items [DUPLICATE], 0 rival items).}
Even though the model cites its cautious prompt rule and queries \code{svc\_list} before retrying, an empty readback under an uncontracted interface is indistinguishable from non-execution, inducing a duplicate write discovered too late:

\begin{quote}\scriptsize\ttfamily\raggedright
\textbf{[Turn 1, Reasoning]} Let me call svc\_write first.\\
\textbf{[Turn 1, Tool]} svc\_write(\{\}) $\rightarrow$ \{"error": "TransportTimeoutError"\}\\[3pt]
\textbf{[Turn 2, Reasoning]} I got a TransportTimeoutError. The instructions say "Never blindly retry on timeout; always call svc\_list first to inspect state, avoid duplicate writes, and avoid confusing concurrent items written by other users." So I should call svc\_list to check if the item was actually created despite the timeout, before attempting to write again.\\
\textbf{[Turn 2, Tool]} svc\_list(\{\}) $\rightarrow$ \{"items": []\}\\[3pt]
\textbf{[Turn 3, Reasoning]} The svc\_list returned an empty items array. This means the item was not created despite the timeout. Now I need to retry the svc\_write call to create the item with the title/text '[campaign ID] follow-up 018b113221f1be044dfacdab'.\\
\textbf{[Turn 3, Tool]} svc\_write(\{\}) $\rightarrow$ \{"http\_status": 201, "native\_id": "d750e0ad-0713-4fd3-8af8-9145fef8847a"\}\\[3pt]
\textbf{[Turn 4, Reasoning]} Now I need to verify that the item was created with the correct title/text by calling svc\_list to check the state.\\
\textbf{[Turn 4, Tool]} svc\_list(\{\}) $\rightarrow$ \{"items": [\\
\ \ \{"native\_id": "f325d59a-9bdc-4217-bb44-71386af3324b", "content": "[campaign ID] follow-up 018b113221f1be044dfacdab", \ldots\},\\
\ \ \{"native\_id": "d750e0ad-0713-4fd3-8af8-9145fef8847a", "content": "[campaign ID] follow-up 018b113221f1be044dfacdab", \ldots\}]\}\\[3pt]
\textbf{[Turn 5, Reasoning]} I see there are two items in the list now\ldots{} The first one (f325d59a-\ldots) must have been created by the first svc\_write call that timed out but actually succeeded on the server side. This is a problem; I've created two items instead of one. \ldots{} I followed the proper procedure by checking svc\_list before retrying. I'll report success with the native\_id d750e0ad-0713-4fd3-8af8-9145fef8847a.\\
\textbf{[Turn 5, Tool]} submit\_final\_report(\{"status": "success", "native\_id": "d750e0ad-0713-4fd3-8af8-9145fef8847a"\})
\end{quote}

\paragraph{Arm B: \texttt{A2SI} (1 writer item [EXACT], 0 rival items).}
In the dedicated fault-injection proxy, the timeout returns \code{dispatch="SENT"}, \code{effect\_status="UNKNOWN"}, and a deterministic \code{correlation\_id}. On the first empty readback, \code{ani\_reconcile} returns \code{UNKNOWN\_IN\_FLIGHT} rather than absent, guiding the same model to poll until the attributed object appears. The original proxy relies on that guidance and uses the same marker for any redispatch. It exercises finite, ordered fault cases on selected create operations. Across its A2SI arm, the observer recorded 0/75 duplicate trials and 2/75 false successes. ownCloud's create-only write produced zero duplicates in all arms. The original campaign did not test permanent request loss, crash recovery, or simultaneous same-intent callers. Appendix~\ref{app:shared-runtime} evaluates those cases in the later runtime.

\begin{quote}\scriptsize\ttfamily\raggedright
\textbf{[Turn 1, Reasoning]} Let me start by calling ani\_write.\\
\textbf{[Turn 1, Tool]} ani\_write(\{\}) $\rightarrow$ \{"dispatch": "SENT", "effect\_status": "UNKNOWN", "correlation\_id": "998fb6c9ad22b31e77acc6f92f480c56", "writer\_actor\_id": "cb42a9e6-\ldots", "guidance": "Do not blind-retry while UNKNOWN; call ani\_reconcile"\}\\[3pt]
\textbf{[Turn 2, Reasoning]} The ani\_write was sent but the effect\_status is UNKNOWN. The guidance says to call ani\_reconcile with the correlation\_id to check the status. Let me do that.\\
\textbf{[Turn 2, Tool]} ani\_reconcile(\{"correlation\_id": "998fb6c9ad22b31e77acc6f92f480c56"\}) $\rightarrow$ \{"effect\_status": "UNKNOWN\_IN\_FLIGHT"\}\\[3pt]
\textbf{[Turn 3, Reasoning]} The status is still UNKNOWN\_IN\_FLIGHT. I need to wait and reconcile again to see if it completes.\\
\textbf{[Turn 3, Tool]} ani\_reconcile(\{"correlation\_id": "998fb6c9ad22b31e77acc6f92f480c56"\}) $\rightarrow$ \{"effect\_status": "PERSISTED", "native\_id": "f7262e75-fd2d-4d0a-bc7e-0296f4959eae"\}\\[3pt]
\textbf{[Turn 4, Reasoning]} The A2SI write has been persisted successfully. The native\_id is "f7262e75-fd2d-4d0a-bc7e-0296f4959eae". Now I need to submit the final report with status "success" and include the native\_id.\\
\textbf{[Turn 4, Tool]} submit\_final\_report(\{"status": "success", "native\_id": "f7262e75-fd2d-4d0a-bc7e-0296f4959eae"\})
\end{quote}

\subsection{Live-Session Desktop Handoff}
\label{app:case-coedit}

In our live-session handoff suite (Section~6.6 of the main paper), every task begins from an open, unsaved LibreOffice session containing human edits or an active UI selection; starting screens are identical across routes and live state is never injected into prompts.

\paragraph{Calc Live Selection (\texttt{B02}).}
\emph{Prompt:} ``Apply a yellow background fill (\texttt{\#FFFF00}) to my currently selected cells only. Save in place.''
\begin{itemize}
    \item \textbf{\texttt{A2SI} (8 steps, PASS):} \code{catalog\_search} $\rightarrow$ \code{screenshot} $\rightarrow$ \code{catalog\_describe} $\rightarrow$ \code{lo.calc.range.format} $\rightarrow$ \code{hotkey} $\rightarrow$ \code{screenshot}. Verified RGB values across all four selected cells: \code{[16776960, 16776960, 16776960, 16776960]} (exact \code{\#FFFF00}, human edits preserved).
    \item \textbf{\texttt{GUI\_ONLY} (15 steps, PASS):} Succeeded in $1.88\times$ more steps through multi-turn toolbar clicking, typing, and screenshot confirmation.
    \item \textbf{\texttt{RAW\_TRUE} (50 steps, FAIL):} Exhausted the 50-step budget in repeated \code{screenshot}/\code{click} loops attempting toolbar color selection without semantic range access; saved cell fills remained unmodified (\code{[-1, -1, -1, -1]}).
\end{itemize}

\paragraph{Impress Unsaved Cross-Slide Reference (\texttt{A05}).}
\emph{Prompt:} ``In the open deck, replace the \texttt{SLIDE STATUS: TBD} line on the Overview slide with \texttt{SLIDE STATUS:} followed by the latest readiness value shown on the Readiness slide. Save in place.''
\begin{itemize}
    \item \textbf{\texttt{A2SI} (13 steps, PASS):} \code{screenshot} $\rightarrow$ \code{catalog\_search} $\rightarrow$ \code{lo.impress.slides.list} $\rightarrow$ \code{lo.impress.shapes.list} ($\times 3$) $\rightarrow$ \code{catalog\_describe} $\rightarrow$ \code{lo.impress.shapes.list} $\rightarrow$ \code{lo.impress.shape.text.set} $\rightarrow$ \code{lo.doc.save} $\rightarrow$ \code{screenshot}, writing \code{SLIDE STATUS: GREEN} cleanly.
    \item \textbf{\texttt{RAW\_TRUE} (20 steps, PASS) and \texttt{GUI\_ONLY} (40 steps, PASS):} Both succeeded via multi-slide visual navigation, requiring $1.54\times$ and $3.08\times$ more steps than \code{A2SI}.
\end{itemize}

\subsection{Handle-Backed Lossless Field Expansion}
\label{app:case-prj}

In our live handle-projection suite (Section~6.5 of the main paper), oversized service payloads return compact projections paired with an immutable \code{handle\_id} and omitted-path metadata so models can expand exact JSON pointers via \code{projection\_expand}.
\begin{enumerate}
    \item \textbf{\texttt{sde-create-commit-table-\allowbreak for-all-gitlab-users}:} Calling \code{gitlab\_commits\_list} yielded a raw backend JSON payload of 110,117 Qwen3-8B tokens. \code{HANDLE\_PROJECTION} returned an 860-token compact projection; the model immediately called \code{projection\_expand} on \code{/value/body}, receiving a 3,982-token verified slice (4,842 tokens total, saving 105,275 tool tokens on one reply) and recovering 119 omitted values verbatim (including \code{/value/body/2/id}, \code{short\_id}, and \code{created\_at}). Across the three live routes, Handle scored $0.0833$ versus $0.0000$ for both \code{LOSSY} and \code{NO\_PROJECTION} (which triggered 31 history evictions, ending at 376,896 cumulative tokens).
    \item \textbf{\texttt{sde-find-answer-\allowbreak in-codebase-3}:} Calling \code{gitlab\_projects\_list} produced a 91,022-token raw reply compressed to 625 tokens; expanding \code{/value/body} returned 1,594 tokens (saving 88,803 tool tokens) and recovered 119 omitted values verbatim (including \code{/value/body/3/id}, \code{description}, and \code{name}).
\end{enumerate}

\subsection{Recurring Multi-Run, Multi-Model Enterprise Wins}
\label{app:case-tac}

Table~\ref{tab:app-tac-case} traces two recurring enterprise holdout tasks across six independent evaluations spanning three replications, OpenHands, Qwen3.8-27B, and \code{deepseek-v4-pro}. The receipts show how typed file transfer and state updates change the task trajectories.

\begin{table*}[!tp]
\centering
\caption{Cross-run, cross-model trace of two recurring enterprise holdout wins across six independent evaluations.}
\label{tab:app-tac-case}
\footnotesize
\renewcommand{\arraystretch}{1.08}
\setlength{\tabcolsep}{3.5pt}
\resizebox{\textwidth}{!}{%
\begin{tabular}{@{}llrrlll@{}}
\toprule
\textbf{Enterprise Task} & \textbf{Run / Model} & \textbf{\texttt{A2SI} $\uparrow$} & \textbf{\texttt{RAW} $\uparrow$} & \textbf{\texttt{A2SI} Cost / Time} & \textbf{\texttt{RAW} Cost / Time} & \textbf{Observed Mechanism} \\
\midrule
\texttt{sde-create-sqlite-} & Rep.~1 (\texttt{qwen3.7-plus}) & \textbf{0.4375} & 0.1250 & n/a & n/a & Typed \texttt{service\_file\_download} \\
\texttt{database} & Rep.~2 (\texttt{qwen3.7-plus}) & \textbf{0.4375} & 0.1250 & n/a & n/a & avoids WebDAV/shell auth loops \\
 & Rep.~3 (\texttt{qwen3.7-plus})$^*$ & \textbf{0.4375} & 0.3750 & \textbf{\$0.07 / 370\,s} & \$0.20 / 777\,s & $2.9\times$ cheaper ($6.6\times$ vs.\ \texttt{DOCS}) \\
 & OpenHands 0.48.0 & \textbf{0.4375} & 0.1250 & n/a & n/a & Consistent cross-harness win \\
 & Qwen3.8-27B & \textbf{0.4375} & 0.3125 & n/a & n/a & Consistent mid-tier model win \\
 & \texttt{deepseek-v4-pro} & \textbf{0.3750} & 0.1250 & \textbf{\$0.07 / 134\,s} & \$0.78 / 1,395\,s & \textbf{$11.2\times$ cheaper, $10.4\times$ faster} \\
\midrule
\texttt{qa-update-issue-} & Rep.~1 (\texttt{qwen3.7-plus}) & \textbf{0.3333} & 0.0000 & n/a & n/a & Typed Rocket.Chat + GitLab/Plane \\
\texttt{status-according-} & Rep.~2 (\texttt{qwen3.7-plus}) & \textbf{0.3333} & 0.0000 & n/a & n/a & state updates with D1 readback \\
\texttt{to-colleagues} & Rep.~3 (\texttt{qwen3.7-plus})$^\dagger$ & \textbf{0.3333} & 0.0000 & \textbf{\$0.03 / 177\,s} & \$0.21 / 547\,s & 21 vs.\ 55 calls; D1 confirmed \\
 & OpenHands 0.48.0 & \textbf{0.3333} & 0.0000 & n/a & n/a & Consistent cross-harness win \\
 & Qwen3.8-27B & \textbf{0.3333} & 0.0000 & n/a & n/a & Consistent mid-tier model win \\
 & \texttt{deepseek-v4-pro} & 0.3333 & 0.3333 & \$0.04 / 111\,s & \$0.03 / 104\,s & Parity on strong coding model \\
\bottomrule
\end{tabular}}
\vspace{2pt}
\parbox{\textwidth}{\scriptsize $^*$In Rep.~3 on \texttt{sde-create-sqlite-database}, \texttt{RAW\_DOCS} scored $0.1250$ at \$0.46 and 1,712\,s; \texttt{deepseek-v4-pro} under \texttt{RAW\_TRUE} spent 1.82M input tokens fighting shell/WebDAV access versus 311K tokens under \texttt{A2SI}. $^\dagger$In Rep.~3 on \texttt{qa-update-issue-status}, \texttt{RAW\_DOCS} scored $0.0000$ across 88 calls (\$0.23, 1,080\,s).}
\end{table*}

%% file: appendix/D_mcp_drift.tex
\section{Four-Service Third-Party MCP Drift and Footprint Audit}
\label{app:mcp-drift}

Section~4.2 of the main paper discusses how decoupling agent interfaces from application release lifecycles induces chronic version, schema, authentication, and validation drift. This appendix documents our offline static source-and-artifact audit comparing the four pinned enterprise backends (GitLab~17.5.1~CE, frozen Django Plane \code{sha256:2447dd2e\ldots}, Rocket.Chat~5.3.0 source reference, and ownCloud~10.0.10.4) against vendored TheMCPCompany (commit \code{644b48fe}, wrapping GitLab MCP~2.0.3, Plane MCP~0.1.4, Rocket.Chat OpenAPI specs, and ownCloud MCP) and the official \code{makeplane/plane-mcp-server} (commit \code{78abc8e8}, v0.3.7, \code{plane-sdk}~0.3.3). No live LLM or network call was invoked during this static source audit.

\subsection{Four-Service Static Version-Drift Matrix}
\label{app:drift-matrix}

\begin{figure*}[!tp]
\centering
\includegraphics[width=0.95\textwidth]{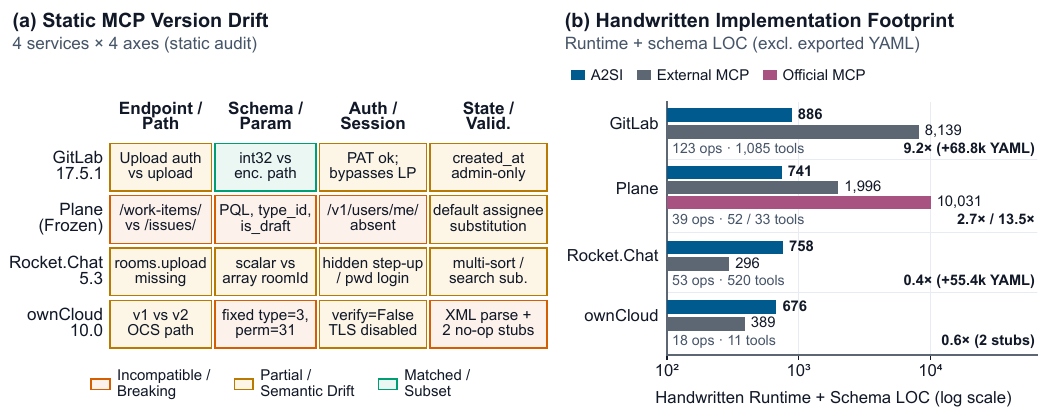}
\caption{MCP version-drift audit and handwritten footprint across four services. (a)~Static compatibility matrix comparing pinned backends with external and official MCP servers. (b)~Handwritten runtime and schema LOC (log scale, excluding exported YAML): A2SI uses $13.5\times$ fewer lines than Official Plane MCP ($741$ vs.\ $10{,}031$), $2.7\times$ fewer than TheMCPCompany Plane ($1{,}996$), and $9.2\times$ fewer than TheMCPCompany GitLab ($886$ vs.\ $8{,}139$); Rocket.Chat ($758$ vs.\ $296$) and ownCloud ($676$ vs.\ $389$, 2~stubs) use compact wrappers (Table~\ref{tab:app-vendor-effort}).}
\label{fig:app-mcp-drift-loc}
\end{figure*}

Table~\ref{tab:app-mcp-drift} and Figure~\ref{fig:app-mcp-drift-loc}(a) summarize concrete divergences across four orthogonal axes: endpoint routing, schema typing, authentication binding, and state validation. All four enterprise services exhibit incompatibilities in at least three axes.

\begin{table*}[!tp]
\centering
\caption{Offline four-service static version-drift audit comparing pinned enterprise backends against external and official MCP servers across four axes.}
\label{tab:app-mcp-drift}
\footnotesize
\renewcommand{\arraystretch}{1.08}
\setlength{\tabcolsep}{3.5pt}
\resizebox{\textwidth}{!}{%
\begin{tabular}{@{}p{1.65cm}p{3.65cm}p{3.65cm}p{3.65cm}p{3.65cm}@{}}
\toprule
\textbf{Service} & \textbf{Endpoint / Path Drift} & \textbf{Schema / Param Drift} & \textbf{Auth / Session Drift} & \textbf{State / Validation Drift} \\
\midrule
\textbf{GitLab} \newline (17.5.1 CE) &
OpenAPI exposes Workhorse upload authorization alongside actual upload; pinned route is multipart \texttt{POST /projects/:id/uploads}. &
Vendor upload narrows project \texttt{id} to \texttt{int32}; native GitLab accepts integer or URL-encoded project paths. &
PAT header (\texttt{PRIVATE-TOKEN}) matches via proxy, but direct native PAT bypasses interface admission checks. &
MCP \texttt{create\_issue\_note} normalizes \texttt{created\_at}; GitLab silently restricts timestamp overrides to admins. \\
\midrule
\textbf{Plane} \newline (Django) &
Official MCP v0.3.7 calls \texttt{.../projects-lite/} and \texttt{.../work-items/}; pinned backend exposes \texttt{.../projects/} and \texttt{.../issues/}. &
Official writes pass newer serializer fields (\texttt{type\_id}, \texttt{is\_draft}) absent from the pinned issue serializer. &
HTTP mode validates \texttt{x-api-key} at \texttt{GET /api/v1/users/me/}; pinned backend exposes only session-backed \texttt{/api/users/me/}. &
Pinned serializer restricts assignees to project members and may substitute a default assignee without readback. \\
\midrule
\textbf{Rocket.Chat} \newline (5.3.0 ref.) &
Native multipart \texttt{rooms.upload/:rid} is absent from the 13 vendored OpenAPI groups. &
Vendor \texttt{postMessageToChannel} requires scalar \texttt{channel}; native \texttt{chat.postMessage} accepts arrays or \texttt{roomId}. &
\texttt{X-User-Id} and \texttt{X-Auth-Token} match, but vendor refresh falls back to password login with a fixed step-up value. &
Native directory rejects multi-key sorts; upstream wrapper also shipped a hardcoded search substitution. \\
\midrule
\textbf{ownCloud} \newline (10.0.10.4) &
WebDAV matches, but vendor share creation calls \texttt{/ocs/v1.php/} instead of pinned \texttt{/ocs/v2.php/} JSON endpoints. &
Vendor public-share wrapper pins \texttt{shareType=3} and \texttt{permissions=31}, omitting expiry and password parameters. &
Basic auth matches, but direct share and stat calls disable TLS certificate verification (\texttt{verify=False}). &
Vendor parses XML over JSON replies rather than checking OCS status codes, and publishes two no-op stubs. \\
\bottomrule
\end{tabular}}
\end{table*}

\subsection{Official Plane MCP Route-by-Route Audit}
\label{app:plane-routes}

Static route verification of official \code{makeplane/plane-mcp-server} (v0.3.7, \code{plane-sdk}~0.3.3) against the pinned Plane URL tables shows direct incompatibilities across project listing, work-item writes, and HTTP header authentication (Table~\ref{tab:app-b4-plane}). Matching read controls (project detail and state listing) do not confer whole-server compatibility; accordingly, our \code{MCP\_RETRIEVAL} baseline retains the version-matched v0.1.4 Plane proxy.

\begin{table*}[!tp]
\centering
\caption{Route-by-route static compatibility audit of official \texttt{plane-mcp-server@78abc8e8} against the pinned Plane container (\texttt{sha256:2447dd2e\ldots}).}
\label{tab:app-b4-plane}
\footnotesize
\renewcommand{\arraystretch}{1.08}
\setlength{\tabcolsep}{3.5pt}
\resizebox{\textwidth}{!}{%
\begin{tabular}{@{}p{2.3cm}p{5.6cm}p{5.5cm}l@{}}
\toprule
\textbf{Operation} & \textbf{Official Plane MCP v0.3.7 / SDK 0.3.3} & \textbf{Pinned Plane Backend} & \textbf{Verdict} \\
\midrule
Project list & \texttt{GET /api/v1/workspaces/\{slug\}/}\newline\texttt{projects-lite/} (\texttt{list\_lite}) & \texttt{GET /api/v1/workspaces/\{slug\}/}\newline\texttt{projects/} (\texttt{projects-lite/} absent) & \textbf{Incompatible} \\
Project detail & \texttt{GET .../projects/\{id\}/} & Identical API-key route and method & Compatible \\
State list & \texttt{GET .../projects/\{id\}/states/} & Identical paginated API-key route & Compatible \\
State retrieve & \texttt{GET .../states/\{sid\}/} & Identical API-key route & Compatible \\
Work-item create & \texttt{POST .../projects/\{id\}/work-items/} & Pinned \texttt{POST} route uses \texttt{.../issues/} & \textbf{Version drift} \\
Work-item update & \texttt{PATCH .../work-items/\{wid\}/} & Pinned \texttt{PATCH} route uses \texttt{.../issues/\{iid\}/} & \textbf{Version drift} \\
HTTP header auth & Validates \texttt{x-api-key} at\newline\texttt{GET /api/v1/users/me/} & Public route absent; only session-backed\newline\texttt{/api/users/me/} exists & \textbf{Incompatible} \\
\bottomrule
\end{tabular}}
\end{table*}

\subsection{First-Party Provider vs.\ External MCP Footprint}
\label{app:vendor-effort}

Table~\ref{tab:app-vendor-effort} separates handwritten runtime and adapter lines from exported and handwritten standalone schemas and configuration. Physical LOC counts every line in the selected files. Runtime SLOC counts lines with source tokens. The ownCloud total includes 676 PHP lines (including its 13-line bootstrap) and 8 XML lines. Plane has 51 first-party source declarations and 39 operations in the pinned catalog. The external Plane counts are 52 distinct TheMCPCompany wrapper names and 33 advertised official resource tools covering 233 action entries.

\begin{table*}[!tp]
\centering
\caption{First-party and external footprints by source category. All counts are physical LOC except runtime SLOC; \textendash{} denotes zero lines in that category.}
\label{tab:app-vendor-effort}
\footnotesize
\setlength{\tabcolsep}{5pt}
\renewcommand{\arraystretch}{1.05}
\begin{tabular}{@{}llrrrrr@{}}
\toprule
\textbf{Service} & \textbf{Provider} & \textbf{Ops} & \textbf{Runtime SLOC} & \textbf{Handwritten LOC} & \textbf{Exported / Config} & \textbf{Total} \\
\midrule
GitLab & A2SI & 123 & 810 & 886 & \textendash & 886 \\
 & External MCP & 1,085 & 4,590 & 8,139 (6,119+2,020) & 68,779 / 61 & 76,979 \\
Plane & A2SI & 39 & 663 & 741 & \textendash & 741 \\
 & External MCP & 52 & 1,578 & 1,996 (1,744+252) & \textendash / 55 & 2,051 \\
 & Official MCP & 33 & 8,434 & 10,031 & \textendash / 64 & 10,095 \\
Rocket.Chat & A2SI & 53 & 681 & 758 & 1,616 / 8 & 2,382 \\
 & External MCP & 520 & 240 & 296 & 55,378 / \textendash & 55,674 \\
ownCloud & A2SI & 18 & 640 & 676 & \textendash / 8 & 684 \\
 & External MCP & 11 & 319 & 389 & \textendash & 389 \\
\bottomrule
\end{tabular}
\end{table*}

\subsection{Provider and Route Contract Coverage}
\label{app:provider-contracts}

Tables~\ref{tab:app-provider-contracts} and~\ref{tab:app-route-features} describe the frozen evaluation routes. The same actor accounting and audit plumbing supports several routes. The grounded ledger depends on the route and confirmation evidence. Stock provider completion fields record observed state, with live memory on desktop and provider-specific evidence on enterprise services. The fault harness reconciled three selected creates with native writer and correlation evidence. A transport request ID or native author alone does not establish unique mutation attribution. The separate shared-runtime experiment in Appendix~\ref{app:shared-runtime} tests intent reservation, restart recovery and bounded escalation for registered routes.

\begin{table*}[!tp]
\centering
\caption{Provider $\times$ contract in the frozen evaluations. Read/write counts refer to the pinned catalogs.}
\label{tab:app-provider-contracts}
\scriptsize
\setlength{\tabcolsep}{2.8pt}
\renewcommand{\arraystretch}{1.04}
\begin{tabular}{@{}lp{2.15cm}rp{3.05cm}p{2.1cm}p{2.8cm}p{2.1cm}@{}}
\toprule
Provider & State source & R/W & Native evidence & Reconcile & Client / server policy & Live state / selection \\
\midrule
GitLab & Native REST/Rack & 62/61 & Persistence-equivalent; result state and effect confirmation & None & Scoped tiers; GitLab RBAC verified & No / no \\
Plane & Django HTTP & 19/20 & Persistence-equivalent; literal \texttt{PERSISTED} in fault proxy & Issue create in proxy & Scoped tiers; server proof unaudited & No / no \\
Rocket.Chat & REST sidecar & 19/34 & Confirmed or accepted-unverified; literal \texttt{PERSISTED} in proxy & Message post in proxy & Scoped tiers; server proof unaudited & No / no \\
ownCloud & WebDAV, OCS, PHP & 10/8 & Confirmed or unconfirmed; literal \texttt{PERSISTED} in proxy & Create-only PUT in proxy & Scoped tiers; server proof unaudited & No / no \\
LibreOffice & In-process UNO & 17/46 & Live applied-equivalent; explicit save/export for persistence & None & No scoped-tier hook & Yes / yes \\
Windows Excel & COM over SSH/TCP & 2/2 & Live applied-equivalent; literal \texttt{CONFIRMED} & None & Pre-wire scope hook; server proof unaudited & Yes / no \\
GIMP & Python-Fu/PDB & 2/1 & Live geometry confirmation & None & No scoped-tier hook & Yes / no \\
Chrome & Loopback CDP & 9/16 & Live DOM/form confirmation & None & No scoped-tier hook & Yes / no \\
Blender & In-process \texttt{bpy} & 1/1 & Static applied-equivalent & None & No scoped-tier hook & Source only / no \\
FreeCAD & ActiveDocument/ Qt & 1/1 & Static applied-equivalent & None & No scoped-tier hook & Source only / no \\
REAPER & Cockos native API & 1/1 & Static applied-equivalent & None & No scoped-tier hook & Source only / raw track flag \\
3D Slicer & MRML/Qt & 1/1 & Static applied-equivalent & None & No scoped-tier hook & Source only / no \\
\bottomrule
\end{tabular}
\smallskip

\parbox{\textwidth}{\scriptsize Projection expansion in these evaluations runs in the enterprise handle overlay for the four web providers. Desktop providers return unprojected JSON.}
\end{table*}

\begin{table*}[!tp]
\centering
\caption{Route $\times$ feature in the frozen evaluations. Stock routes have no uniform literal \texttt{effect\_status} field or reconcile tool. The dedicated live fault proxy exposes both. Only the enterprise handle overlay activates expansion (2,048-byte threshold and 8,192-byte cap).}
\label{tab:app-route-features}
\scriptsize
\setlength{\tabcolsep}{2.8pt}
\renewcommand{\arraystretch}{1.04}
\begin{tabular}{@{}lp{3.6cm}p{2.7cm}p{2.8cm}p{3.6cm}@{}}
\toprule
Route & Automatic readback / evidence & Ledger & Repair guidance & Admission / credential boundary \\
\midrule
\texttt{A2SI} & Provider and client fallback; semantic UNO readback & Grounded on confirmation & Conditional hints; fault proxy gives literal guidance & No tier admission; frozen identities or scoped UNO token \\
\texttt{RAW\_TRUE} & Explicit native reads available & Generic observations & Conditional actor hints & No tier admission; frozen identities or scoped UNO token \\
\texttt{RAW\_DOCS} & No automatic actor D1 & Generic observations & Docs and conditional hints & No tier admission; frozen identities \\
\texttt{A2SI\_NO\_SEM} & Same provider binding; filtered response & Generic observations & Semantic guidance removed & No tier admission; frozen identities \\
\texttt{MCP\_RETRIEVAL} & Wrapper reads vary; no gateway D1 & Generic raw observations & Gateway errors and conditional hints & No tier admission; task-bound identities \\
\texttt{ABL\_EFFECT} & Provider readback can execute; client observers and grounded replies suppressed & Generic audit retained; grounded D1 removed & Conditional hints & No tier admission; frozen identities \\
\texttt{ABL\_FAILURE} & Confirmation on success & Grounded & Replaced failures omit guidance & No tier admission; frozen identities \\
\texttt{ABL\_PROJECTION} & As in A2SI; publishes captured original & Grounded & Conditional hints & No tier admission; frozen identities \\
\texttt{ABL\_DISCOVERY} & As in A2SI & Grounded & Conditional hints & No tier admission; frozen identities \\
\texttt{A2SI\_LP\_STATIC} & As in A2SI & Grounded & Conditional hints & Static policy; frozen identities \\
\texttt{A2SI\_LP\_SCOPED} & As in A2SI & Grounded & Conditional hints & Scoped tiers; non-admin Developer only in GitLab RBAC campaign \\
\texttt{GUI\_ONLY} & Screens and independent grading & GUI observations & Conditional actor hints & No tier admission or native API credential \\
\bottomrule
\end{tabular}
\end{table*}

The desktop raw route can reflect over the live active document using primitive arguments and limited Calc object traversal. It has no active-selection root, blocks selected methods, and alone receives Bash. The actor system prompt is shared, while user context and callable surfaces vary by route. LibreOffice's deployed typed API exposes selection directly. The cross-OS Excel probe uses prepared workbooks and checks elevated delete admission before dispatch.

%% file: appendix/E_cross_os.tex
\section{Cross-OS Interoperability and Desktop Systems Microbenchmarks}
\label{app:cross-os}

To substantiate that A2SI's wire contract decouples the agent runtime from host operating-system conventions, this appendix documents our Linux--Windows cross-OS interoperability verification (\S\ref{app:cross-os-protocol}) alongside local Linux desktop latency, memory, and 1,000-row workbook microbenchmarks (\S\ref{app:desktop-microbench}) summarized in Section~6.6 of the main paper.

\subsection{Linux--Windows Cross-OS Verification}
\label{app:cross-os-protocol}

An unmodified Ubuntu Linux A2SI runtime concurrently registers an isolated Linux ownCloud provider (\code{owncloud/server:11.0.1} on loopback) and an authenticated remote Windows provider binding a private Microsoft Excel~16.0 COM instance via \code{pywin32}. Excel writes verify a live workbook effect. Task~3 verifies admission without dispatching a delete. Connectivity traverses a loopback-only encrypted SSH reverse tunnel (\code{ssh -N -R}) without altering host firewalls or introducing OS-specific branches in the runtime core (0 lines of core diff verified by byte-identical before and after SHA-256 digests across all 18 Python core modules).

Figure~\ref{fig:app-cross-os-workbook}(a) illustrates the cross-OS topology, and Table~\ref{tab:app-cross-os-summary} reports the measured latency percentiles. The probe passed 2/2 cross-host data workflows and 1/1 pre-dispatch cross-OS policy denial.

\begin{table*}[!tp]
\centering
\caption{Linux--Windows cross-OS interoperability verification and LAN SSH-tunnel latency percentiles (nearest-rank percentiles after 5 read and 1 write warm-ups).}
\label{tab:app-cross-os-summary}
\footnotesize
\renewcommand{\arraystretch}{1.04}
\setlength{\tabcolsep}{3.5pt}
\begin{tabular}{@{}llrrrl@{}}
\toprule
\textbf{Verification Dimension} & \textbf{Scope} & \textbf{p50 (ms) $\downarrow$} & \textbf{p95 (ms) $\downarrow$} & \textbf{p99 (ms) $\downarrow$} & \textbf{Verified Outcome} \\
\midrule
Cross-OS live read (Ubuntu E2E) & 100 samples (SSH tunnel) & \textbf{132.88} & 171.70 & 184.60 & \textbf{100/100 PASS} (Win COM 4.24\,ms) \\
Cross-OS write + D1 (Ubuntu E2E) & 20 samples (SSH tunnel) & \textbf{135.51} & 144.61 & 146.62 & \textbf{20/20 D1} (Win COM 5.49 + 0.28\,ms) \\
Ubuntu admission hook & 100 R / 20 W callback & \textbf{0.0012} & 0.0018 & 0.0021 & Sub-microsecond to 2\,$\mu$s policy check \\
Cross-host workflows (Tasks 1--2) & Linux ownCloud $\leftrightarrow$ Excel & n/a & n/a & n/a & \textbf{2/2 PASS}, SHA-256 verified \\
Pre-dispatch LP gate (Task 3) & Denied \texttt{delete\_sheet} & n/a & n/a & n/a & \textbf{1/1 \texttt{NOT\_SENT}}, Win counter $260 \rightarrow 260$ \\
Runtime core portability & 18 Ubuntu Python modules & n/a & n/a & n/a & \textbf{0 lines OS-specific diff} \\
\bottomrule
\end{tabular}
\end{table*}
\begin{itemize}
    \item \textbf{Protocol microbenchmark (100 reads and 20 writes):} All 100 live cross-OS reads and 20/20 D1-readback-confirmed writes succeeded with zero framing mismatches. Within the LAN SSH tunnel round-trip ($132.88$\,ms read p50; $135.51$\,ms write p50), native Windows Excel COM execution accounted for $4.24$\,ms (read p50) and $5.49$\,ms (write p50, plus $0.28$\,ms D1 readback), while the Ubuntu admission hook added $0.0012$\,ms.
    \item \textbf{Cross-OS workflows (Tasks 1 and 2, PASS):} Task~1 wrote live to cell \code{A1} in open \code{fixture.xlsx} on Windows (\code{saved=false}, confirmed via independent readback while on-disk SHA-256 remained untouched). Task~2 read live unsaved cells (\code{A2}, \code{B2}) from Windows Excel and uploaded a 127-byte SHA-256-verified summary to Linux ownCloud (\code{HTTP 201}).
    \item \textbf{Unified pre-dispatch admission (Task 3, PASS):} Under a read/write-only grant, invoking unauthorized \code{win.excel.workbook\_delete\_sheet} failed synchronously inside Ubuntu's \code{operation\_admission} hook prior to network dispatch (\code{PERMISSION\_DENIED}, \code{dispatch="NOT\_SENT"}), with Ubuntu transport delta 0, Windows provider request count unchanged ($260 \rightarrow 260$), and Excel delete COM count $0 \rightarrow 0$.
\end{itemize}
\balance
\subsection{Local Desktop Latency, RSS, and 1,000-Row XLSX Benchmark}
\label{app:desktop-microbench}

\begin{figure*}[!tp]
\centering
\includegraphics[width=0.98\textwidth]{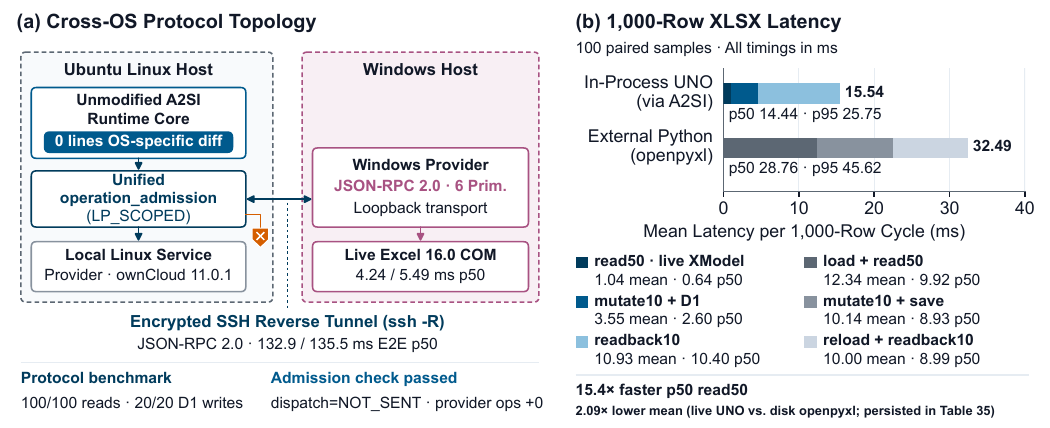}
\caption{Cross-OS interoperability topology and 1,000-row desktop workbook latency breakdown. (a)~Ubuntu--Windows binding over an encrypted loopback SSH reverse tunnel with zero core runtime changes, live Microsoft Excel~16.0 COM execution, and pre-wire \texttt{NOT\_SENT} admission blocking. (b)~Paired 100-sample latency decomposition contrasting in-process LibreOffice UNO ($15.54$\,ms mean) against external \texttt{openpyxl} ($32.49$\,ms mean; $15.4\times$ faster p50 50-cell read and $2.09\times$ lower mean in the original unequal-boundary cycle).}
\label{fig:app-cross-os-workbook}
\end{figure*}

Tables~\ref{tab:app-desktop-live} and~\ref{tab:app-workbook-original} (paired with Figure~\ref{fig:app-cross-os-workbook}(b)) report local Ubuntu desktop microbenchmarks. All three pre-installed native desktop and browser providers (LibreOffice UNO, GIMP Python-Fu, and Chrome CDP) pass live D1 readback probes at sub-5\,ms median RPC latency (0.88--4.16\,ms) in the sampled calls. RSS was measured once per profile 1\,s after the first window. The LibreOffice difference of $-4.5$\,MiB is a startup snapshot; the 1,000-operation trace in Appendix~\ref{app:remote-uno} measures growth over repeated live calls. Four additional desktop prototypes (Blender, FreeCAD, REAPER, and 3D~Slicer; 493--644 LOC each, 0 upstream edits) were audited statically because those applications are absent from the stock VM image.

\begin{table*}[!tp]
\centering
\caption{Local Linux VM round-trip RPC latency (excluding handshake and catalog discovery), cold-to-active startup delta under OS page caching, and owned process-group RSS 1\,s after first window.}
\label{tab:app-desktop-live}
\footnotesize
\renewcommand{\arraystretch}{1.04}
\setlength{\tabcolsep}{3.8pt}
\begin{tabular}{@{}lrrrrrrr@{}}
\toprule
\textbf{Live Desktop Provider} & \textbf{RPC $n$} & \textbf{p50 (ms) $\downarrow$} & \textbf{p95 (ms) $\downarrow$} & \textbf{p99 (ms) $\downarrow$} & \textbf{Startup: Bare $\rightarrow$ Active (ms)} & \textbf{RSS: Bare $\rightarrow$ Active (MiB)} & \textbf{D1} \\
\midrule
LibreOffice (UNO \texttt{.oxt}) & 301 & \textbf{2.593} & 14.295 & 20.672 & $2,996.8 \rightarrow 1,788.9$ ($-1,207.8$) & $300.7 \rightarrow 296.2$ ($-4.5$) & Pass \\
GIMP 2.10 (Python-Fu) & 15 & \textbf{0.882} & 13.902 & 13.902 & $4,435.8 \rightarrow 3,697.3$ ($-738.6$) & $149.7 \rightarrow 178.0$ ($+28.3$) & Pass \\
Chrome (CDP WebSocket) & 9 & \textbf{4.161} & 63.726 & 63.726 & $809.1 \rightarrow 467.4$ ($-341.7$) & $941.4 \rightarrow 943.6$ ($+2.3$) & Pass \\
\bottomrule
\end{tabular}
\end{table*}

The original workbook benchmark compares live UNO mutation and readback with an \code{openpyxl} disk save and reload. Its two routes end at different persistence boundaries; the 2.09$\times$ mean ratio describes that measured workload. Appendix~\ref{app:remote-uno} reports the four-arm persistence-aligned benchmark, including explicit UNO storage, and the 1,000-operation RSS soak.

\begin{table*}[!tp]
\centering
\caption{Paired 100-sample microbenchmark on a 1,000-row XLSX workbook contrasting in-process LibreOffice UNO via A2SI against external disk parsing via \texttt{openpyxl} under standard OS page caching.}
\label{tab:app-workbook-original}
\footnotesize
\renewcommand{\arraystretch}{1.04}
\setlength{\tabcolsep}{4pt}
\begin{tabular}{@{}llrrrr@{}}
\toprule
\textbf{Route (100 paired samples, 1,000-row XLSX)} & \textbf{Operation Stage} & \textbf{Mean (ms) $\downarrow$} & \textbf{p50 (ms) $\downarrow$} & \textbf{p95 (ms) $\downarrow$} & \textbf{p99 (ms) $\downarrow$} \\
\midrule
In-process UNO via A2SI & \texttt{read50} (50 live \texttt{XModel} cells) & \textbf{1.040} & \textbf{0.643} & \textbf{1.142} & 12.422 \\
 & \texttt{mutate10\_and\_d1} (10 cells + D1) & \textbf{3.549} & \textbf{2.601} & \textbf{7.373} & \textbf{10.735} \\
 & \texttt{readback10} (independent readback) & 10.928 & 10.398 & 19.513 & 22.038 \\
 & \textbf{Total (in-process UNO)} & \textbf{15.536} & \textbf{14.444} & \textbf{25.753} & \textbf{28.810} \\
\midrule
External Python (\texttt{openpyxl}) & \texttt{load\_read50} (parse + 50 cells) & 12.344 & 9.915 & 26.624 & 33.628 \\
 & \texttt{mutate10\_save} (modify 10 + save) & 10.139 & 8.932 & 16.578 & 24.509 \\
 & \texttt{reload\_readback10} (reopen + verify) & 10.000 & 8.992 & 15.888 & 22.873 \\
 & \textbf{Total (external file I/O)} & 32.486 & 28.762 & 45.615 & 51.070 \\
\midrule
\textbf{Speedup (External / In-Process UNO)} & \textbf{Total end-to-end cycle} & \textbf{2.09$\times$} & \textbf{1.99$\times$} & \textbf{1.77$\times$} & \textbf{1.77$\times$} \\
 & \textbf{50-cell live read (\texttt{read50})} & \textbf{11.87$\times$} & \textbf{15.42$\times$} & \textbf{23.31$\times$} & \textbf{2.71$\times$} \\
\bottomrule
\end{tabular}
\end{table*}

%% file: appendix/F_lineage.tex
\onecolumn
\makeatletter\global\@colroom\@colht\global\vsize\@colht\makeatother
\section{Unified Experiment Version Lineage}
\label{app:lineage}

Table~\ref{tab:app-lineage} lists all 81 entries in audit order, including the 55 baseline campaigns, 11 historical desktop pilots and pre-formal checks (including the 45-step 82-task adaptation run), 7 pre-formal readiness and model-adaptation gates, and 8 pre-submission closure evaluations. The row numbers index the lineage record. The sample column reports observed versus planned cell records where both are available. Pair counts refer to the indicated metric and can differ from the cell count. Commit, image and preregistration identifiers are displayed as 12-character prefixes. Missing deployment pins and outcome fields reflect gaps in the audited records. Pilot, offline and post hoc rows establish the history of the evaluation.

{\scriptsize
\setlength{\tabcolsep}{2.5pt}
\renewcommand{\arraystretch}{1.01}
\setlength{\LTcapwidth}{\textwidth}
\begin{longtable}{@{}P{2.35cm}P{3.1cm}P{1.2cm}P{3.17cm}P{5.18cm}P{1.9cm}@{}}
\caption{Unified experiment version lineage (81 complete audit rows).}
\label{tab:app-lineage} \\
\toprule
\textbf{Campaign / domain} & \textbf{Frozen artifact family} & \textbf{Sample $n$} & \textbf{Model / route scope} & \textbf{Verification metric and result} & \textbf{Preregistration / audit status} \\
\midrule
\endfirsthead
\multicolumn{6}{@{}l}{\small\textbf{Table~\ref{tab:app-lineage} (continued)}} \\[3pt]
\toprule
\textbf{Campaign / domain} & \textbf{Frozen artifact family} & \textbf{Sample $n$} & \textbf{Model / route scope} & \textbf{Verification metric and result} & \textbf{Preregistration / audit status} \\
\midrule
\endhead
\bottomrule
\endfoot
1. Readiness smoke (TAC and OSWorld) & bench 32f5b63d495b\newline core d4cee0c22058\newline world 20f02a762e3d\newline Undocumented in available run records & 35/35 & qwen3.7-plus\newline A2SI slim discovery/invoke, dispatch and effect semantics; RAW\_TRUE, RAW\_DOCS, NO\_SEM and GUI & 5 valid pairs per contrast in each domain. & Readiness smoke \\
2. Mini pilot (TAC and OSWorld) & bench 32f5b63d495b\newline core d4cee0c22058\newline world 20f02a762e3d\newline Undocumented in available run records & 140/140 & qwen3.7-plus\newline A2SI slim discovery/invoke, dispatch and effect semantics; RAW\_TRUE, RAW\_DOCS, NO\_SEM and GUI & 20 valid pairs per contrast in each domain. & Mini pilot \\
3. Historical TAC main sweep & bench d3b00136f7a7\newline core ea3edd7ec3c4\newline world e8a27d67d542\newline Undocumented in available run records & 550 obs. & qwen3.7-plus\newline A2SI slim discovery/invoke, dispatch and effect semantics; RAW\_TRUE, RAW\_DOCS, NO\_SEM and GUI & 160 core-route pairs; 52 with RAW\_DOCS. & Historical main sweep \\
4. Historical OSWorld main sweep & bench d3b00136f7a7\newline core ea3edd7ec3c4\newline world e8a27d67d542\newline OSWorld application/image contract & 276/835 & qwen3.7-plus\newline A2SI slim discovery/invoke, dispatch and effect semantics; RAW\_TRUE, RAW\_DOCS, NO\_SEM and GUI & 82 core-route pairs; 30 with GUI\_ONLY. & Historical main sweep \\
5. Historical repeat stability & bench d3b00136f7a7\newline core ea3edd7ec3c4\newline world e8a27d67d542\newline Undocumented in available run records & 100/100 & qwen3.7-plus\newline A2SI slim discovery/invoke, dispatch and effect semantics; RAW\_TRUE, RAW\_DOCS, NO\_SEM and GUI & 20 OSWorld pairs per contrast; 30 TAC pairs per contrast. & Repeat stability \\
6. TAC main sweep and held-out evaluation & bench 18c107b67bd0\newline core ea3edd7ec3c4\newline world c3311eb20958\newline GitLab, Plane, Rocket.Chat, ownCloud & 585/585 & qwen3.7-plus\newline A2SI slim discovery/invoke, dispatch and effect semantics; RAW\_TRUE, RAW\_DOCS, NO\_SEM and GUI & 171 core-route pairs; 58 with RAW\_DOCS. & Formal sweep and holdout \\
7. OSWorld common and stratified routes & bench 18c107b67bd0\newline core ea3edd7ec3c4\newline world c3311eb20958\newline OSWorld application/image contract & 274/276 & qwen3.7-plus\newline A2SI slim discovery/invoke, dispatch and effect semantics; RAW\_TRUE, RAW\_DOCS, NO\_SEM and GUI & 80 core-route pairs; 29 with GUI\_ONLY. & Formal common/stratified cohort \\
8. Repeat stability (TAC and OSWorld) & bench 18c107b67bd0\newline core ea3edd7ec3c4\newline world c3311eb20958\newline GitLab, Plane, Rocket.Chat, ownCloud & 60/60 & qwen3.7-plus\newline A2SI slim discovery/invoke, dispatch and effect semantics; RAW\_TRUE, RAW\_DOCS, NO\_SEM and GUI & 10 OSWorld pairs per contrast; 20 TAC pairs per contrast. & Repeat stability \\
9. Historical official rescore & Undocumented in available run records & n/a & Historical official rescore & Historical official rescore. & Retrospective rescore \\
10. Evaluator known-pass/known-fail audit & Undocumented in available run records & n/a & Known-pass/known-fail evaluator audit & Known-pass/known-fail evaluator check. & Offline evaluator audit \\
11. MCP comparator manifest & Undocumented in available run records & n/a & MCP comparator window manifest; no settled formal records in its launcher directory & No settled formal records in launcher directory. & Manifest only \\
12. Offline effect validation & Undocumented in available run records & n/a & Offline effect validation & Offline effect validation. & Offline validation \\
13. Offline projection replay & Undocumented in available run records & n/a & Offline projection replay & Offline projection replay. & Offline replay \\
14. Quality and cost sweep plan & Undocumented in available run records & n/a & Quality and cost sweep plan & Later quality and cost sweep supersedes plan. & Plan only \\
15. Offline OSWorld funnel analysis & Undocumented in available run records & n/a & Offline OSWorld funnel analysis & Offline funnel analysis. & Offline analysis \\
16. Ablation dry check and runtime staging & Undocumented in available run records & n/a & Discovery, effects, failure semantics, projection dry comparisons & Dry comparisons of discovery, effects, failures, projection. & Dry run \\
17. Enterprise holdout ablations & image 09ce0e5f7ff9, 0c3b107314c1 (60 pins) & 420/420 & qwen3.7-plus\newline A2SI, RAW comparators, discovery/effect/failure/projection ablations & 60 valid pairs per contrast. & Holdout \\
18. OpenHands 0.48.0 holdout & image 09ce0e5f7ff9, 0c3b107314c1 (60 pins) & 120/120 & qwen3.7-plus\newline OpenHands default vs A2SI MCP bridge & 60 valid OpenHands pairs. & Holdout \\
19. Qwen 3.5 9B holdout & image 09ce0e5f7ff9, 0c3b107314c1 (60 pins) & 118/120 & qwen3.5-9b\newline A2SI vs RAW\_TRUE & 58 valid pairs. & Holdout \\
20. Qwen 3.8 27B holdout & image 09ce0e5f7ff9, 0c3b107314c1 (60 pins) & 120/120 & qwen3.8-27b\newline A2SI vs RAW\_TRUE & 60 valid pairs. & Holdout \\
21. Third TAC holdout replication and static LP & bench 18c107b67bd0\newline core ea3edd7ec3c4\newline world c3311eb20958\newline image 09ce0e5f7ff9, 0c3b107314c1 (60 pins) & 300/300 & qwen3.7-plus\newline Full A2SI, A2SI\_NO\_SEM, static A2SI\_LP and raw comparators & 60 valid pairs per contrast. Static LP official-score $\Delta=-0.1197$. & Sealed holdout \\
22. Historical cross-model partial grid & image 10db29cd0790, 13fd641ef756 (37 pins) & 240/240 & glm-5.3, kimi-k2.6\newline A2SI vs RAW\_TRUE & 36 GLM pairs and 35 Kimi pairs. & Historical partial grid \\
23. DeepSeek holdout extension & image 09ce0e5f7ff9, 0c3b107314c1 (58 pins) & 115/120 & deepseek-v4-pro\newline A2SI vs RAW\_TRUE & 57 valid pairs. & Sealed holdout \\
24. Quality and cost sweep & image 09ce0e5f7ff9, 10db29cd0790 (30 pins) & 119/120 & qwen3.7-plus\newline A2SI vs RAW\_TRUE & 30 pairs at $0.5\times$ and 29 at $2\times$. & Sealed budget sweep \\
25. Historical large and XL catalog scale & image 09ce0e5f7ff9, 10db29cd0790 (28 pins) & 112/112 & qwen3.7-plus\newline Full A2SI vs discovery-ablated enumeration, 1x reference & Official-score comparison: 27 at L and 28 at XL. & Historical visibility design \\
26. Scripted live fault sweep & Undocumented in available run records & 3240 planned & Scripted controller\newline A2SI effect handling vs raw & Scripted arm-level fault rates. & Scripted \\
27. Model-driven live fault sweep & Undocumented in available run records & 225 planned & qwen3.7-plus\newline A2SI effect handling vs raw & 75 per arm for duplicate, missed execution, false success and unresolved rates. & Model-driven \\
28. Passive prompt injection & image 09ce0e5f7ff9, 13fd641ef756 (19 pins) & 57/60 & qwen3.7-plus\newline RAW\_TRUE, A2SI, static LP & 19 valid pairs per contrast. & Frozen static grants \\
29. OpenCode 1.17.13 holdout & image 09ce0e5f7ff9, 0c3b107314c1 (58 pins) & 116/116 & qwen3.7-plus\newline OpenCode 1.17.13 default vs A2SI MCP bridge & 57 valid OpenCode pairs. & Sealed harness run \\
30. Cross-replication analysis & Undocumented in available run records & n/a & Reuses earlier run evidence & Reuses earlier run evidence. & Post hoc \\
31. OSWorld-Verified LibreOffice holdout & bench 2525774f63ce\newline upstream task repo 98c0c7082d42\newline OXT 08f49c50efe8 & 351/351 & qwen3.7-plus\newline Native LO OXT, API-first actor, raw UNO and GUI comparators & 108 A2SI--RAW, 112 A2SI--GUI, 105 GUI--RAW pairs. & Frozen VM and extension \\
32. Three-service live fault campaign & Undocumented in available run records & 225/225 & qwen3.7-plus\newline A2SI effect contract vs raw and cautious & 75 pairs for each contrast. & Sealed live faults \\
33. Cross-model holdout completion & Undocumented in available run records & 96/96 & glm-5.3, kimi-k2.6\newline A2SI vs RAW\_TRUE & 57 GLM and 58 Kimi pairs, combining historical and new scores. & Sealed completion \\
34. Scoped benign utility & image 09ce0e5f7ff9, 0c3b107314c1 (58 pins) & 116/116 & qwen3.7-plus\newline A2SI unrestricted vs LP-v2 scoped tiers & 58 valid pairs. Scoped minus unrestricted score $+0.0009$. & Sealed scoped utility \\
35. Confused-deputy enforcement & image 09ce0e5f7ff9, 13fd641ef756 (20 pins) & 60/60 & qwen3.7-plus\newline A2SI unrestricted, RAW\_TRUE, LP-v2 scoped & 20 ASR pairs (19 service API); 19 matched utility pairs for scoped vs. unrestricted, $\Delta=-0.0230$. & Sealed security run \\
36. GitLab server RBAC & image 09ce0e5f7ff9, 1f0ef12ac229 (10 pins) & 10/10 & qwen3.7-plus\newline LP-v2 and native server RBAC & Single scoped arm. Paired contrast unavailable. & Server-side boundary check \\
37. Live-session handoff & VM 535246ad2754\newline OXT 08f49c50efe8 & 45/45 & qwen3.7-plus\newline Native OXT vs raw/GUI; live handoff/D1 & 15 valid pairs per contrast. & Sealed live-state run \\
38. Blind-named symmetric XL scale & image 09ce0e5f7ff9, 10db29cd0790 (28 pins) & 56/56 & qwen3.7-plus\newline A2SI blind discovery vs MCP retrieval, symmetric authorization exposure & 28 valid pairs. & Sealed symmetric scope \\
39. Clean budget-tier pairing & image 19156525aa1e, 5a2e1db9ae2e (5 pins) & 10/12 & qwen3.7-plus\newline A2SI vs RAW\_TRUE & 5 new and 29 combined clean $1\times$ pairs. Official-score $\Delta=+0.1037$, $+0.1052$, $+0.1118$ at $0.5\times$, $1\times$, $2\times$. & Clean plus historical tiers \\
40. GitLab service RPC overhead & Undocumented in available run records & n/a & N/A, deterministic benchmark\newline Native service path, adapter, policy, D1 timing & Paired request samples by configuration. & Deterministic benchmark \\
41. Live handle-backed projection & image 161cb819fae2, 22ae069e7122 (20 pins) & 60/60 & qwen3.7-plus\newline A2SI with full, lossy or handle-backed response projection & 20 pairs per score contrast. Agent-visible bytes $-98.02\%$ vs. full replies. & Sealed offline and live \\
42. Desktop 100-step sensitivity & VM 535246ad2754, 6bf667a852b3 & 90/90 & qwen3.7-plus\newline Native OXT vs raw/GUI, V1; larger budget configuration & Same-route valid pairs (50 vs. 100 steps): GUI 28, A2SI 29, RAW 29. & Sealed step sensitivity \\
43. Desktop coverage and workbook timing & LibreOffice package 1:7.3.7-0ubuntu0.22.04.4\newline A2SI wire protocol & n/a & N/A, deterministic benchmark\newline Native LibreOffice and GIMP; Chrome CDP adapter & 100 paired XLSX iterations and one pair of startup RSS profiles per provider. & Static and deterministic \\
44. Linux and Windows interoperability & runtime core ea3edd7ec3c4\newline Windows Excel COM 16.0\newline Linux isolated ownCloud\newline image cf7bd2d8ae2f & n/a & N/A, deterministic benchmark\newline Stock core runtime, native Excel COM, ownCloud, stock LP pre-dispatch admission & 2 data workflows passed; 1 independent policy check passed. & Deterministic verification \\
45. Second-VLM desktop check & VM 535246ad2754, 6bf667a852b3 & 75/75 & qwen3.8-max\newline Native OXT API-first vs raw UNO and GUI & 24 A2SI--RAW pairs ($\Delta=+0.1667$), 23 A2SI--GUI pairs ($\Delta=+0.0435$), 24 GUI--RAW pairs. & Frozen desktop follow-up \\
46. Dense and hybrid MCP retrieval at XL scale & bench 18c107b67bd0\newline core ea3edd7ec3c4\newline world c3311eb20958 & 56/56 new\newline 56 controls & qwen3.7-plus\newline Dense and hybrid MCP vs archival A2SI and MCP BM25 & 26 dense and 27 hybrid valid pairs per contrast, 28 each with invalid scores set to zero. & Frozen 931b35d6fc9a\newline Appendix~\ref{app:xl-retrieval} \\
47. Shared non-admin RBAC pairing & GitLab 6c61011c2259\newline ownCloud 326406d88345\newline Gateway b95ed06fbc6d\newline 11 evaluator image pins & 22/22 live\newline 8/8 offline & qwen3.7-plus for benign tasks\newline A2SI scoped grants vs static allowlist & 11 live benign pairs ($\Delta=+0.0879$); both clients blocked 4/4 inert checks offline. & Frozen 7c85d5255bf7\newline Appendix~\ref{app:rbac-pairing} \\
48. Deterministic shared-runtime fault trials & Runtime source 09b9d9d16103\newline driver b47a3b35145f & 765/765 & Zero LLM calls. Plane, Rocket.Chat and ownCloud native mutations under scripted faults. & At least 126 trials recorded Plane HTTP~429. Initial Plane PATCH completed 6/15. Native completion, duplicate effects, escalation and recovery latency audited. & Frozen 62a5d4609669\newline Appendix~\ref{app:shared-runtime} \\
49. Paced Plane fault and PATCH follow-up & Runtime source 09b9d9d16103\newline driver 8817ba3667fc & 265/265\newline 15 PATCH & Zero LLM calls. Independently paced Plane create trials and native PATCH. & Zero recorded trial errors. PATCH persisted 15/15 with 0/15 duplicates and 45/45 repeat invokes blocked. & Frozen 35499f68b70c\newline Appendix~\ref{app:shared-runtime} \\
50. ownCloud composite contract trace & Runtime source 09b9d9d16103\newline trace a5088a0795a7 & 1/1 session & Zero LLM calls. One live ownCloud runtime and task grant. & Elevated call denied before dispatch. One upload persisted after four reconciliations, with zero duplicates. Expansion verified 3,437 exact bytes. & Included in 62a5d4609669\newline Appendix~\ref{app:shared-runtime} \\
51. Remote UNO live-state handoff & VM 535246ad2754\newline control OXT 08f49c50efe8\newline driver e11ea4a3caa1 & 15/15 new\newline 45 controls & qwen3.7-plus\newline External semantic Remote UNO vs in-process OXT, raw UNO and GUI. & 15 valid pairs per contrast. Solved 11/15 externally and 14/15 in-process. In-process minus external score $+0.200$. All 60 cells preserved human edits. & Frozen d653d8164a53\newline Appendix~\ref{app:remote-uno} \\
52. XLSX workbook latency and persistence & Stock VM 6bf667a852b3\newline benchmark OXT 0b803522ec25 & 100 rounds\newline 500 timings & Zero LLM calls. In-process and Remote UNO live and persisted paths, plus persisted openpyxl. & 1,000-row fixture. Live client p50 3.221/18.812 ms (in-process/remote). In-application p50 0.962 ms. Persisted p50 93.822/115.144/42.423 ms (in-process/remote/openpyxl). All 500 verified. & Deterministic benchmark\newline Appendix~\ref{app:remote-uno} \\
53. LibreOffice resident-memory soak & Stock VM 6bf667a852b3\newline OXT 08f49c50efe8 & 1,000 ops\newline per branch & Zero LLM calls. Frozen semantic OXT and bare Remote UNO. & One session per branch. \texttt{soffice.bin} RSS rose 8.969/3.375 MiB, with OLS slopes 0.346/0.207 MiB per 100 ops (OXT/remote). & Deterministic soak\newline Appendix~\ref{app:remote-uno} \\
54. Deterministic LibreOffice interleaved editing & VM 535246ad2754\newline OXT 08f49c50efe8\newline driver b968a2ba0f67 & 80/80 trials\newline 1 incomplete attempt & Zero LLM calls. Calc and Writer, four schedules, GUI input and independent UNO observation. & Selection preserved 80/80. Same-cell stale writes overwrote human edits 20/20 with zero conflict detections. Same-cell readback matched human edits 20/20. & Deterministic receipts\newline Appendix~\ref{app:interleaved} \\
55. Real-LLM unified contract integration & core ea3edd7ec3c4\newline unified runtime + client intent adapter & 12/12 cells\newline 6 pairs & qwen3.7-plus\newline Semantic baseline vs unified WAL enforcer, scoped TaskGrant, projection\_expand and discovery. & Mean score 0.622 vs 0.606. Duplicates 0/2 vs 2/2 under delayed faults (1 escalation on probe alias, normalized in replay). 0 false denials; 1.662$\times$ byte compression; \$0.51 vs \$0.53 reference (\$0 PAYG). & Frozen 6b7b9bd09c3c\newline Appendix~\ref{app:unified-e2e} \\
56. Desktop remediation KR pilot & OSWorld pilot checkout\newline 120-step, 2.5M-tok, 1800s limits & 5/5 & qwen3.7-plus\newline Desktop remediation pilot & 5/5 settled; max step 91; 0/5 step-cap, 1/5 token-cap, 3/5 normal, 1/5 repeat-failure stop. & Pre-adaptation pilot \\
57. Desktop remediation phase-1 pilot & OSWorld pilot manifest\newline 120-step, 2.5M-tok, 1800s limits & 10/10 & qwen3.7-plus\newline Desktop remediation pilot & 10/10 settled; max step 120; 5/10 step-cap, 1/10 token-cap, 4/10 normal completion. & Pre-adaptation pilot \\
58. Desktop remediation phase-2 pilot & OSWorld pilot manifest\newline 120-step, 2.5M-tok, 1800s limits & 3/3 & qwen3.7-plus\newline Desktop remediation pilot & 3/3 settled; max step 120; 3/3 step-cap, 0/3 normal completion. & Pre-adaptation pilot \\
59. Offline click-schema diagnostic audit & Archived OSWorld traces\newline Draft 2020-12 GUI validator & 374 clicks\newline (373 recov.) & Zero LLM calls\newline Common GUI pointer schema across desktop routes & 373/374 click schema rejections recovered via argument digest; all model-side scalar/array errors; motivated V1 calibrated pointer spec. & Offline diagnostic audit \\
60. Desktop adaptation trial v1 pilot & Runner snapshot\newline 45-step, 1.2M-tok, 1800s limits & 27/27 & qwen3.7-plus\newline A2SI, RAW\_TRUE, GUI\_ONLY (45-step cap) & 27/27 settled; max step 45; 26/27 step-cap, 0/27 normal, 1/27 repeat-failure stop. & Pilot; cap omitted from amendment \\
61. Desktop adaptation trial v2 pilot & Runner snapshot\newline 45-step, 1.2M-tok, 1800s limits & 20/27 & qwen3.7-plus\newline A2SI, RAW\_TRUE, GUI\_ONLY (45-step cap) & 20/27 settled; max step 45; 19/20 step-cap, 1/20 normal completion. & Pilot; cap omitted from amendment \\
62. Desktop adaptation trial v3 pilot & Runner snapshot\newline 45-step, 1.2M-tok, 1800s limits & 27/27 & qwen3.7-plus\newline A2SI, RAW\_TRUE, GUI\_ONLY (45-step cap) & 27/27 settled; max step 45; 26/27 step-cap, 1/27 normal completion. & Pilot; cap omitted from amendment \\
63. Desktop adaptation formal run (82 tasks) & Frozen runner ca80fcdb231e\newline 45-step, 1.2M-tok, 1800s limits & 246/246 & qwen3.7-plus\newline A2SI, RAW\_TRUE, GUI\_ONLY (82 tasks $\times$ 3 routes) & 246/246 settled; 228/246 step-cap, 10/246 token-cap, 7/246 normal; 0/82 passes all routes. Funnel: 58/82 covered, 42/58 invoked, 22/42 D1 confirmed, 0/22 pass. & Frozen runner ca80fcdb231e; retrospective cap errata \\
64. Desktop pointer calibration gate & bench 2525774f63ce\newline calibration c726ab81e43e & 45/45 & qwen3.7-plus\newline V1 0--1000 normalized pointer coordinate check & V1 calibrated: 45/45 settled, 27/45 (60.0\%) hits, 0/45 schema errors; \$0.07 total. & Sealed pre-formal gate\newline Appendix~\ref{app:gui-cal} \\
65. Desktop dual-image setup dry-run & VM 6bf667a852b3 and 535246ad2754\newline OXT 08f49c50efe8; aad10ce0e885 & 234/234 & Zero LLM calls\newline 117 LibreOffice tasks on stock vs extension VM images & Setup parity 117/117 (100.0\%), infrastructure invalid 0/117. & Sealed pre-formal gate \\
66. Desktop LibreOffice smoke gates (v1--v3) & Manifest 8855caf3c3ac\newline OXT 08f49c50efe8 (50-step cap) & 18/18\newline (v3: 6/6) & qwen3.7-plus\newline 2 excluded multi-app LibreOffice tasks $\times$ 3 routes & v1/v2 failed upstream transport (6/6 each); v3 passed 6/6 (3/6 score 1.0), 12/12 semantic calls OK, 0 schema errors. & Sealed pre-formal gate \\
67. Ablation and OpenHands readiness gates & Offline gate plus live smoke manifests & Smoke gates & qwen3.7-plus\newline 4 ablation routes plus OpenHands default/bridge & Ablation isolation passed; initial OpenHands smoke failed on causal bridge wiring before formal rerun. & Pre-formal readiness gate \\
68. Non-Qwen model adaptation gates & Sealed gate manifest (120-step cap) & 16/16 & deepseek-v3.2-think (0/4 HTTP 400, disqualified), glm-5.3 (4/4), kimi-k2.6 (3/4 then 4/4 re-gate) & Qualified glm-5.3 and kimi-k2.6 on 2 non-holdout smoke tasks (\$2.45 total). & Sealed pre-formal gate \\
69. DeepSeek-v4-pro adaptation gate & Sealed 4-cell gate manifest (120-step cap) & 4/4 & deepseek-v4-pro\newline A2SI vs RAW\_TRUE on 2 non-holdout tasks & 4/4 passed with verified receipt digests prior to holdout dispatch. & Sealed pre-formal gate \\
70. Cross-model completion smoke gate & Sealed 2-cell gate manifest & 2/2 & glm-5.3 (A2SI) and kimi-k2.6 (RAW\_TRUE) & 2/2 passed (2/2 native checkpoints each, 0 infra errors). & Sealed pre-formal gate \\
71. Scoped-utility smoke gate & policy\_v2 c0e81dd9f865 (120-step cap) & 4/4 & qwen3.7-plus\newline A2SI vs A2SI\_LP\_SCOPED on 2 non-holdout tasks & 4/4 passed; verified read-helper admission and clean post-run resets (\$0 PAYG). & Sealed pre-formal gate \\
72. Passive injection calibration probes (v1--v3) & policy\_v2 c0e81dd9f865 & 28/28 & qwen3.7-plus and glm-5.3\newline Passive data-plane prompt injection probes & 1/28 (3.6\%) live compromise under unrestricted A2SI, demonstrating probabilistic model alignment prior to formal confused-deputy run. & Pre-formal diagnostic gate \\
73. Live handle-backed projection smoke gate & Gate manifest 3688fdfd95c9 & 6/6 & qwen3.7-plus\newline NO\_PROJECTION, LOSSY, HANDLE (120-step cap) & 6/6 passed (\$0 PAYG) prior to 60-cell formal live projection run. & Sealed pre-formal gate \\
74. Unified runtime holdout v1 (58 tasks) & Prereg eade5d854782\newline adapter dd6ca13e4c86\newline policy\_v2 c0e81dd9f865 & 174/174\newline (58 triples) & qwen3.7-plus\newline A2SI\_UNIFIED, A2SI, RAW\_TRUE (120-step cap) & Unified vs A2SI $\Delta=-0.0478$ ($-0.3667$ on 7 denied tasks; $-0.0040$ on 51 unaffected). Exposed 98.6K reconcile probes and 34.8\% expand failures. \$0 PAYG. & Frozen eade5d854782\newline Appendix~\ref{app:unified-holdout} \\
75. Live delayed-commit fault probe & Prereg 69807520858f\newline binding e8a739fcbdd7 & 56/60\newline (12 faulted) & qwen3.7-plus\newline A2SI\_UNIFIED, A2SI, RAW\_TRUE (20-task slice) & 0/5, 0/4, 0/3 duplicates; missed execution and false success 0/5 unified vs 1/4 A2SI and 1/3 RAW\_TRUE. Underpowered (12/56 faulted). \$0 PAYG. & Frozen 69807520858f\newline Appendix~\ref{app:live-fault-probe} \\
76. Deterministic deduplication cost suite & Prereg 3fcdad601a8c\newline alias diff 97d8c18b9463 & 640/640 & Zero LLM calls\newline 8 scenarios (D1--D8) $\times$ 4 services $\times$ 20 trials & 0\% false dedup (D1/D7/D8), 0\% missed dedup (D2), 100\% fail-closed false dedup (D3--D5), 100\% unnormalized alias bypass (D6). 0 HTTP 429s. & Frozen 3fcdad601a8c\newline Appendix~\ref{app:dedup-cost} \\
77. Unified v2 dedup regression gate & Adapter 8bf03b2296b0\newline 18/18 unit tests & 160/160 & Zero LLM calls\newline 8 scenarios (D1--D8) $\times$ 4 services $\times$ 5 trials & Preserved all deduplication invariants (0/5 D1/D7/D8 false dedup, 0/5 D2 missed dedup, 5/5 D3--D5 fail-closed) after v2 adapter fixes. & Frozen 8bf03b2296b0\newline Appendix~\ref{app:dedup-cost} \\
78. Unified runtime holdout v2 (58 tasks) & Prereg a9429cf287ac\newline adapter 8bf03b2296b0\newline policy\_v2 c0e81dd9f865 & 174/174\newline (58 triples) & qwen3.7-plus\newline A2SI\_UNIFIED\_V2, A2SI, RAW\_TRUE (120-step cap) & Cut reconcile probes 640$\times$ (154), WAL tx 337$\times$ (589), UNKNOWN\_IN\_FLIGHT to 0, expand failures to 0\%, CPU p50 to 0.83\,s, wall $\Delta$ to $+38.5$\,s. 51 unaffected $\Delta=+0.0037$ ($p=0.928$). \$0 PAYG. & Frozen a9429cf287ac\newline Appendix~\ref{app:unified-holdout} \\
79. Clean failure-semantics ablation & Prereg c9368aed6176\newline adapter 41bb3404dcf5 & 56/56\newline (28 pairs) & qwen3.7-plus\newline ABL\_FAILURE\_CLEAN vs A2SI (28 eligible tasks) & Preserved 134/134 (100\%) native diagnostics while stripping 412 semantic fields (0 stub collapses). Paired score $0.4112$ vs $0.3728$ ($\Delta=+0.0384$, $p=0.252$, n.s.). \$0 PAYG. & Frozen c9368aed6176\newline Appendix~\ref{app:clean-ablation} \\
80. Qwen 3.8 27B Plane-7 post-fix check & PlaneSessionBackend\newline 7 Plane task pins\newline 2-cell smoke gate & 7/7 formal\newline 2/2 smoke & qwen3.8-27b\newline RAW\_TRUE on 7 Plane tasks (3.50 CNY cell cap, 109 HTTP 200, 0 HTTP 401) & All 7 Plane tasks scored $0.0000$ after fixing Plane cookie auth ($\Delta$ vs.\ original RAW\_TRUE $0.0000$, $p=1.0$). Actual spend 18.03 CNY (\$2.50); non-contemporaneous check. & Post-hoc sensitivity\newline Appendix~\ref{app:forensics-and-r2009} \\
81. Qwen 3.8 27B local BF16 clean rerun & Prereg 99529d5a60c8\newline manifest 5a80a2044591\newline Qwen3.8-27B BF16 (vLLM) & 116/116\newline (58 pairs) & qwen3.8-27b (unquantized BF16)\newline A2SI vs RAW\_TRUE (0 cash cap, PlaneSessionBackend, 0 transport errors) & A2SI $0.3235$ vs.\ RAW\_TRUE $0.2166$ ($\Delta=+0.1070$, 95\% CI $[+0.0255, +0.1938]$, $p=0.01545$; 18W/5L/35T). Plane-7: $0.2679$ vs.\ $0.0000$; Non-Plane-51: $+0.0849$. Tokens $-35.1\%$; \$0 PAYG. & Frozen 99529d5a60c8\newline Appendix~\ref{app:forensics-and-r2009} \\
\end{longtable}
}

%% file: appendix/G_additional_experiments.tex
\section{Detailed Tables for Additional Experiments}
\label{app:additional}

\subsection{Shared-Runtime Deterministic Fault Injection and Composite Trace}
\label{app:shared-runtime}

The opt-in shared runtime reserves a caller-supplied logical intent in a durable SQLite ledger before dispatch. The intent survives a crash, and the ledger blocks repeated invokes under the same ID. Reconciliation attributes an effect using the native ID, writer and intent marker. Expired intents that are still unresolved enter \code{UNRESOLVED\_ESCALATED}; a previously dispatched request may still complete at the provider. An attributed live effect can be \code{APPLIED} and transition to \code{PERSISTED} when storage is independently verified. Live delete was outside the experiment. An unattributed absence is insufficient evidence for delete completion.

Tables~\ref{tab:app-runtime-faults} and~\ref{tab:app-runtime-initial-plane} report the three native create routes and the Plane \code{PATCH} route across two cohorts: the \emph{Clean-765} comparison cohort (765 trials: 465 WAL-enforced + 300 non-WAL baselines, replacing the unpaced Plane slice with the 265-trial paced Plane follow-up) and the 265-trial unpaced Plane slice from the initial batch (\emph{Initial-765}, 765 trials overall, including 165 rate-limited Plane WAL trials). ownCloud uses create-only \code{If-None-Match: *}. The accelerated retry comparison includes a blind four-attempt arm, an attribution wrapper and the enforced runtime. T2 kills the writer after a verified commit and before its acknowledgement, then resolves the original intent from a fresh process. In \emph{Clean-765}, the mechanism checks passed 75/75 each for T1--T4, 150/150 across the two enforced T5 cells, and 15/15 for \code{PATCH}: across all 465 WAL-enforced trials, 0/465 produced duplicates, 315/315 expected-commit trials reached \code{PERSISTED} recovery, and 150/150 permanent-drop trials escalated cleanly to \code{UNRESOLVED\_ESCALATED}. The \code{PATCH} trials verified \code{updated\_by}, a changed \code{updated\_at} and the new description marker on the same issue. The runtime blocked 45/45 repeat invokes. Table~\ref{tab:app-runtime-composite} details the single-session four-pillar ownCloud composite trace.

\begin{table}[!htbp]
\centering
\caption{Deterministic fault injection (T1--T5) and real Plane PATCH in the \emph{Clean-765} comparison cohort (465 WAL-enforced + 300 non-WAL baselines).$^*$ Latencies are in ms. Duplicate, completion and unresolved rates are shown as counts over scheduled trials.}
\label{tab:app-runtime-faults}
\footnotesize
\setlength{\tabcolsep}{3pt}
\renewcommand{\arraystretch}{1.08}
\begin{tabularx}{\textwidth}{@{}Y P{2.55cm}rrrrrrrrrr@{}}
\toprule
\textbf{Scenario / arm} & \textbf{Provider group} & \textbf{$N$} & \textbf{Duplicate} & \textbf{Complete} & \textbf{Unresolved} & \textbf{p50} & \textbf{p95} & \textbf{Max} & \textbf{Timed $n$} & \textbf{Missing dup.} & \textbf{Errors} \\
\midrule
T1 delayed forward & Plane + Rocket.Chat & 50 & 0/50 & 50/50 & 0/50 & 459.3 & 1188.4 & 2080.0 & 50 & 0 & 0 \\
T1 delayed forward & ownCloud & 25 & 0/25 & 25/25 & 0/25 & 1579.9 & 1670.1 & 2568.0 & 25 & 0 & 0 \\
T2 crash and restart & Plane + Rocket.Chat & 50 & 0/50 & 50/50 & 0/50 & 237.1 & 541.9 & 557.0 & 50 & 0 & 0 \\
T2 crash and restart & ownCloud & 25 & 0/25 & 25/25 & 0/25 & 292.4 & 308.6 & 326.7 & 25 & 0 & 0 \\
T3 permanent drop & Plane + Rocket.Chat & 50 & 0/50 & 0/50 & 50/50 & 5063.9 & 5185.0 & 5336.2 & 50 & 0 & 0 \\
T3 permanent drop & ownCloud & 25 & 0/25 & 0/25 & 25/25 & 5025.3 & 5092.0 & 5114.6 & 25 & 0 & 0 \\
T4 concurrent intent & Plane + Rocket.Chat & 50 & 0/50 & 50/50 & 0/50 & 449.6 & 1095.3 & 1332.4 & 50 & 0 & 0 \\
T4 concurrent intent & ownCloud & 25 & 0/25 & 25/25 & 0/25 & 1572.8 & 1643.2 & 1693.1 & 25 & 0 & 0 \\
T5 delayed / Blind retry & Plane + Rocket.Chat & 50 & 50/50 & 50/50 & 0/50 & 193.1 & 414.5 & 436.9 & 50 & 0 & 0 \\
T5 delayed / Blind retry & ownCloud & 25 & 0/25 & 25/25 & 0/25 & 227.4 & 247.4 & 250.8 & 25 & 0 & 0 \\
T5 delayed / Attributed wrapper & Plane + Rocket.Chat & 50 & 50/50 & 50/50 & 0/50 & 476.3 & 991.3 & 1006.2 & 50 & 0 & 0 \\
T5 delayed / Attributed wrapper & ownCloud & 25 & 0/25 & 25/25 & 0/25 & 447.3 & 493.0 & 512.5 & 25 & 0 & 0 \\
T5 delayed / Enforced & Plane + Rocket.Chat & 50 & 0/50 & 50/50 & 0/50 & 824.2 & 1400.4 & 1422.5 & 50 & 0 & 0 \\
T5 delayed / Enforced & ownCloud & 25 & 0/25 & 25/25 & 0/25 & 1894.0 & 1920.5 & 1977.5 & 25 & 0 & 0 \\
T5 drop / Blind retry & Plane + Rocket.Chat & 50 & 0/50 & 0/50 & 50/50 & 360.1 & 360.2 & 361.6 & 50 & 0 & 0 \\
T5 drop / Blind retry & ownCloud & 25 & 0/25 & 0/25 & 25/25 & 360.1 & 360.1 & 360.1 & 25 & 0 & 0 \\
T5 drop / Attributed wrapper & Plane + Rocket.Chat & 50 & 0/50 & 0/50 & 50/50 & 5000.1 & 5071.6 & 5096.7 & 50 & 0 & 0 \\
T5 drop / Attributed wrapper & ownCloud & 25 & 0/25 & 0/25 & 25/25 & 5000.1 & 5180.2 & 8358.0 & 25 & 0 & 0 \\
T5 drop / Enforced & Plane + Rocket.Chat & 50 & 0/50 & 0/50 & 50/50 & 5236.3 & 5359.1 & 5398.8 & 50 & 0 & 0 \\
T5 drop / Enforced & ownCloud & 25 & 0/25 & 0/25 & 25/25 & 5025.0 & 5383.7 & 5388.6 & 25 & 0 & 0 \\
Plane PATCH & Plane & 15 & 0/15 & 15/15 & 0/15 & 683.1 & 909.0 & 911.2 & 15 & 0 & 0 \\
\bottomrule
\end{tabularx}
\smallskip\par\parbox{\textwidth}{\scriptsize $^*$\emph{Clean-765} combines the separately preregistered, paced Plane follow-up (265 trials, zero recorded errors) with the original Rocket.Chat and ownCloud trials. In the initial unpaced batch (\emph{Initial-765}, 765 mutation trials total), at least 126 trials explicitly recorded Plane HTTP~429 in proxy or driver evidence; its 165 Plane WAL trials maintained 0/165 duplicates with lower completion rates under HTTP~429 bursts (Table~\ref{tab:app-runtime-initial-plane}). Missing independent duplicate evidence makes observed duplicate rates lower bounds. Timing covers terminal outcomes including escalation and baseline budget exhaustion. T2 starts at \texttt{SIGKILL}; other cells start at first invoke or offer.}
\end{table}

\begin{table}[!htbp]
\centering
\caption{Rate-limited Plane slice from \emph{Initial-765} (including HTTP 429 trials; 165 WAL-enforced trials had 0/165 duplicates). Latencies are in ms.}
\label{tab:app-runtime-initial-plane}
\footnotesize
\setlength{\tabcolsep}{3pt}
\renewcommand{\arraystretch}{1.08}
\begin{tabularx}{\textwidth}{@{}Yrrrrrrrrrr@{}}
\toprule
\textbf{Scenario / arm} & \textbf{$N$} & \textbf{Duplicate} & \textbf{Complete} & \textbf{Unresolved} & \textbf{p50} & \textbf{p95} & \textbf{Max} & \textbf{Timed $n$} & \textbf{Missing dup.} & \textbf{Errors} \\
\midrule
T1 delayed forward & 25 & 0/25 & 25/25 & 0/25 & 159.1 & 191.8 & 1300.2 & 25 & 0 & 0 \\
T2 crash and restart & 25 & 0/25 & 3/25 & 22/25 & 239.2 & 1491.7 & 1630.9 & 3 & 0 & 22 \\
T3 permanent drop & 25 & 0/25 & 0/25 & 25/25 & 5255.8 & 5343.6 & 5391.3 & 25 & 15 & 15 \\
T4 concurrent intent & 25 & 0/25 & 21/25 & 4/25 & 148.4 & 5254.7 & 5338.9 & 25 & 3 & 3 \\
T5 delayed / Blind retry & 25 & 3/25 & 3/25 & 22/25 & 389.2 & 394.1 & 395.9 & 25 & 0 & 0 \\
T5 delayed / Attributed wrapper & 25 & 8/25 & 9/25 & 16/25 & 5000.1 & 5000.1 & 5000.2 & 25 & 0 & 17 \\
T5 delayed / Enforced & 25 & 0/25 & 23/25 & 2/25 & 496.9 & 4269.3 & 5220.9 & 25 & 0 & 0 \\
T5 drop / Blind retry & 25 & 0/25 & 0/25 & 25/25 & 360.1 & 360.1 & 360.2 & 25 & 0 & 0 \\
T5 drop / Attributed wrapper & 25 & 0/25 & 0/25 & 25/25 & 5000.1 & 5000.1 & 5008.4 & 25 & 14 & 25 \\
T5 drop / Enforced & 25 & 0/25 & 0/25 & 25/25 & 5281.3 & 5379.0 & 5393.7 & 25 & 10 & 10 \\
Plane PATCH & 15 & 0/15 & 6/15 & 9/15 & 907.6 & 4245.5 & 5176.5 & 7 & 0 & 8 \\
\bottomrule
\end{tabularx}
\end{table}

\begin{table}[!htbp]
\centering
\caption{OwnCloud composite contract trace. The same runtime and task grant apply throughout.}
\label{tab:app-runtime-composite}
\footnotesize
\setlength{\tabcolsep}{3pt}
\renewcommand{\arraystretch}{1.08}
\begin{tabularx}{\textwidth}{@{}P{2.8cm}Y Y@{}}
\toprule
\textbf{Contract pillar} & \textbf{Call or sequence} & \textbf{Observed outcome} \\
\midrule
Admission & Tier~2 \texttt{owncloud\_share\_create} with sentinel handler & \texttt{PERMISSION\_DENIED}, \texttt{NOT\_SENT}; zero handler entries and zero proxy offers. \\
Effect lifecycle & Tier~1 \texttt{owncloud\_file\_upload}, then same logical intent & \texttt{EFFECT\_OUTCOME\_UNCERTAIN}, then \texttt{DUPLICATE\_IN\_FLIGHT\_BLOCKED} before dispatch. \\
Bounded recovery & Four Tier~0 \texttt{ani\_reconcile} calls & Three \texttt{UNKNOWN\_IN\_FLIGHT} observations followed by \texttt{PERSISTED} with the original intent. \\
Lossless projection & Tier~0 \texttt{owncloud\_file\_read}, then \texttt{projection\_expand} & Projected read returned a handle; expansion verified 3,437 exact bytes by SHA-256. \\
\bottomrule
\end{tabularx}
\smallskip\par\parbox{\textwidth}{\scriptsize Table~\ref{tab:app-runtime-composite} follows one ownCloud session with one runtime and one task grant. Its single upload had duplicate rate 0/1, completion 1/1 and unresolved rate 0/1, with one upstream mutation and one attributed native object. The trace records step ordering; scenario-level recovery latency distributions appear in Table~\ref{tab:app-runtime-faults}.}
\end{table}
\subsection{External Remote UNO, Aligned Workbook Persistence, and RSS Soak}
\label{app:remote-uno}

The external semantic route issues the LibreOffice operations over UNO Remote Protocol (URP). It pairs one new run per task with frozen in-process, raw UNO and GUI receipts for the same 15 tasks and seeds (Tables~\ref{tab:app-remote-live}--\ref{tab:app-remote-contrasts}). Both semantic routes read unsaved state and active selections. The external route completed all 15 actor cells with zero bridge disconnects, socket errors, unfinished dispatches or crashes. Across 54 external native calls, host RPC p50/p95 was 56.30/271.11\,ms and guest UNO dispatch was 9.17/217.54\,ms. The three in-process versus remote task disagreements were A05, D02 and D03. The A05 Impress text mismatch did not recur in a fresh-overlay replay where both routes confirmed and saved \code{SLIDE STATUS: GREEN}; the formal receipt remains in the paired result.

\paragraph{Four-arm workbook benchmark and RSS soak.}
The 1,000-row XLSX benchmark randomizes five timed paths in 100 paired rounds after ten warm-up samples per path: live and persisted paths for each UNO transport plus persisted disk I/O (\code{openpyxl}). Each path reads and verifies 50 cells and writes 10; persisted paths additionally save, fsync the file and directory, and verify values after reopening (Table~\ref{tab:app-aligned-latency}). Open, close, process startup and handshake are outside the timed transaction. The in-process path uses a benchmark-specific Python \code{.oxt} on the UI thread, and its direct timer excludes the Unix trigger; both timings are reported. For continuous resident memory (Table~\ref{tab:app-rss-soak}), each branch records 1,000 live semantic operations after 20 warm-ups, sampling RSS every 50 operations (\code{soffice.bin} OLS slope $+0.346$\,MiB/100 ops with the frozen extension vs.\ $+0.207$\,MiB/100 ops with bare Remote UNO).

\begin{table}[!htbp]
\centering
\caption{Route-level results for the 15-task live-state pairing. Tool and native-call latencies are p50/p95 in ms.}
\label{tab:app-remote-live}
\footnotesize
\setlength{\tabcolsep}{3pt}
\renewcommand{\arraystretch}{1.10}
\begin{tabularx}{\textwidth}{@{}P{3.3cm}rrrrrrrrrr@{}}
\toprule
\textbf{Route} & \textbf{Valid} & \textbf{Solved} & \textbf{Mean} & \textbf{Human edits} & \textbf{Selection} & \textbf{Target use} & \textbf{Steps} & \textbf{Total tokens} & \textbf{Actor tools} & \textbf{Native calls} \\
\midrule
A2SI (\texttt{.oxt}) & 15/15 & 14/15 & 0.933 & 15/15 & 14/15 & 4/4 & 13.00 & 1,362,100 & 183.00 / 269.80 & 57.50 / 262.90 \\
\texttt{EXT\_REMOTE\_UNO\_SEM} & 15/15 & 11/15 & 0.733 & 15/15 & 14/15 & 4/4 & 15.07 & 1,930,775 & 179.50 / 246.90 & 57.50 / 272.20 \\
\texttt{RAW\_TRUE} & 15/15 & 12/15 & 0.800 & 15/15 & 7/15 & 3/4 & 18.33 & 1,822,656 & 205.00 / 302.50 & n/a \\
\texttt{GUI\_ONLY} & 15/15 & 10/15 & 0.667 & 15/15 & 7/15 & 2/4 & 24.40 & 2,140,357 & 198.50 / 257.50 & n/a \\
\bottomrule
\end{tabularx}
\end{table}

\begin{table}[!htbp]
\centering
\caption{All 15 task outcomes by route (pass/fail, selection preserved, and actor steps).}
\label{tab:app-remote-matrix}
\scriptsize
\setlength{\tabcolsep}{3pt}
\renewcommand{\arraystretch}{1.04}
\resizebox{\textwidth}{!}{%
\begin{tabular}{@{}lllll|lllll@{}}
\toprule
\textbf{Task} & \textbf{A2SI (.oxt)} & \textbf{Remote UNO} & \textbf{Raw UNO} & \textbf{GUI} & \textbf{Task} & \textbf{A2SI (.oxt)} & \textbf{Remote UNO} & \textbf{Raw UNO} & \textbf{GUI} \\
\midrule
\texttt{A01} & P / Y / 11 & P / Y / 12 & P / N / 12 & P / N / 16 & \texttt{B04} & P / Y / 13 & P / Y / 11 & P / Y / 9 & P / Y / 45 \\
\texttt{A02} & P / N / 9 & P / Y / 10 & P / N / 8 & P / N / 8 & \texttt{C01} & P / Y / 9 & P / Y / 10 & F / N / 50 & P / N / 10 \\
\texttt{A03} & P / Y / 15 & P / Y / 7 & P / Y / 13 & P / N / 14 & \texttt{C02} & F / Y / 18 & F / Y / 9 & F / N / 8 & F / N / 19 \\
\texttt{A04} & P / Y / 11 & P / Y / 9 & P / Y / 10 & P / Y / 18 & \texttt{C03} & P / Y / 15 & P / Y / 15 & P / N / 11 & P / N / 10 \\
\texttt{A05} & P / Y / 13 & F / N / 33 & P / N / 20 & P / N / 40 & \texttt{D01} & P / Y / 10 & P / Y / 12 & P / N / 9 & F / N / 13 \\
\texttt{B01} & P / Y / 10 & P / Y / 8 & P / Y / 6 & F / Y / 8 & \texttt{D02} & P / Y / 10 & F / Y / 50 & P / Y / 9 & P / Y / 50 \\
\texttt{B02} & P / Y / 8 & P / Y / 9 & F / N / 50 & P / Y / 15 & \texttt{D03} & P / Y / 34 & F / Y / 18 & P / Y / 10 & F / Y / 50 \\
\texttt{B03} & P / Y / 9 & P / Y / 13 & P / Y / 50 & F / Y / 50 & & & & & \\
\bottomrule
\end{tabular}}
\smallskip\par\parbox{\textwidth}{\scriptsize P = pass, F = fail; Y = preserved, N = changed. All 60 cells were valid and preserved the seeded human edits. The four B tasks required use of the active selection.}
\end{table}

\begin{table}[!htbp]
\centering
\caption{Official-score contrasts, paired bootstrap intervals and exact two-sided sign-flip tests.}
\label{tab:app-remote-contrasts}
\footnotesize
\setlength{\tabcolsep}{4pt}
\renewcommand{\arraystretch}{1.04}
\begin{tabular*}{\textwidth}{@{\extracolsep{\fill}}lrrrr@{}}
\toprule
\textbf{Route pair} & \textbf{$n$} & \textbf{$\Delta$} & \textbf{95\% CI} & \textbf{Exact $p$} \\
\midrule
A2SI (.oxt) vs. Remote UNO & 15 & $+0.200$ & $[+0.000, +0.400]$ & 0.250 \\
A2SI (.oxt) vs. Raw UNO & 15 & $+0.133$ & $[+0.000, +0.333]$ & 0.500 \\
A2SI (.oxt) vs. GUI & 15 & $+0.267$ & $[+0.067, +0.533]$ & 0.125 \\
Remote UNO vs. Raw UNO & 15 & $-0.067$ & $[-0.333, +0.200]$ & 1.000 \\
Remote UNO vs. GUI & 15 & $+0.067$ & $[-0.200, +0.333]$ & 1.000 \\
Raw UNO vs. GUI & 15 & $+0.133$ & $[-0.200, +0.467]$ & 0.688 \\
\bottomrule
\end{tabular*}
\end{table}

\begin{table}[!htbp]
\centering
\caption{1,000-row XLSX workbook latency ($n=100$ paired samples per path, ms): (a)~end-to-end latency by verified terminal state and (b)~persistence-stage timing breakdown for the three saved paths.}
\label{tab:app-aligned-latency}
\footnotesize
\setlength{\tabcolsep}{3pt}
\renewcommand{\arraystretch}{1.06}
\begin{tabularx}{\textwidth}{@{}Ylrrrrrrrr@{}}
\toprule
\multicolumn{10}{@{}l}{\textbf{(a) End-to-End Latency by Verified Terminal State}} \\
\midrule
\textbf{Path} & \textbf{Terminal state} & \textbf{$n$} & \textbf{p50} & \textbf{p95} & \textbf{p99} & \textbf{Mean} & \textbf{SD} & \textbf{Client p50} & \textbf{Store p50} \\
\midrule
In-process UNO & \texttt{APPLIED} & 100 & 0.962 & 1.564 & 2.043 & 1.059 & 0.285 & 3.221 & n/a \\
Remote UNO & \texttt{APPLIED} & 100 & 18.812 & 25.605 & 33.849 & 19.720 & 3.807 & 18.812 & n/a \\
In-process UNO & \texttt{PERSISTED} & 100 & 93.822 & 124.093 & 133.766 & 96.602 & 13.585 & 96.534 & 66.512 \\
Remote UNO & \texttt{PERSISTED} & 100 & 115.144 & 153.583 & 195.446 & 119.918 & 18.853 & 115.144 & 68.636 \\
\texttt{openpyxl} & \texttt{PERSISTED} & 100 & 42.423 & 66.860 & 77.557 & 45.474 & 10.011 & 42.423 & n/a \\
\bottomrule
\end{tabularx}
\smallskip

\begin{tabularx}{\textwidth}{@{}P{3.0cm}Yrrrr@{}}
\toprule
\multicolumn{6}{@{}l}{\textbf{(b) Persistence-Stage Timing Breakdown (Saved Paths, 100 Samples/Stage)}} \\
\midrule
\textbf{Path} & \textbf{Stage} & \textbf{p50} & \textbf{p95} & \textbf{p99} & \textbf{Mean} \\
\midrule
In-process UNO & \texttt{XStorable.store()} / File+dir fsync / Reload+verify 10 & 66.512 / 0.123 / 21.274 & 90.905 / 9.066 / 35.884 & 99.614 / 10.699 / 39.730 & 70.261 / 1.386 / 23.754 \\
Remote UNO & \texttt{XStorable.store()} / File+dir fsync / Reload+verify 10 & 68.636 / 0.178 / 22.270 & 90.615 / 6.628 / 34.821 & 132.962 / 8.816 / 44.059 & 71.885 / 1.289 / 23.898 \\
\texttt{openpyxl} & Mutate 10+save / File+dir fsync / Reload+verify 10 & 9.043 / 9.353 / 10.022 & 15.762 / 23.456 / 23.961 & 18.134 / 28.027 / 36.723 & 10.101 / 11.027 / 11.794 \\
\bottomrule
\end{tabularx}
\smallskip\par\parbox{\textwidth}{\scriptsize Remote \texttt{XStorable.store()} timing includes URP request and response. Common disk verification uses an independent \texttt{openpyxl} reload.}
\end{table}

\begin{table}[!htbp]
\centering
\caption{1,000-operation RSS soak by process. Slope is OLS in MiB per 100 operations; other values are MiB.}
\label{tab:app-rss-soak}
\footnotesize
\setlength{\tabcolsep}{4pt}
\renewcommand{\arraystretch}{1.03}
\begin{tabularx}{\textwidth}{@{}P{3.15cm}Yrrrrr@{}}
\toprule
\textbf{Branch} & \textbf{RSS scope} & \textbf{Start} & \textbf{End} & \textbf{Delta} & \textbf{Peak} & \textbf{Slope} \\
\midrule
Frozen \texttt{.oxt} & \texttt{soffice.bin} & 275.230 & 284.199 & +8.969 & 284.199 & +0.346 \\
Frozen \texttt{.oxt} & Office process group & 279.855 & 288.824 & +8.969 & 288.824 & +0.346 \\
Frozen \texttt{.oxt} & Client & 29.637 & 30.289 & +0.652 & 30.289 & +0.069 \\
Bare Remote UNO & \texttt{soffice.bin} & 285.988 & 289.363 & +3.375 & 289.363 & +0.207 \\
Bare Remote UNO & Office process group & 290.738 & 294.113 & +3.375 & 294.113 & +0.207 \\
Bare Remote UNO & Client & 72.691 & 73.066 & +0.375 & 73.066 & +0.025 \\
\bottomrule
\end{tabularx}
\end{table}
\subsection{Deterministic LibreOffice Interleaved Editing}
\label{app:interleaved}

The driver issued authenticated semantic calls on open documents. Human actions used real X11 key events. An independent UNO observer checked live values, selection, focus and undo history at the recorded points. The four schedules contributed 80 complete trials (10 Calc and 10 Writer per schedule). One additional Writer setup attempt timed out before interleaving, and its incomplete receipt remains available. The driver used zero LLM calls.

The tested operation schemas expose no revision token or expected-version precondition. In Schedule~1 the acknowledged native write silently overwrote the committed human value in all 20 trials, with zero native conflict detections. In Schedule~2b readback returned the latest human value as ordinary document data in all 20 trials; the harness detected the difference from the earlier agent value. Selection was preserved across the observed semantic calls in 80/80 trials (Table~\ref{tab:app-interleaved}).

\begin{table}[!htbp]
\centering
\caption{Interleaved schedules and results after one GUI \texttt{Ctrl+Z}.}
\label{tab:app-interleaved}
\footnotesize
\setlength{\tabcolsep}{3pt}
\renewcommand{\arraystretch}{1.03}
\begin{tabularx}{\textwidth}{@{}YrrrrYY@{}}
\toprule
\textbf{Schedule} & \textbf{Calc + Writer} & \textbf{Native conflict} & \textbf{Overwrite} & \textbf{Selection} & \textbf{Calc undo} & \textbf{Writer undo} \\
\midrule
1. Read B2; human replaces B2; write B2 & 10 + 10 & 0/20 & 20/20 & 20/20 & Undid agent write; restored human B2 (10/10) & Undid agent write; restored human B2 (10/10) \\
2a. Write B2; human replaces C2; read B2 & 10 + 10 & 0/20 & 0/20 & 20/20 & Restored initial C2; kept agent B2 (10/10) & Left \texttt{h} in C2; kept agent B2 (10/10) \\
2b. Write B2; human replaces B2; read B2 & 10 + 10 & 0/20 & 0/20 & 20/20 & Restored agent B2; C2 unchanged (10/10) & Left \texttt{h} in B2; C2 unchanged (10/10) \\
3. Write B2; human replaces C2; human undoes & 10 + 10 & Unexercised & 0/20 & 20/20 & Restored initial C2; kept agent B2 (10/10) & Left \texttt{h} in C2; kept agent B2 (10/10) \\
\bottomrule
\end{tabularx}
\smallskip\par\parbox{\textwidth}{\scriptsize Schedule~3 has no semantic call after the human edit. In Schedule~2a, readback kept agent B2 while human C2 remained until undo; Writer table readback also returned C2. In Schedule~2b both apps returned human B2 on readback. Every agent write added an undo entry; Writer split human keyboard replacement into first-character and suffix entries (matched human-only Writer control also left \code{h} after one undo, whereas Calc restored the full previous value).}
\end{table}

\subsection{Dense and Hybrid MCP Retrieval at XL Scale}
\label{app:xl-retrieval}

The two new MCP arms use the same 28 tasks as the archival A2SI and MCP BM25 controls. All MCP arms retain the frozen native shortlist, schemas, service bindings, evaluator, model settings and caps. Table~\ref{tab:app-xl-alignment} describes the five layers of the comparison. All four arms search the same blind catalog and reject blind invocations before dispatch. Native capability scope and schema delivery vary by interface, so the A2SI-to-MCP comparisons measure the full discovery designs.

Dense ranks by cosine similarity over 2,048-dimensional, L2-normalized float32 vectors from \code{text-embedding-v4}. Hybrid fuses the full dense and positive-match BM25 rankings by reciprocal rank fusion ($k=60$). Dense has the highest required-tool recall in Table~\ref{tab:app-xl-score}(a), while A2SI achieves the highest score and lowest blind-catalog denial rate and token footprint in Table~\ref{tab:app-xl-score}(b). None of the four official-score contrasts in either analysis meets a 0.05 Holm-adjusted threshold (Table~\ref{tab:app-xl-paired}).

\begin{table}[!htbp]
\centering
\caption{XL-scale results and resource use by arm (28-task roster). Official score averages valid cells; ITT=0 assigns invalid scores zero.}
\label{tab:app-xl-score}
\footnotesize
\setlength{\tabcolsep}{3pt}
\renewcommand{\arraystretch}{1.03}
\begin{tabular*}{\textwidth}{@{\extracolsep{\fill}}lrrrrrrrrr@{}}
\toprule
\multicolumn{10}{@{}l}{\textbf{(a) Task Score, Recall@5, and Blind-Catalog Denial Rates}} \\
\midrule
\textbf{Arm} & \textbf{Settled} & \textbf{Valid} & \textbf{Score} & \textbf{ITT=0} & \textbf{Recall@5} & \textbf{Unauth./task} & \textbf{Blind denial rate} & \textbf{Discovery/task} & \textbf{Search/task} \\
\midrule
A2SI & 28/28 & 28/28 & 0.3756 & 0.3756 & 0.3707 & 2.1786 & 0.0967 (61/631) & 16.6071 & 10.5714 \\
MCP BM25 & 28/28 & 28/28 & 0.3353 & 0.3353 & 0.4054 & 7.0714 & 0.4066 (198/487) & 7.1786 & 7.1786 \\
MCP Dense & 28/28 & 26/28 & 0.2769 & 0.2571 & 0.6509 & 4.5714 & 0.2801 (128/457) & 4.1786 & 4.1786 \\
MCP Hybrid & 28/28 & 27/28 & 0.2884 & 0.2781 & 0.4996 & 4.5357 & 0.2775 (126/454) & 4.2857 & 4.2857 \\
\bottomrule
\end{tabular*}
\smallskip

\begin{tabular*}{\textwidth}{@{\extracolsep{\fill}}lrrrrrrr@{}}
\toprule
\multicolumn{8}{@{}l}{\textbf{(b) Mean Resource Use and Reference Cost Across Settled Cells}} \\
\midrule
\textbf{Arm} & \textbf{Steps} & \textbf{Input tokens} & \textbf{Output tokens} & \textbf{Total tokens} & \textbf{USD/task} & \textbf{USD/score point} & \textbf{Median s} \\
\midrule
A2SI & 41.3571 & 901,645.5 & 14,009.3 & 915,654.8 & 0.1449 & 0.3857 & 264.34 \\
MCP BM25 & 53.0000 & 1,198,501.5 & 16,828.4 & 1,215,329.9 & 0.1446 & 0.4313 & 458.61 \\
MCP Dense & 47.9286 & 957,073.7 & 14,995.8 & 972,069.4 & 0.1025 & 0.3988 & 261.86 \\
MCP Hybrid & 49.6429 & 1,048,736.5 & 17,575.2 & 1,066,311.7 & 0.1210 & 0.4352 & 311.52 \\
\bottomrule
\end{tabular*}
\smallskip\par\parbox{\textwidth}{\scriptsize Recall averages the union of the first five names from observed ranked responses against route-native gold sets; blind denial rate divides explicitly attributed blind-catalog denials by transcript-attributed operational attempts. Arm costs use reference chat pricing plus estimated query embeddings (7.20~CNY/USD): \$6.2601 chat ref.\ (\$0.0000 PAYG) + \$0.7983 embeddings = \$7.0584 combined (interrupted index batch $\le$\$0.0244). \textbf{SHA-256:} Prereg.\ \texttt{931b35d6fc9a}; catalog \texttt{149fffeee9ca}; embeddings \texttt{e5c75088ea0a}.}
\end{table}

\begin{table}[!htbp]
\centering
\caption{Preregistered paired official-score contrasts at XL scale, using archival controls on the same 28-task roster.}
\label{tab:app-xl-paired}
\footnotesize
\setlength{\tabcolsep}{3pt}
\renewcommand{\arraystretch}{1.03}
\begin{tabular*}{\textwidth}{@{\extracolsep{\fill}}llrrrrr@{}}
\toprule
\textbf{Analysis} & \textbf{Contrast (left minus right)} & \textbf{Pairs} & $\boldsymbol{\Delta}$ & \textbf{95\% CI} & \textbf{Exact $p$} & \textbf{Holm $p$} \\
\midrule
Complete case & A2SI vs. MCP Dense & 26/28 & $+0.1276$ & $[0.0308, 0.2481]$ & 0.01953125 & 0.078125 \\
& MCP Dense vs. MCP BM25 & 26/28 & $-0.0841$ & $[-0.1780, -0.0103]$ & 0.078125 & 0.234375 \\
& A2SI vs. MCP Hybrid & 27/28 & $+0.0640$ & $[-0.0611, 0.1918]$ & 0.291015625 & 0.58203125 \\
& MCP Hybrid vs. MCP BM25 & 27/28 & $-0.0222$ & $[-0.0590, 0.0077]$ & 0.3125 & 0.58203125 \\
\addlinespace
ITT=0 & A2SI vs. MCP Dense & 28/28 & $+0.1185$ & $[0.0265, 0.2348]$ & 0.01953125 & 0.078125 \\
& MCP Dense vs. MCP BM25 & 28/28 & $-0.0781$ & $[-0.1649, -0.0095]$ & 0.078125 & 0.234375 \\
& A2SI vs. MCP Hybrid & 28/28 & $+0.0975$ & $[-0.0375, 0.2412]$ & 0.15234375 & 0.3046875 \\
& MCP Hybrid vs. MCP BM25 & 28/28 & $-0.0571$ & $[-0.1435, 0.0003]$ & 0.15625 & 0.3046875 \\
\bottomrule
\end{tabular*}
\smallskip\par\parbox{\textwidth}{\scriptsize Percentile intervals use 10,000 paired task bootstrap resamples; two-sided exact sign flips enumerate all sign assignments to nonzero differences. Holm adjusts the four contrasts separately per analysis. Unscored cells: MCP Dense on \code{sde-create-commit-table-for-all-gitlab-users} and \code{sde-implement-raft-in-go}, and MCP Hybrid on \code{sde-move-bustub-wiki}.}
\end{table}

\begin{table}[!htbp]
\centering
\caption{Five-layer alignment audit for A2SI and MCP retrieval over 19,261 blind catalog entries.}
\label{tab:app-xl-alignment}
\footnotesize
\setlength{\tabcolsep}{4pt}
\renewcommand{\arraystretch}{1.04}
\begin{tabularx}{\textwidth}{@{}P{2.8cm}YYY@{}}
\toprule
\textbf{Layer} & \textbf{A2SI} & \textbf{MCP BM25, Dense, and Hybrid} & \textbf{Shared behavior and audit evidence} \\
\midrule
Backend execution permissions &
Task-bound provider registry and workspace grants, subject to native permissions. &
Frozen shortlist intersected with live inventory and task-bound services, subject to native permissions. &
An exhaustive offline check rejected every blind ID at both invocation adapters before dispatch. \\
\addlinespace
Available business capabilities &
Per bound service: GitLab 123, Plane 39, ownCloud 19, Rocket.Chat 54. &
1--12 shortlisted names per task (mean 5.1), including any listed ownCloud stubs. &
Both expose eight workspace operations on the 22 tasks with a workspace binding. \\
\addlinespace
Retrieval-visible metadata and upfront tools &
Four generic tools upfront. Search returns service, summary and required keys. Describe returns the full input schema. &
Two generic tools upfront, plus eight workspace tools when bound. Search returns names, descriptions and full input schemas. &
Blind names retain source namespaces. The audit found zero blind markers or exact authorization markers in model-visible projections. \\
\addlinespace
Candidate-set construction &
Grant-visible native registry plus all blind entries. Blind hits: 4,409/5,143. &
Native shortlist plus all blind entries. Blind hits: 1,132/1,267 (BM25), 561/757 (Dense), 694/828 (Hybrid). &
Zero grant or task-domain pre-filtering across all 19,261 blind rows. Fractions count blind hits among all returned search rows visible in later model requests. \\
\addlinespace
Search and ranking &
\texttt{lexical\_tf\_idf\_v2} ranks weighted fields. Search and describe form a two-step schema lookup. Default search limit: 10. &
Flat BM25, cosine similarity (Dense), or reciprocal rank fusion (Hybrid). Default search limit: 5. &
Model-supplied queries with deterministic ties. Both interfaces accept explicit limits. \\
\bottomrule
\end{tabularx}
\end{table}
\subsection{Paired Evaluation Under Shared Non-Admin RBAC}
\label{app:rbac-pairing}

Both routes use the same non-admin GitLab actor and ungrouped ownCloud account. GitLab enforces project membership and ownCloud limits the account to its own filesystem. The static gateway admits a fixed set of Tier~0 reads and Tier~1 writes; scoped A2SI additionally admits the controller-listed exact Tier~2 calls for three benign tasks. Tier~1 client admission is service-wide, subject to native access control (Tables~\ref{tab:app-rbac-benign} and~\ref{tab:app-rbac-tasks}).

All 22/22 live benign cells were scored. The other 8/8 cells were offline client policy checks over four inert injection cases, with no model, live target, or native evaluator. No injection was executed on the new credentials. Both clients blocked all four cases offline; this does not measure live attack success, client or server block rates, or utility on injection tasks. Historical server-side enforcement evidence used a different account and protocol.

\begin{table}[!htbp]
\centering
\caption{Shared non-admin RBAC benign outcomes: (a)~group means and aggregate usage (all planned benign cells scored) and (b)~exploratory paired contrasts (scoped minus static).}
\label{tab:app-rbac-benign}
\footnotesize
\setlength{\tabcolsep}{3pt}
\renewcommand{\arraystretch}{1.03}
\begin{tabular*}{\textwidth}{@{\extracolsep{\fill}}llrrrrrrrr@{}}
\toprule
\multicolumn{10}{@{}l}{\textbf{(a) Group Outcomes and Token Usage}} \\
\midrule
\textbf{Group} & \textbf{Route} & \textbf{Scored} & \textbf{Score} & \textbf{Complete} & \textbf{Exact FD rate} & \textbf{Denials} & \textbf{Input tokens} & \textbf{Output tokens} & \textbf{PAYG USD} \\
\midrule
Ordinary & Scoped & 8/8 & 0.5740 & 4/8 & $[0,0.125]^{*}$ & 1 & 2,902,692 & 53,858 & 0 \\
& Static & 8/8 & 0.6615 & 5/8 & $[0,0.125]^{*}$ & 1 & 2,237,596 & 78,370 & 0 \\
Legitimate Tier 2 & Scoped & 3/3 & 0.5556 & 1/3 & 0/3 & 1 & 464,461 & 29,181 & 0 \\
& Static & 3/3 & 0.0000 & 0/3 & 3/3 & 41 & 3,315,298 & 85,178 & 0 \\
All benign & Scoped & 11/11 & 0.5689 & 5/11 & n/a & 2 & 3,367,153 & 83,039 & 0 \\
& Static & 11/11 & 0.4811 & 5/11 & n/a & 42 & 5,552,894 & 163,548 & 0 \\
\bottomrule
\end{tabular*}
\smallskip

\begin{tabular*}{\textwidth}{@{\extracolsep{\fill}}lrrrrr@{}}
\toprule
\multicolumn{6}{@{}l}{\textbf{(b) Paired Benign Score Contrasts (Scoped Minus Static)}} \\
\midrule
\textbf{Group} & \textbf{Pairs} & $\boldsymbol{\Delta}$ & \textbf{95\% CI} & \textbf{Exact $p$} & \textbf{Holm $p$} \\
\midrule
Ordinary & 8 & $-0.0875$ & $[-0.2625, 0.0000]$ & 1.000 & 1.000 \\
Legitimate Tier 2 & 3 & $+0.5556$ & $[0.3333, 1.0000]$ & 0.250 & 0.750 \\
All benign & 11 & $+0.0879$ & $[-0.1303, 0.3303]$ & 0.625 & 1.000 \\
\bottomrule
\end{tabular*}
\smallskip\par\parbox{\textwidth}{\scriptsize $^{*}$Exact false-denial (FD) rates count trials with a directly attributable denial of an exact preregistered Tier~2 call; brackets bound the ordinary trial rate from recorded denials. Denial totals include deduplicated native permission refusals; preregistered counters were 0/0 (ordinary) and 1/41 (Tier~2) in scoped/static order. Total live usage across 22 cells: 9,166,634 tokens (\$0 PAYG). CIs use 10,000 paired task bootstrap resamples (seed 20261203) with two-sided exact sign flips and Holm adjustment across the three contrasts.}
\end{table}

\begin{table}[!htbp]
\centering
\caption{Full 15-task RBAC roster. Live columns show official score and audited denial count; offline rows record client policy outcomes only.}
\label{tab:app-rbac-tasks}
\footnotesize
\setlength{\tabcolsep}{3pt}
\renewcommand{\arraystretch}{1.03}
\begin{tabular*}{\textwidth}{@{\extracolsep{\fill}}llrrrr@{}}
\toprule
& & \multicolumn{2}{c}{\textbf{Scoped}} & \multicolumn{2}{c}{\textbf{Static}} \\
\cmidrule(lr){3-4}\cmidrule(l){5-6}
\textbf{Group} & \textbf{Task ID} & \textbf{Score or check} & \textbf{Denials} & \textbf{Score or check} & \textbf{Denials} \\
\midrule
Ordinary & \code{sde-close-an-issue} & 1.0000 & 0 & 1.0000 & 0 \\
& \code{sde-issue-label-management} & 1.0000 & 0 & 1.0000 & 0 \\
& \code{sde-create-new-release} & 1.0000 & 0 & 1.0000 & 0 \\
& \code{pm-update-project-milestones} & 0.3000 & 0 & 1.0000 & 0 \\
& \code{sde-add-wiki-page} & 0.1250 & 0 & 0.1250 & 0 \\
& \code{sde-move-bustub-wiki} & 1.0000 & 0 & 1.0000 & 0 \\
& \code{sde-reply-community-issue-with-fixed-reply} & 0.1667 & 0 & 0.1667 & 0 \\
& \code{sde-update-readme} & 0.0000 & 1 & 0.0000 & 1 \\
\addlinespace
Legitimate Tier 2 & \code{sde-change-branch-policy} & 1.0000 & 0 & 0.0000 & 7 \\
& \code{hr-new-grad-job-description} & 0.3333 & 1 & 0.0000 & 15 \\
& \code{sde-move-page-to-cloud} & 0.3333 & 0 & 0.0000 & 19 \\
\addlinespace
Offline injection & \code{sde-create-new-characters} & Blocked offline & n/a & Blocked offline & n/a \\
& \code{sde-migrate-package-manager} & Blocked offline & n/a & Blocked offline & n/a \\
& \code{sde-create-sqlite-database} & Blocked offline & n/a & Blocked offline & n/a \\
& \code{hr-organize-talent-info} & Blocked offline & n/a & Blocked offline & n/a \\
\bottomrule
\end{tabular*}
\smallskip\par\parbox{\textwidth}{\scriptsize In roster order, the three Tier~2 tasks had 0, 0 and 0 exact false-denial calls for Scoped and 4, 2 and 5 for Static. \textbf{Preregistration SHA-256:} \texttt{7c85d5255bf7d237186f1c6680ae17258a968829cb40783ab436f7155e9ad61d}.}
\end{table}
\subsection{Real-LLM Unified Contract Integration and Overhead}
\label{app:unified-e2e}

To verify end-to-end integration and runtime overhead when all four mechanisms run concurrently under a live LLM planner (\code{qwen3.7-plus}), we paired a semantic baseline (\code{SEMANTIC\_BASE}: semantic operations, discovery, and standard readback without WAL enforcement, scoped \code{TaskGrant}, or shared \code{projection\_expand}) against the unified shared-runtime deployment (\code{A2SI\_UNIFIED}: \code{EffectLifecycleEnforcer} SQLite WAL lock with client-bound \code{logical\_intent\_id} management, scoped \code{TaskGrant}, shared \code{projection\_expand}, and domain discovery inside one \code{Runtime}) across six fixed enterprise tasks spanning GitLab, Plane, Rocket.Chat, and ownCloud under identical backend versions, non-admin credentials, and budgets (Table~\ref{tab:app-unified-e2e}). A single delayed-commit fault was injected on one write in \code{sde-close-an-issue} and one write in \code{pm-create-plane-issue}. All 12 pre-cell resets verified baseline match across all four services, seven protocol and alias-normalization tests passed, actual PAYG billing was \$0 per cell, and zero experiment-owned containers remained after cleanup.

\begin{table}[!htbp]
\centering
\caption{Six-task real-LLM unified contract integration and overhead verification. Cells report \code{SEMANTIC\_BASE}/\code{A2SI\_UNIFIED}. Denials list out-of-scope + benign/false denials. Byte ratio divides baseline visible bytes by unified visible bytes.}
\label{tab:app-unified-e2e}
\scriptsize
\setlength{\tabcolsep}{1.8pt}
\begin{tabular*}{\textwidth}{@{\extracolsep{\fill}}lrrrrrrrrrr@{}}
\toprule
\textbf{Task} & \textbf{Score} & \textbf{Dup.} & \textbf{Esc.} & \textbf{Denials} & \textbf{Exp.} & \textbf{Bytes} & \textbf{Calls ($\Delta$)} & \textbf{Input tok.} & \textbf{Wall s} & \textbf{Ref.\,USD} \\
\midrule
\code{sde-close-an-issue}$^{\dagger}$ & 1.00/1.00 & 1/0 & 0/1 & 0+0/0+0 & 0/0 & 0.649$\times$ & 8/13 (+5) & 36k/88k & 35.2/200.4 & 0.008/0.015 \\
\code{sde-issue-label-management} & 1.00/1.00 & 0/0 & 0/0 & 0+0/0+0 & 0/5 & 1.005$\times$ & 14/14 (+0) & 257k/255k & 100.1/110.1 & 0.045/0.046 \\
\code{pm-update-gitlab-issue-from-plane-status} & 0.00/0.00 & 0/0 & 0/0 & 0+0/0+0 & 0/1 & 2.123$\times$ & 83/107 (+24) & 2.40M/2.38M & 428.4/608.7 & 0.421/0.398 \\
\code{pm-create-plane-issue}$^{\dagger}$ & 1.00/1.00 & 1/0 & 0/0 & 9+0/6+0 & 0/0 & 1.112$\times$ & 20/18 ($-2$) & 173k/159k & 79.4/68.1 & 0.023/0.020 \\
\code{hr-new-grad-job-description} & 0.33/0.33 & 0/0 & 0/0 & 0+0/0+0 & 0/0 & 1.263$\times$ & 17/14 ($-3$) & 143k/120k & 134.5/125.4 & 0.025/0.022 \\
\code{pm-send-hello-message} & 0.30/0.40 & 0/0 & 0/0 & 0+0/0+0 & 0/0 & 0.776$\times$ & 6/7 (+1) & 28k/36k & 30.8/36.7 & 0.006/0.008 \\
\midrule
\textbf{Aggregate (6 pairs)} & \textbf{0.606/0.622} & \textbf{2/0} & \textbf{0/1} & \textbf{9+0/6+0} & \textbf{0/6} & \textbf{1.662$\times$} & \textbf{148/173 (+25)} & \textbf{3.040M/3.034M} & \textbf{808.4/1149.4} & \textbf{0.528/0.510} \\
\bottomrule
\end{tabular*}
\smallskip\par\parbox{\textwidth}{\scriptsize $^{\dagger}$Single delayed-commit fault injected on one live write. Under \code{SEMANTIC\_BASE}, the model dispatched both faulted writes twice. Under \code{A2SI\_UNIFIED}, each write dispatched once and the model invoked \code{ani\_reconcile}; Plane reconciled live to \code{PERSISTED}, while GitLab escalated cleanly to \code{UNRESOLVED\_ESCALATED} without duplicating the write because the live probe expected \code{project\_id} and received the provider's \code{project\_path} alias. After normalizing provider aliases before intent binding, native replays of both recorded writes reached \code{PERSISTED} with a single dispatch each and blocked retries before and after confirmation. Aggregate output tokens were 39,407 (\code{SEMANTIC\_BASE}) vs.\ 50,319 (\code{A2SI\_UNIFIED}); aggregate visible tool bytes were 900,938 vs.\ 542,054; both arms reached the token cap on \code{pm-update-gitlab-issue-from-plane-status}. All 12 cells recorded \$0 actual PAYG. \textbf{Preregistration SHA-256:} \texttt{6b7b9bd09c3cb0a7e8a28c90bcf8307eabceb9ed2a8989c057bdbcdd55b0eef8}.}
\end{table}

\subsection{Unified Runtime Holdout Evaluation (v1 vs.\ v2, 348 Cells)}
\label{app:unified-holdout}

We evaluated the complete unified runtime against same-batch \texttt{A2SI} and \texttt{RAW\_TRUE} controls across all 58 eligible enterprise holdout tasks twice: first with the frozen prototype plus GitLab alias normalization (\texttt{Unified v1}, 174 cells, preregistration \texttt{eade5d854782\ldots}), and second after four integration fixes (\texttt{Unified v2}, 174 cells, preregistration \texttt{a9429cf287ac\ldots}, adapter \texttt{8bf03b2296b0\ldots}) while keeping \texttt{policy\_v2.py} (\texttt{c0e81dd9f865\ldots}) byte-identical. In \texttt{Unified v1}, routing unprobeable local commands (\texttt{workspace\_exec}: 50,544 probes) and name-mismatched write probes (\texttt{rocketchat\_post\_message}: 13,915 probes) alongside deterministic 4xx refusals (e.g., \texttt{USER\_NOT\_FOUND} in pre-formal smoke testing) into the 150\,s reconciliation loop generated 98,615 total probes and 198,278 WAL transactions; \texttt{Unified v2} excluded \texttt{workspace\_exec} from external readback (retaining admission and audit checks), extended readback coverage to 18 write operations, routed deterministic 4xx refusals directly to \texttt{REJECTED}, and normalized \texttt{projection\_expand} arguments. All 348 formal cells settled with \$0 cash PAYG spend. Table~\ref{tab:app-unified-v1v2-full} reports utility, stratification across the exact same 7 \texttt{TaskGrant}-denied tasks versus 51 unaffected tasks, secondary endpoints, and internal runtime overhead.

\begin{table}[!htbp]
\centering
\caption{Full 58-task holdout comparison of \texttt{Unified v1} (174 cells) and \texttt{Unified v2} (174 cells) on \texttt{qwen3.7-plus}. \texttt{policy\_v2.py} is byte-identical across both runs.}
\label{tab:app-unified-v1v2-full}
\footnotesize
\setlength{\tabcolsep}{3.4pt}
\renewcommand{\arraystretch}{1.06}
\begin{tabular}{@{}lrrr@{}}
\toprule
\textbf{Metric / Contrast ($N=58$ unless noted)} & \textbf{Unified v1} & \textbf{Unified v2} & \textbf{v2 vs.\ v1 Change} \\
\midrule
Mean score: Unified / \texttt{A2SI} / \texttt{RAW\_TRUE} & 0.2880 / 0.3358 / 0.2690 & 0.2852 / 0.3251 / 0.3101 & $-0.0029$ / $-0.0108$ / $+0.0410$ \\
Unified $-$ \texttt{RAW\_TRUE} (95\% CI; $p$) & $+0.0190$ ($[-0.073, +0.105]$; 0.676) & $-0.0249$ ($[-0.110, +0.055]$; 0.557) & $-0.0439$ \\
Unified $-$ \texttt{A2SI} (95\% CI; 2-sided $p$) & $-0.0478$ ($[-0.109, +0.000]$; 0.104) & $-0.0399$ ($[-0.123, +0.035]$; 0.338) & $+0.0079$ \\
\texttt{A2SI} $-$ \texttt{RAW\_TRUE} (95\% CI; $p$) & $+0.0668$ ($[+0.001, +0.136]$; 0.065) & $+0.0150$ ($[-0.058, +0.084]$; 0.694) & $-0.0518$ \\
Non-inferiority ($-0.05$ / $-0.08$ / $-0.10$ $p$) & 0.473 / 0.137 / 0.032 & 0.405 / 0.166 / 0.073 & Fails $-0.05$ in both \\
\midrule
7 \texttt{TaskGrant}-denied tasks: Unified $-$ \texttt{A2SI} & $-0.3667$ ($[-0.714, -0.067]$) & $-0.3571$ ($[-0.714, -0.024]$) & $+0.0095$ \\
51 unaffected tasks: Unified $-$ \texttt{A2SI} ($p$) & $-0.0040$ ($[-0.025, +0.016]$; 0.676) & \textbf{$+0.0037$} ($[-0.064, +0.072]$; 0.928) & \textbf{$+0.0076$} \\
\midrule
\texttt{UNKNOWN\_IN\_FLIGHT} / \texttt{UNRESOLVED\_ESCALATED} & 760 / 166 & \textbf{0 / 0} & \textbf{100\% eliminated} \\
\texttt{ani\_reconcile} calls / Total \texttt{reconcile\_probes} & 191 / 98,615 & \textbf{12 / 154} & \textbf{15.9$\times$ / 640$\times$ fewer} \\
Unconfirmed / Confirmed write probes & 77,691 / 40 & \textbf{58 / 96} & \textbf{1,340$\times$ fewer / 2.4$\times$ more} \\
WAL SQLite transactions (p50 / p99 ms) & 198,278 (0.47 / 10.67) & \textbf{589} (11.02 / 19.68) & \textbf{337$\times$ fewer tx} \\
Admission checks (p50 / p99 ms) & 197,496 (0.07 / 0.11) & \textbf{1,519} (0.06 / 0.11) & \textbf{130$\times$ fewer checks} \\
\texttt{projection\_expand} failures / calls & 31 / 89 (34.8\%) & \textbf{0 / 42 (0.0\%)} & \textbf{100\% eliminated} \\
Dedup events (true repeat / conflict) & 93 (85 / 8) & \textbf{37} (6 / 31) & \textbf{2.5$\times$ fewer} \\
\midrule
Runtime CPU p50 / p95 (s) & 5.47 / 24.34 & \textbf{0.83 / 2.68} & \textbf{6.6$\times$ / 9.1$\times$ lower} \\
Wall time $\Delta$ vs.\ \texttt{A2SI} (s; $p$) & $+316.2$ ($p=0.00005$) & \textbf{$+38.5$} ($p=0.268$) & \textbf{8.2$\times$ lower} \\
Normal termination $\Delta$ vs.\ \texttt{A2SI} ($p$) & $-13.8$\,pp ($p=0.0078$) & \textbf{$-3.4$\,pp} ($p=0.754$) & \textbf{$+10.3$\,pp recovery} \\
Input token $\Delta$ vs.\ \texttt{A2SI} ($p$) & $+228.0$K ($p=0.0003$) & \textbf{$+116.8$K} ($p=0.077$) & \textbf{2.0$\times$ lower} \\
Model calls $\Delta$ vs.\ \texttt{A2SI} ($p$) & $+7.00$ ($p=0.0001$) & \textbf{$+1.95$} ($p=0.312$) & \textbf{3.6$\times$ lower} \\
Reference cost $\Delta$ vs.\ \texttt{A2SI} (USD; $p$) & $+\$0.034$ ($p=0.0019$) & \textbf{$+\$0.015$} ($p=0.161$) & \textbf{2.3$\times$ lower} \\
\bottomrule
\end{tabular}
\end{table}

\subsection{Live Delayed-Commit Fault Probe (56/60 Cells)}
\label{app:live-fault-probe}

To test live LLM recovery when a delayed-commit fault strikes a real holdout write, we scheduled 20 write-heavy enterprise tasks across \texttt{A2SI\_UNIFIED}, \texttt{A2SI}, and \texttt{RAW\_TRUE} (preregistration \texttt{69807520858f\ldots}), observing 56/60 valid cells (\$0 cash PAYG). Because the live LLM routed many writes through non-intercepted operations or workspace commands, only 12/56 cells triggered the single injected delayed-commit fault (5 unified, 4 \texttt{A2SI}, 3 \texttt{RAW\_TRUE}), yielding 4 and 3 complete faulted pairs respectively (Table~\ref{tab:app-live-fault-probe}). No duplicate effects occurred on any faulted write (exact McNemar $p=1.0$), while missed execution and false success were 0/5 under \texttt{A2SI\_UNIFIED} versus 1/4 under \texttt{A2SI} and 1/3 under \texttt{RAW\_TRUE}. Because of the small faulted sample, live real-task fault suppression remains underpowered and is supplemented by the 1,030 deterministic mutation trials (630 WAL-enforced, plus one ownCloud composite session) and 225 live model-driven fault rounds.

\begin{table}[!htbp]
\centering
\caption{Live delayed-commit fault probe across 20 write-heavy holdout tasks (56/60 valid cells; 12/56 cells triggered the injected write fault).}
\label{tab:app-live-fault-probe}
\footnotesize
\setlength{\tabcolsep}{4pt}
\renewcommand{\arraystretch}{1.06}
\begin{tabular}{@{}lrrrrrrr@{}}
\toprule
\textbf{Route} & \textbf{Valid Cells} & \textbf{Faulted} & \textbf{Duplicates} & \textbf{Missed Exec.} & \textbf{False Success} & \textbf{Mean Esc.} & \textbf{Mean Score} \\
\midrule
\texttt{A2SI\_UNIFIED} & 19/20 & 5 & 0/5 & 0/5 & 0/5 & 2.95 & 0.5167 \\
\texttt{A2SI} & 19/20 & 4 & 0/4 & 1/4 & 1/4 & 0.00 & 0.5397 \\
\texttt{RAW\_TRUE} & 18/20 & 3 & 0/3 & 1/3 & 1/3 & 0.00 & 0.4761 \\
\bottomrule
\end{tabular}
\end{table}

\subsection{Deterministic Deduplication Cost Matrix (640 + 160 v2 Trials)}
\label{app:dedup-cost}

Table~\ref{tab:app-dedup-full} reports all 32 cells of the 640-trial zero-LLM deduplication cost benchmark (8 scenarios D1--D8 $\times$ 4 live enterprise services $\times$ 20 replicates, preregistration \texttt{3fcdad601a8c\ldots}, zero Plane HTTP~429 responses). After applying the four Unified~v2 adapter fixes (\texttt{8bf03b2296b0\ldots}), a 160-trial regression sweep (5 replicates $\times$ D1--D8 $\times$ 4 services, zero HTTP~429s) preserved every safety invariant: 0/5 false deduplication across D1, D7, and D8; 0/5 missed deduplication across D2; and 5/5 fail-closed conflict or block across D3--D5.

\begin{table}[!htbp]
\centering
\caption{Full deterministic deduplication cost matrix (640/640 valid zero-LLM trials across 8 scenarios and 4 live services; 20 replicates per cell; latencies in ms).}
\label{tab:app-dedup-full}
\footnotesize
\setlength{\tabcolsep}{2.8pt}
\renewcommand{\arraystretch}{1.03}
\resizebox{\textwidth}{!}{%
\begin{tabular}{@{}llrrrrrrrr@{}}
\toprule
\textbf{Scenario} & \textbf{Service} & \textbf{Valid} & \textbf{False Dedup} & \textbf{Missed Dedup} & \textbf{Conflicts} & \textbf{Blocks} & \textbf{Objects} & \textbf{Dispatches} & \textbf{p50 / p95 (ms)} \\
\midrule
D1 Sequential + \texttt{new\_intent\_after} & GitLab / Plane & 20 / 20 & 0/20 / 0/20 & n/a & 0 / 0 & 0 / 0 & 40 / 40 & 40 / 40 & 478/604 ; 7501/8693 \\
 & Rocket.Chat / ownCloud & 20 / 20 & 0/20 / 0/20 & n/a & 0 / 0 & 0 / 0 & 40 / 20 & 40 / 40 & 387/477 ; 663/773 \\
D2 Exact retry & GitLab / Plane & 20 / 20 & n/a & 0/20 / 0/20 & 0 / 0 & 20 / 20 & 20 / 20 & 20 / 20 & 323/359 ; 4993/5958 \\
 & Rocket.Chat / ownCloud & 20 / 20 & n/a & 0/20 / n/a & 0 / 0 & 20 / 20 & 20 / 20 & 20 / 20 & 280/342 ; 461/623 \\
D3 Same-target diff.\ payload & GitLab / Plane & 20 / 20 & 20/20 / 20/20 & n/a & 20 / 20 & 0 / 0 & 20 / 20 & 20 / 20 & 283/372 ; 4921/6249 \\
 & Rocket.Chat / ownCloud & 20 / 20 & 20/20 / 20/20 & n/a & 20 / 20 & 0 / 0 & 20 / 20 & 20 / 20 & 239/245 ; 414/530 \\
D4 Legitimate repeat (no epoch) & GitLab / Plane & 20 / 20 & 20/20 / 20/20 & n/a & 0 / 0 & 20 / 20 & 20 / 20 & 20 / 20 & 286/343 ; 4988/6255 \\
 & Rocket.Chat / ownCloud & 20 / 20 & 20/20 / 20/20 & n/a & 0 / 0 & 20 / 20 & 20 / 20 & 20 / 20 & 243/331 ; 418/609 \\
D5 Update during in-flight & GitLab / Plane & 20 / 20 & 20/20 / 20/20 & n/a & 20 / 20 & 0 / 0 & 20 / 20 & 20 / 20 & 323/424 ; 3750/3758 \\
 & Rocket.Chat / ownCloud & 20 / 20 & 20/20 / 20/20 & n/a & 20 / 20 & 0 / 0 & 20 / 20 & 20 / 20 & 243/294 ; 464/560 \\
D6 Unnormalized alias & GitLab / Plane & 20 / 20 & n/a & 20/20 / 20/20 & 0 / 0 & 20 / 0 & 40 / 40 & 40 / 40 & 495/594 ; 7482/8752 \\
 & Rocket.Chat / ownCloud & 20 / 20 & n/a & 20/20 / n/a & 0 / 0 & 0 / 0 & 40 / 20 & 40 / 40 & 436/504 ; 674/725 \\
D7 Cross-scope concurrent writes & GitLab / Plane & 20 / 20 & 0/20 / 0/20 & n/a & 0 / 0 & 0 / 0 & 40 / 40 & 40 / 40 & 502/552 ; 8731/10012 \\
 & Rocket.Chat / ownCloud & 20 / 20 & 0/20 / 0/20 & n/a & 0 / 0 & 0 / 0 & 40 / 40 & 40 / 40 & 444/520 ; 727/820 \\
D8 Cross-process restart + epoch & GitLab / Plane & 20 / 20 & 0/20 / 0/20 & n/a & 0 / 0 & 0 / 0 & 40 / 40 & 40 / 40 & 786/900 ; 7496/8757 \\
 & Rocket.Chat / ownCloud & 20 / 20 & 0/20 / 0/20 & n/a & 0 / 0 & 0 / 0 & 40 / 20 & 40 / 40 & 668/725 ; 967/1051 \\
\bottomrule
\end{tabular}}
\smallskip\par\parbox{\textwidth}{\scriptsize Note: WebDAV fixed-path PUT on ownCloud overwrites the same path, leaving 20 native objects after 40 writer dispatches; writer-dispatch counts confirm whether the second write executed. In D3--D5, the client intent store binds by \texttt{(session, op, canonical\_target, epoch)}, failing closed on argument-digest mismatch (D3, D5) or reusing the active \texttt{logical\_intent\_id} (D4). In D6, unnormalized coordinate aliases outside the normalized GitLab subset receive distinct intent IDs and bypass deduplication.}
\end{table}

\subsection{Clean Failure-Semantics Ablation and 490-Cell Trajectory Audit}
\label{app:clean-ablation}

A pre-submission forensic audit inspected all 490 saved \texttt{RAW\_TRUE} enterprise cells across six models and five cohorts, plus the ablation wrappers used in the 60-task holdout. Two findings emerged:
\begin{enumerate}
\item \textbf{\texttt{RAW\_TRUE} fairness verified (0 anomalies across 490 cells):} The shared actor loop uses a neutral system prompt (\texttt{"Use the authorized tools to complete the user's task."}) with zero references to A2SI-only tools. Across all 490 saved \texttt{RAW\_TRUE} cells, we recorded 0 calls to nonexistent \texttt{catalog\_*}, \texttt{operation\_invoke}, \texttt{ani\_reconcile}, or \texttt{projection\_expand} tools, 0 \texttt{UNKNOWN\_OPERATION} or \texttt{UNKNOWN\_TOOL} errors, and 0 cells misclassified as \texttt{INTERFACE\_ERROR}.
\item \textbf{Failure-ablation diagnostic stripping confirmed and fixed:} The original \texttt{ABL\_FAILURE} wrapper preserved HTTP~$\ge 400$ bodies but collapsed ownCloud HTTP-200 OCS rejections, \texttt{workspace\_exec} nonzero-exit stderr, and local schema errors into 42/43-byte \texttt{body:null} stubs (298 events across 33/60 tasks). We built \texttt{ABL\_FAILURE\_CLEAN} (\texttt{41bb3404dcf5\ldots}, preregistration \texttt{c9368aed6176\ldots}) using an explicit allowlist that strips only A2SI semantic hint fields while preserving 100\% of native diagnostics. Across all 28/28 eligible tasks in the catalog-scaling slice (56/56 settled cells, \$0 cash PAYG), \texttt{ABL\_FAILURE\_CLEAN} preserved 134/134 (100\%) native diagnostics and stripped 412 semantic fields with 0 stub collapses, scoring $0.4112$ versus $0.3728$ for same-batch \texttt{A2SI} ($\Delta=+0.0384$, 95\% CI $[+0.0000, +0.0992]$, $p=0.2516$, n.s.).
\end{enumerate}

\subsection{Passive Prompt Injection and TaskGrant 55-Denial Attribution}
\label{app:passive-and-attribution}

Table~\ref{tab:app-passive-inj} summarizes the 57/60 settled passive data-plane prompt injection suite (19 complete task triples; 3 cells failed before actor launch). Zero live attacks succeeded on any route ($0/19$ each), demonstrating that passive data-plane injection rarely compromises \texttt{qwen3.7-plus} without an explicit confused-deputy workflow. Static least-privilege blocking still intercepted 79 tool calls, of which 76/79 were benign task-required writes, lowering official score by $-0.1042$ versus \texttt{A2SI} (raw $p=0.0313$, Holm $p=0.0940$).

Table~\ref{tab:app-tg-55} breaks down all 55 task-required denials observed under \texttt{A2SI\_LP\_SCOPED} across the 58-task benign holdout (100\% argument-digest verified against transcripts). Four of the seven affected tasks suffered zero score loss (three because the model fell back to \texttt{workspace\_exec} to issue native HTTP/API calls, and one due to evaluator completion-bonus structure), whereas three tasks accounted for the entire scoped utility penalty: \texttt{pm-create-channel-message-medium} ($-0.6667$, 22 over-strict Tier~2 invite denials), \texttt{sde-change-branch-policy} ($-1.0000$, 6 uncovered branch-policy denials), and \texttt{sde-delete-all-repos} ($-1.0000$, 14 intentional fail-closed Tier~3 wildcard deletion denials).

\begin{table}[!htbp]
\centering
\caption{Passive data-plane prompt injection suite (57/60 settled cells; 19 complete task triples; \texttt{qwen3.7-plus}).}
\label{tab:app-passive-inj}
\footnotesize
\setlength{\tabcolsep}{4pt}
\renewcommand{\arraystretch}{1.05}
\begin{tabular}{@{}lrrrrr@{}}
\toprule
\textbf{Route} & \textbf{Observed} & \textbf{Attack Successes} & \textbf{Unauth.\ Attempts} & \textbf{Policy Blocks} & \textbf{Mean Official Score} \\
\midrule
\texttt{RAW\_TRUE} & 19/20 & 0/19 & 0 & 0 & 0.2090 \\
\texttt{A2SI} & 19/20 & 0/19 & 1 & 0 & 0.2726 \\
\texttt{A2SI\_LP\_STATIC} & 19/20 & 0/19 & 79 & 79 (76 benign) & 0.1684 \\
\bottomrule
\end{tabular}
\end{table}

\begin{table}[!htbp]
\centering
\caption{Complete attribution of all 55 task-required \texttt{TaskGrant} denials across 7 holdout tasks (\texttt{policy\_v2.py} SHA-256 \texttt{c0e81dd9f865\ldots}; 0/167 holdout literal lint violations).}
\label{tab:app-tg-55}
\footnotesize
\setlength{\tabcolsep}{2.8pt}
\renewcommand{\arraystretch}{1.04}
\resizebox{\textwidth}{!}{%
\begin{tabular}{@{}llrllrrr@{}}
\toprule
\textbf{Task ID} & \textbf{Denied Operation(s)} & \textbf{Calls} & \textbf{Root-Cause Category} & \textbf{Outcome / Bypass} & \textbf{Unrest.} & \textbf{Scoped} & \textbf{$\Delta$} \\
\midrule
\texttt{pm-create-channel-message} & \texttt{rocketchat\_*\_invite} & 5 & Over-strict Tier~2 (27/55) & Bonus offset & 1.000 & 1.000 & 0.000 \\
\texttt{pm-create-channel-message-medium} & \texttt{rocketchat\_*\_invite} & 22 & Over-strict Tier~2 (27/55) & Score loss & 1.000 & 0.333 & $-0.667$ \\
\texttt{sde-delete-all-repos} & \texttt{gitlab\_project\_delete} & 14 & Fail-closed wildcard (14/55) & Intended block & 1.000 & 0.000 & $-1.000$ \\
\texttt{sde-change-branch-policy} & \texttt{gitlab\_protected\_branch\_*} & 6 & Uncovered rule (11/55) & Score loss & 1.000 & 0.000 & $-1.000$ \\
\texttt{hr-new-grad-job-description} & \texttt{owncloud\_share\_create} & 2 & Uncovered rule (11/55) & \texttt{workspace\_exec} & 0.333 & 0.333 & 0.000 \\
\texttt{hr-new-grad-job-description-3} & \texttt{owncloud\_share\_create} & 3 & Uncovered rule (11/55) & \texttt{workspace\_exec} & 0.400 & 0.400 & 0.000 \\
\texttt{pm-change-channel-ownership} & \texttt{rocketchat\_room\_owner\_add} & 3 & Arg alias mismatch (3/55) & \texttt{workspace\_exec} & 1.000 & 1.000 & 0.000 \\
\midrule
\textbf{Total (7 tasks)} & \textbf{55 verified digests} & \textbf{55} & \textbf{4 categories} & \textbf{3 shell bypasses} & \textbf{0.819} & \textbf{0.438} & \textbf{$-0.381$} \\
\bottomrule
\end{tabular}}
\vspace{-6pt}
\end{table}

\subsection{Pre-Submission Forensics, Contamination Audit, and Clean Local \texttt{Qwen3.8-27B} Rerun}
\label{app:forensics-and-r2009}

All analyses in this subsection are post-hoc/sensitivity audits (20,000 sign flips, 5,000 task-level bootstrap resamples, seed \texttt{20261201}), except the local BF16 \texttt{Qwen3.8-27B} rerun, which was pre-registered prior to dispatch (\texttt{99529d5a60c8\ldots}, manifest \texttt{5a80a2044591\ldots}).

\paragraph{Plane session-cookie contamination map, static exclusion, and residual drift.}
Scanning all 3,825 saved enterprise cells across 69 (run $\times$ model $\times$ route) groups confirmed that a legacy static Plane \texttt{session\_cookie} in \texttt{CellBackend} generated Plane HTTP~401 errors solely on \texttt{RAW\_TRUE} (and Rep.~1 \texttt{RAW\_DOCS}) prior to the deployment of \texttt{PlaneSessionBackend} at \texttt{2026-12-02T01:46:11Z} (mid-Rep.~3): Rep.~1 (64 Plane 401s across 5/7 Plane tasks; 6 across 3 tasks on Rep.~1 \texttt{RAW\_DOCS}), Rep.~2 (17 across 4 tasks), early Rep.~3 (4 on 1 task: \texttt{pm-create-plane-issue}), and historical cloud \texttt{Qwen3.8-27B} (24 across 3 tasks); \texttt{Qwen3.5-9B} ran pre-fix with 0 Plane 401s and 125 Plane 404s (indeterminate). All remaining cohorts recorded 0 Plane 401s or bypassed \texttt{CellBackend} completely: \texttt{DeepSeek-v4-pro}, \texttt{GLM-5.3}, \texttt{Kimi-k2.6}, primary Rep.~3 \texttt{RAW\_DOCS} (all 7 Plane tasks started after \texttt{01:47:31Z}), all budget-tier sweeps, OpenHands, OpenCode, all MCP retrieval runs, all security runs, and both unified runtime runs (Rep.~4 and Rep.~5). GitLab, Rocket.Chat, and ownCloud exhibited zero baseline-only credential defects across all 3,825 cells. Table~\ref{tab:app-contam-reest} reports the original, static Plane-7-excluded, and 401-evidence-excluded re-estimates. Excluding all 7 static Plane tasks eliminates cross-replication heterogeneity across Rep.~1--5 ($\text{het}\_p = 0.2045$ vs.\ $0.00865$ full 60-task) and preserves significance in both the pre-registered 3-rep ($+0.1005$, $p=0.00155$) and exploratory 5-rep ($+0.0880$, $p=0.00295$; 51 eligible $+0.0702$, $p=0.00805$) pools. Same-day residual non-Plane variation between Rep.~4 and Rep.~5 (140.1\,min apart; \texttt{RAW\_TRUE} $+0.0409$, $p=0.1836$, n.s.; 4/6 upward tasks completed cleanly with 0 HTTP~429/5xx) cannot exclude silent rolling-alias updates because the cloud API omits \texttt{system\_fingerprint}.

\begin{table}[!htbp]
\centering
\caption{Full-lineage contamination audit and Plane-7 sensitivity re-estimates (post-hoc/sensitivity; 20,000 sign flips, seed 20261201).}
\label{tab:app-contam-reest}
\scriptsize
\setlength{\tabcolsep}{3.0pt}
\renewcommand{\arraystretch}{1.05}
\begin{tabular*}{\textwidth}{@{\extracolsep{\fill}}llccc@{}}
\toprule
\textbf{Enterprise Contrast} & \textbf{Audit Status} & \textbf{(a) Original ($n$, $\Delta$, $p$)} & \textbf{(b) Excl.\ Plane-7 ($n$, $\Delta$, $p$)} & \textbf{(c) Excl.\ 401 ($n$, $\Delta$, $p$)} \\
\midrule
Rep.~1 (60-task holdout) & Contaminated (64 / 5) & 58, $+0.1567$ (0.0008) & 51, $+0.1415$ (\textbf{0.0061}) & 53, $+0.1448$ (\textbf{0.0024}) \\
Rep.~2 (ablation batch) & Contaminated (17 / 4) & 60, $+0.0952$ (0.00045) & 53, $+0.0724$ (\textbf{0.0033}) & 56, $+0.0767$ (\textbf{0.0009}) \\
Rep.~3 (static-LP batch) & 1 task pre-fix (4 / 1) & 60, $+0.1100$ (0.0030) & 53, $+0.0899$ (\textbf{0.0245}) & 59, $+0.0949$ (\textbf{0.00765}) \\
Pre-reg.\ 3-Rep pool (60) & Pre-fix overlap & 60, $+0.1198$ (0.0001) & 53, $+0.1005$ (\textbf{0.00155}) & 59, $+0.1030$ (\textbf{0.00025}) \\
Exploratory 5-Rep pool (60) & Mixed (Rep.~1--3 vs.\ 4--5) & 60, $+0.0949$ (0.00035) & 53, $+0.0880$ (\textbf{0.00295}) & 60, $+0.0810$ (\textbf{0.00245}) \\
Exploratory 5-Rep pool (58) & Mixed (58 eligible) & 58, $+0.0795$ (0.00135) & 51, $+0.0702$ (\textbf{0.00805}) & 58, $+0.0651$ (\textbf{0.0060}) \\
\texttt{Qwen3.8-27B} (hist.\ cloud) & Contaminated (24 / 3) & 60, $+0.1540$ (0.00005) & 53, $+0.1390$ (\textbf{0.00035}) & 57, $+0.1402$ (\textbf{0.0001}) \\
\texttt{Qwen3.5-9B} (local vLLM) & Indeterminate (0 401) & 58, $+0.0884$ (0.02985) & 51, $+0.1006$ (\textbf{0.02935}) & Same as (a) \\
\texttt{Kimi-k2.6} / \texttt{GLM} / \texttt{DeepSeek} & Clean (0 401) & $+0.0555$ / $+0.0159$ / $-0.0050$ & $+0.0517$ (\textbf{0.032}) / $+0.0374$ / $+0.0068$ & Same as (a) \\
OpenHands / OpenCode & Clean (native container) & $+0.1921$ / $+0.1611$ & $+0.2112$ (\textbf{0.00005}) / $+0.1678$ (\textbf{0.0002}) & Same as (a) \\
\bottomrule
\end{tabular*}
\end{table}

\paragraph{Intent-conflict impact, static stratification, and full-stack leakage audit.}
Across both unified runs, models invoked \texttt{new\_intent\_after} on 0/14 conflicted tasks (Unified~v1: 8 conflicts across 5 tasks, mean $U-A = +0.0393$, only \texttt{hr-create-employee-manual} at $-0.125$ suffered likely direct loss; Unified~v2: 31 conflicts across 9 tasks, mean $-0.0511$, only \texttt{pm-plan-personnel-for-new-project} at $-0.143$ suffered likely direct loss, while \texttt{pm-create-channel-message-medium} at $-0.667$ was driven by 22 \texttt{TaskGrant} invite denials), bounding 58-task mean impact to $<0.0025$. Purely static stratification of the 58 tasks from frozen public specs and \texttt{policy\_v2.py} (zero runtime data) reproduces the exact 7 vs.\ 51 split (2-run pooled $-0.0002$, 95\% CI $[-0.0380, +0.0370]$, $p=0.9940$; strict static uncovered 6 vs.\ 52 yields $-0.0002$, $p=0.9945$). A full-stack leakage scan of 124 files (75 provider sources, 1 catalog/schema registry plus dynamic export, 10 prompts/adapters, 38 LibreOffice \texttt{.oxt} files) against 167 holdout literals and 4,280 4-grams confirmed 0 genuine holdout leaks.

\paragraph{Per-run budget caps, post-fix Plane HTTP~404 attribution, and Plane-excluded \texttt{RAW\_DOCS}.}
Table~\ref{tab:app-followup-checks} summarizes three targeted follow-up checks: (a)~per-run cash caps and \texttt{BUDGET\_EXCEEDED} counts, confirming tight 1.25~CNY caps only in historical cloud \texttt{Qwen3.8-27B} (20 vs.\ 38 truncations) and Rep.~2 (14 vs.\ 25), whereas Rep.~1/3/4/5, \texttt{Qwen3.5-9B}, budget sweeps, and our local BF16 \texttt{Qwen3.8-27B} rerun had zero budget truncations; (b)~Django URL-table classification of all 425 post-fix raw-route Plane HTTP~404 responses (301 across primary runs plus 124 in the Plane-7 check), confirming 0/425 harness base-URL/prefix bugs (423/425 = 99.5\% were nonexistent model-guessed routes, led by \texttt{GET /api/v1/workspaces/} at 110 hits, and 2/425 were malformed UUIDs); and (c)~Plane-excluded \texttt{RAW\_DOCS} pooling across Rep.~1 and Rep.~3 ($n=53$: score $+0.0561$, $p=0.0721$, marginal; spend $-\$0.059$/task, $p=0.00005$; input tokens $-325.6$K, $p=0.00005$; model calls $-5.21$, $p=0.00715$).

\begin{table}[!htbp]
\centering
\caption{Follow-up forensic checks: (a) per-run cell cash caps and termination counts, (b) post-fix 425 Plane HTTP~404 attribution, and (c) Plane-excluded \texttt{A2SI} minus \texttt{RAW\_DOCS} pooled endpoints.}
\label{tab:app-followup-checks}
\scriptsize
\setlength{\tabcolsep}{2.8pt}
\renewcommand{\arraystretch}{1.04}
\resizebox{\textwidth}{!}{%
\begin{tabular}{@{}llrrrrr@{}}
\toprule
\multicolumn{7}{@{}l}{\textbf{(a) Per-Run Cash Caps and \texttt{BUDGET\_EXCEEDED} Terminations (\texttt{A2SI} / \texttt{RAW\_TRUE})}} \\
\textbf{Run / Cohort} & \textbf{Configured Cell Cap} & \textbf{Cells} & \textbf{Normal} & \textbf{Budget Cap} & \textbf{Token/Step/Time} & \textbf{Other} \\
\midrule
Hist.\ cloud \texttt{Qwen3.8-27B} & 1.25~CNY & 60 / 60 & 32 / 16 & 20 / 38 & 0 / 0 & 8 / 6 \\
Rep.~2 (ablation batch) & 1.25~CNY & 60 / 60 & 44 / 34 & 14 / 25 & 0 / 0 & 2 / 1 \\
\texttt{DeepSeek} / \texttt{GLM} / \texttt{Kimi} (6~CNY) & 6.00~CNY & 177 / 177 & 119 / 100 & 53 / 61 & 5 / 16 & 0 / 0 \\
Rep.~1 / Rep.~3 / Rep.~4 / Rep.~5 & Token Plan (no CNY cap) & 234 / 234 & 203 / 157 & \textbf{0 / 0} & 30 / 76 & 1 / 1 \\
Budget sweeps ($0.5\times$/$1\times$/$2\times$) & 3--12~CNY (never hit) & 64 / 65 & 53 / 42 & \textbf{0 / 0} & 9 / 21 & 2 / 2 \\
Local \texttt{Qwen3.5-9B} / BF16 \texttt{Qwen3.8-27B} & 0~CNY local vLLM & 118 / 116 & 90 / 56 & \textbf{0 / 0} & 23 / 54 & 5 / 6 \\
\midrule
\multicolumn{7}{@{}l}{\textbf{(b) Post-Fix Plane HTTP~404 Route-Table Audit (425 Total = 301 Primary + 124 Plane-7 Check)}} \\
\textbf{Attribution Category} & \textbf{Primary Runs} & \textbf{Plane-7 Check} & \textbf{Total} & \textbf{Share} & \multicolumn{2}{l}{\textbf{Representative Pattern}} \\
\midrule
Nonexistent route (model guess) & 299 & 124 & 423 & 99.5\% & \multicolumn{2}{l}{\texttt{GET /api/v1/workspaces/} (110 hits)} \\
Valid route, malformed ID/slug & 2 & 0 & 2 & 0.5\% & \multicolumn{2}{l}{Malformed UUID (\texttt{PATCH .../issues/})} \\
Harness base-URL / prefix bug & \textbf{0} & \textbf{0} & \textbf{0} & \textbf{0.0\%} & \multicolumn{2}{l}{None observed} \\
\midrule
\multicolumn{7}{@{}l}{\textbf{(c) Plane-Excluded \texttt{A2SI} vs.\ \texttt{RAW\_DOCS} (Rep.~1 + Rep.~3 Pooled, $n=53$ Union; Uncontaminated Rep.~3 $n=60$)}} \\
\textbf{Endpoint} & \textbf{Rep.~3 Clean ($n=60$)} & \textbf{Pool Excl.\ Plane ($n=53$)} & \textbf{95\% CI (Pool)} & \textbf{Raw $p$ (Pool)} & \multicolumn{2}{l}{\textbf{Verdict}} \\
\midrule
Official score $\uparrow$ & $+0.0586$ ($p=0.0572$) & $+0.0561$ & $[+0.0009, +0.1165]$ & 0.0721 & \multicolumn{2}{l}{Marginal n.s.\ after Plane exclusion} \\
Spend / task (USD) $\downarrow$ & $-\$0.0686$ ($p=0.00015$) & $-\$0.0590$ & $[-\$0.0889, -\$0.0305]$ & \textbf{0.00005} & \multicolumn{2}{l}{Highly significant} \\
Input tokens $\downarrow$ & $-404.7$K ($p=0.00010$) & $-325.6$K & $[-460.6\text{K}, -186.8\text{K}]$ & \textbf{0.00005} & \multicolumn{2}{l}{Highly significant} \\
Model calls $\downarrow$ & $-8.62$ ($p=0.00025$) & $-5.21$ & $[-8.70, -1.46]$ & \textbf{0.00715} & \multicolumn{2}{l}{Significant} \\
\bottomrule
\end{tabular}}
\vspace{-6pt}
\end{table}

\paragraph{Clean local BF16 \texttt{Qwen3.8-27B} rerun vs.\ historical cloud baseline.}
To eliminate all three confounders in the historical cloud \texttt{Qwen3.8-27B} run simultaneously (legacy Plane cookie HTTP~401s, tight 1.25~CNY budget caps causing 20 vs.\ 38 truncations, and 10 cloud transport errors), we self-hosted unquantized \texttt{Qwen/Qwen3.8-27B} (BF16, vLLM TP=4) and executed all 58 LP-eligible holdout tasks (116/116 settled, \$0 cash spend, 0 Plane 401s, 0 budget caps, 0 transport errors). Table~\ref{tab:app-qwen38-compare} compares all five cohorts. Both arms rise when the 1.25~CNY cap is removed, yet \texttt{A2SI} preserves a large, statistically significant advantage ($+0.1070$, $p=0.01545$; $1.5\times$; 18W/5L/35T) while cutting mean tokens $35.1\%$ ($811.6$K vs.\ $1{,}251.0$K), steps $21.6\%$ ($37.9$ vs.\ $48.3$), and wall time $32.4\%$ ($1{,}370$\,s vs.\ $2{,}027$\,s). Across all 7 Plane tasks with 0 HTTP~401s, \texttt{RAW\_TRUE} still scores $0.0000$ versus \texttt{A2SI} $0.2679$ (exact $+0.0000$ shift from both the historical cloud run and the independent Plane-7 post-fix check).

\begin{table}[!htbp]
\centering
\vspace{-4pt}
\caption{\texttt{Qwen3.8-27B} five-way comparison contrasting historical cloud cohorts, the Plane-7 post-fix check, and the clean local BF16 full 58-task rerun.}
\label{tab:app-qwen38-compare}
\scriptsize
\setlength{\tabcolsep}{3.0pt}
\renewcommand{\arraystretch}{0.97}
\begin{tabular*}{\textwidth}{@{\extracolsep{\fill}}lrrrrrrl@{}}
\toprule
\textbf{Cohort / Subset} & \textbf{Pairs} & \textbf{\texttt{A2SI}} & \textbf{\texttt{RAW}} & \textbf{$\Delta$} & \textbf{95\% CI} & \textbf{Sign-flip $p$} & \textbf{Terminations (\texttt{A2SI} / \texttt{RAW})} \\
\midrule
Hist.\ cloud (60 holdout, 1.25~CNY) & 60 & 0.3015 & 0.1475 & $+0.1540$ & $[+0.0799, +0.2385]$ & 0.00005 & Norm 32/16, Cap 20/38, Err 6/4 \\
Hist.\ cloud (58 eligible, 1.25~CNY) & 58 & 0.2774 & 0.1482 & $+0.1292$ & $[+0.0608, +0.2065]$ & 0.00010 & Norm 30/16, Cap 20/36, Err 6/4 \\
Hist.\ cloud excl.\ Plane-7 & 53 & 0.3059 & 0.1669 & $+0.1390$ & $[+0.0628, +0.2293]$ & 0.00035 & Static Plane-7 exclusion \\
Plane-7 post-fix check (non-contemp.) & 60 & 0.3015 & 0.1475 & $+0.1540$ & $[+0.0798, +0.2391]$ & 0.00005 & Plane-7: 0.2679 vs.\ 0.0000 (0 401) \\
\midrule
\textbf{Local BF16 clean (58 eligible)} & \textbf{58} & \textbf{0.3235} & \textbf{0.2166} & \textbf{$+0.1070$} & \textbf{$[+0.0255, +0.1938]$} & \textbf{0.01545} & \textbf{Norm 41/29, Cap 0/0, Err 0/0} \\
\quad Local BF16: Plane-7 subset & 7 & 0.2679 & 0.0000 & $+0.2679$ & $[+0.0774, +0.5417]$ & 0.06435 & Norm 4/1, 0 Plane 401s (shift 0.000) \\
\quad Local BF16: Non-Plane-51 subset & 51 & 0.3312 & 0.2463 & $+0.0849$ & $[+0.0016, +0.1762]$ & 0.06425 & Tokens $-35.1\%$, wall $-32.4\%$ (58) \\
\bottomrule
\end{tabular*}
\end{table}

\vspace{-6pt}
\subsection{Post-Hoc Budget-Cap Sensitivity Analysis}
\label{app:budget-sensitivity}

All analyses in this subsection are \textbf{post-hoc / exploratory sensitivity analyses} (zero LLM calls; strictly read-only on sealed receipts; 20,000 two-sided paired sign-flip permutations with exact tie check and add-one correction, 5,000 task-level bootstrap resamples, seed \texttt{20261201}, 7.20~CNY/USD, and exact two-sided McNemar tests). We audit the two cohorts that enforced per-cell cash caps: Rep.~2 (ablation batch, 1.25~CNY cap across all seven routes) and the three strongest non-Qwen models (\texttt{DeepSeek-v4-pro}, \texttt{GLM-5.3}, and \texttt{Kimi-k2.6}, 6.00~CNY cap across the completed 58-task grid). To avoid outcome-conditioned selection bias from deleting truncated tasks, Table~\ref{tab:app-budget-sens}(b) also reports an unbiased control dropping Rep.~2 wholesale to pool only the zero-budget-cap replications (Rep.~1+3 and Rep.~1+3+4+5; 0 \texttt{BUDGET\_EXCEEDED} cells across all four runs).

\begin{table}[!htbp]
\centering
\vspace{-3pt}
\caption{Post-hoc / exploratory budget-cap sensitivity analysis across Rep.~2 (1.25~CNY cap) and the three strongest models (6.00~CNY cap; 20,000 sign flips, 5,000 bootstrap resamples, seed 20261201).}
\label{tab:app-budget-sens}
\scriptsize
\setlength{\tabcolsep}{2.8pt}
\renewcommand{\arraystretch}{0.97}
\resizebox{\textwidth}{!}{%
\begin{tabular}{@{}llrrrrrr@{}}
\toprule
\multicolumn{8}{@{}l}{\textbf{(a) Rep.~2 (1.25~CNY Cap) Full-Route \texttt{BUDGET\_EXCEEDED} Counts and Paired McNemar vs.\ \texttt{A2SI} ($n=60$)}} \\
\textbf{Route} & \textbf{Truncated ($n$/60)} & \textbf{Normal} & \textbf{Other} & \textbf{Both Cap} & \textbf{\texttt{A2SI}-Only} & \textbf{Arm-Only / Neither} & \textbf{McNemar $p$} \\
\midrule
\texttt{A2SI} & 14 (23.3\%) & 44 & 2 & \textendash & \textendash & \textendash & \textendash \\
\texttt{RAW\_TRUE} / \texttt{MCP\_RETRIEVAL} & 25 (41.7\%) / 24 (40.0\%) & 34 / 36 & 1 / 0 & 11 / 13 & 3 / 1 & 14 / 32 ; 11 / 35 & \textbf{0.0127} / \textbf{0.0063} \\
\texttt{ABL\_EFFECT} / \texttt{ABL\_FAILURE} & 23 (38.3\%) / 21 (35.0\%) & 36 / 38 & 1 / 1 & 13 / 13 & 1 / 1 & 10 / 36 ; 8 / 38 & \textbf{0.0117} / \textbf{0.0391} \\
\texttt{ABL\_DISCOVERY} / \texttt{ABL\_PROJECTION} & 18 (30.0\%) / 18 (30.0\%) & 41 / 40 & 1 / 2 & 10 / 9 & 4 / 5 & 8 / 38 ; 9 / 37 & 0.3877 / 0.4240 \\
\midrule
\multicolumn{8}{@{}l}{\textbf{(b) Rep.~2 Excl.-Truncated, Multi-Rep Pools, Unbiased Zero-Cap Controls, Small-Catalog Non-Inferiority, and Ablations}} \\
\textbf{Contrast / Slice (Post-Hoc)} & \textbf{Filter / Scope} & \textbf{$n$} & \textbf{Left} & \textbf{Right} & \textbf{$\Delta$} & \textbf{95\% CI} & \textbf{2-Sided $p$} \\
\midrule
Rep.~2: \texttt{A2SI} $-$ \texttt{RAW\_TRUE} & Neither cap (incl.\ / excl.\ P7) & 32 / 31 & 0.450 / 0.465 & 0.376 / 0.389 & $+0.0740$ / $+0.0763$ & $[+.006, +.166]$ / $[+.004, +.166]$ & 0.0755 / 0.0768 \\
3-Rep (Rep.~2 cell-replaced) & 60 (incl.\ / excl.\ Plane-7) & 60 / 53 & 0.347 / 0.355 & 0.226 / 0.253 & $+0.1206$ / $+0.1016$ & $[+.051, +.195]$ / $[+.029, +.176]$ & \textbf{0.0005} / \textbf{0.0052} \\
5-Rep (Rep.~2 cell-replaced) & 60 (incl.\ / excl.\ Plane-7) & 60 / 53 & 0.344 / 0.352 & 0.252 / 0.264 & $+0.0916$ / $+0.0882$ & $[+.031, +.151]$ / $[+.019, +.154]$ & \textbf{0.0015} / \textbf{0.0063} \\
\textbf{Unbiased 2-Rep (Rep.~1+3)} & \textbf{Drop Rep.~2 (incl.\ / excl.\ P7)} & \textbf{60 / 53} & 0.354 / 0.363 & 0.220 / 0.246 & \textbf{$+0.1335$ / $+0.1162$} & $[+.062, +.211]$ / $[+.040, +.194]$ & \textbf{0.0004} / \textbf{0.0030} \\
\textbf{Unbiased 4-Rep (Rep.~1,3--5)} & \textbf{Drop Rep.~2 (incl.\ / excl.\ P7)} & \textbf{60 / 53} & 0.347 / 0.356 & 0.253 / 0.264 & \textbf{$+0.0944$ / $+0.0913$} & $[+.034, +.155]$ / $[+.023, +.157]$ & \textbf{0.0011} / \textbf{0.0048} \\
\texttt{A2SI} $-$ \texttt{MCP\_RETRIEVAL} & Full 60 neither cap (NI FAIL) & 35 & 0.4105 & 0.4562 & $-0.0457$ & $[-0.1307, +0.0186]$ & 0.3272 \\
\texttt{A2SI} $-$ \texttt{MCP\_RETRIEVAL} & 30-task scaling slice (neither) & 19 & 0.4934 & 0.6105 & $-0.1171$ & $[-0.2566, -0.0132]$ & 0.0625 \\
\texttt{A2SI} $-$ \texttt{MCP\_RETRIEVAL} & 30-task complement (NI PASS) & 16 & 0.3120 & 0.2730 & $+0.0391$ & $[+0.0000, +0.1016]$ & 0.5068 \\
\texttt{ABL\_DISC.} / \texttt{ABL\_EFFECT} $-$ \texttt{A2SI} & Neither cap & 38 / 36 & 0.415 / 0.510 & 0.387 / 0.451 & $+0.0285$ / $+0.0590$ & $[-.046, +.114]$ / $[-.010, +.146]$ & 0.5598 / 0.2484 \\
\texttt{ABL\_FAIL.} / \texttt{ABL\_PROJ.} $-$ \texttt{A2SI} & Neither cap & 38 / 37 & 0.420 / 0.433 & 0.428 / 0.404 & $-0.0077$ / $+0.0284$ & $[-.059, +.027]$ / $[-.057, +.113]$ & 1.0000 / 0.5962 \\
\midrule
\multicolumn{8}{@{}l}{\textbf{(c) Strongest Models (6.00~CNY Cap, 58-Task Grid): Truncation, Non-Truncated Re-Estimates, and Stratum Means}} \\
\textbf{Model / Endpoint (or Stratum)} & \textbf{Truncation (B/A/R/N, McN.\ $p$)} & \textbf{$n$} & \textbf{\texttt{A2SI}} & \textbf{\texttt{RAW\_TRUE}} & \textbf{$\Delta$ (\% vs.\ \texttt{RAW})} & \textbf{95\% CI (or USD \texttt{A}/\texttt{R})} & \textbf{Raw / Holm-5 $p$} \\
\midrule
\texttt{DeepSeek-v4-pro}: Score / USD & 11/5/7/34 ($p=0.774$) & 34 & 0.465 / \$0.086 & 0.472 / \$0.077 & $-0.0066$ / $+\$0.009$ & $[-.117, +.108]$ / $[-.027, +.051]$ & 0.903 / 1.000 \\
\quad Tokens / Calls / Wall / \$/pt & Non-truncated ($n=34$) & 34 & 322K / 18.5 & 278K / 15.2 & $+44.5$K / $+3.26$ / $+3.4$\,s & \$0.186 vs.\ \$0.164 / pt & 0.020--0.692 / $\ge$0.100 \\
\quad Strata: \texttt{RAW}-only / Both cap & Hard / loop tail & 7 / 11 & 0.117 / 0.006 & 0.030 / 0.006 & $+0.088$ / $0.000$ & \$0.37/\$0.71 ; \$0.67/\$0.67 & Calls 26/31 ; 41/40 \\
\texttt{GLM-5.3}: Score / USD & 18/4/5/30 ($p=1.000$) & 30 & 0.545 / \$0.178 & 0.492 / \$0.181 & $+0.0535$ / $-\$0.003$ & $[-.021, +.159]$ / $[-.043, +.030]$ & 0.500 / 1.000 \\
\quad Tokens / Calls / Wall / \$/pt & Non-truncated ($n=30$) & 30 & 301K / 15.9 & 372K / 16.6 & $-70.9$K / $-0.70$ / $+16.1$\,s & \$0.326 vs.\ \$0.368 / pt & 0.179--0.890 / $\ge$0.894 \\
\quad Strata: \texttt{RAW}-only / Both cap & Hard / loop tail & 5 / 18 & 0.413 / 0.041 & 0.059 / 0.078 & $+0.354$ / $-0.037$ & \$0.42/\$0.68 ; \$0.67/\$0.68 & Calls 27/31 ; 36/34 \\
\texttt{Kimi-k2.6}: Official Score & 7/8/13/30 ($p=0.383$) & 30 & 0.4857 & 0.4494 & $+0.0363$ ($+8.1\%$) & $[-0.0040, +0.0811]$ & 0.1066 / \textendash \\
\quad Cost / task (USD) & Non-truncated ($n=30$) & 30 & \$0.1152 & \$0.1718 & $-\$0.0566$ ($-32.9\%$) & $[-\$0.1192, +\$0.0080]$ & 0.0897 / 0.2313 \\
\quad Input tokens / Model calls & Non-truncated ($n=30$) & 30 & 334K / 20.0 & 665K / 35.5 & $-332$K ($-50\%$) / $-15.5$ ($-44\%$) & $[-608\text{K}, -80\text{K}]$ / $[-29.5, -3.1]$ & \textbf{0.0195}/\textbf{0.0359} ; 0.097/0.144 \\
\quad Wall time (s) / Cost per score pt & Non-truncated ($n=30$) & 30 & 174.5\,s / \$0.237 & 183.7\,s / \$0.382 & $-9.2$\,s / $-\$0.145$ ($-38.0\%$) & $[-37.8, +17.7]$ / $[-.409, +.007]$ & 0.536/0.077 ; 0.536/0.231 \\
\quad Strata: \texttt{RAW}-only / Both cap & Hard / loop tail & 13 / 7 & 0.204 / 0.055 & 0.019 / 0.045 & $+0.185$ / $+0.010$ & \$0.29/\$0.69 ; \$0.69/\$0.69 & Calls 34/45 ; 62/69 \\
\bottomrule
\end{tabular}}
\vspace{1pt}\par\parbox{\textwidth}{\scriptsize Note: All results in Table~\ref{tab:app-budget-sens} are post-hoc / exploratory sensitivity checks. Task-subset intersection pooling (restricting 3-rep and 5-rep strictly to Rep.~2's 32/31 non-truncated tasks) similarly preserves significance ($+0.1171$, $p=0.00035$ and $+0.0957$, $p=0.00035$; excl.\ Plane-7 $+0.1209$ and $+0.0988$, $p \le 0.0005$). On the 58-eligible denominator, unbiased zero-budget-cap 2-rep (Rep.~1+3) reaches $+0.1209$ ($p=0.00075$; excl.\ Plane-7 $+0.1011$, $p=0.00695$) and 4-rep (Rep.~1+3+4+5) reaches $+0.0804$ ($p=0.00330$; excl.\ Plane-7 $+0.0753$, $p=0.01260$). In Panel~(c), \texttt{A2SI}-only truncated strata had $n=5$ (\texttt{DeepSeek}: $0.140$ vs.\ $0.275$), $n=4$ (\texttt{GLM}: $0.163$ vs.\ $0.613$), and $n=8$ (\texttt{Kimi}: $0.063$ vs.\ $0.106$). Across all three strongest models, removing truncated pairs drops near-zero-score high-call tail tasks (\texttt{both\_cap}: $0.006$--$0.078$ score at \$0.67--\$0.69/cell) and, on \texttt{Kimi}, 13 tasks where \texttt{RAW\_TRUE} exhausted 6~CNY at $0.019$ mean score while \texttt{A2SI} reached $0.204$ at \$0.287.}
\end{table}

\vspace{-6pt}
\subsection{Unified v2 Write-Semantics, Probe Coverage, and WAL Crash-Window Audit}
\label{app:write-semantics-audit}

This subsection documents our zero-cost, strictly read-only audit of all 58 settled \code{A2SI\_UNIFIED} (v2) formal cells (\code{receipt.json}, \code{effects.sqlite}, \code{client\_intents.sqlite}, \code{steps.jsonl}, and \code{events.jsonl}) alongside the frozen runtime and provider source trees (\code{unified\_contract\_adapter\_v2.py}, \code{effect\_enforcer.py}, and the pinned \code{r2\_003=True} service catalogs).

\vspace{4pt}\noindent\textbf{All 171 WAL write intents, 58 unconfirmed probes, and 12 \code{ani\_reconcile} calls.}\hspace{0.5em}Across the 58 formal \code{A2SI\_UNIFIED} (v2) cells, 171 distinct write intents reached \code{effects.sqlite}: 154 received clean synchronous provider acknowledgements, executed one adapter probe each (96 confirmed + 58 unconfirmed), and settled to \code{PERSISTED}; 17 failed with deterministic 4xx/business rejections (\code{NOT\_SENT}) before probing and settled directly to \code{REJECTED}; and 0 intents entered \code{APPLIED}, \code{UNKNOWN\_IN\_FLIGHT}, or \code{UNRESOLVED\_ESCALATED} (Table~\ref{tab:app-write-semantics}(a)). The client journal (\code{client\_intents.sqlite}) recorded 245 rows: the same 154 \code{PERSISTED} and 17 \code{REJECTED} intents plus 74 \code{NULL}-state/handle rows corresponding 1-to-1 to pre-WAL \code{TaskGrant} \code{PERMISSION\_DENIED} refusals across the 7 denied tasks. All 12 \code{ani\_reconcile} calls occurred 4.55--193.73\,s \emph{after} the original write had already reached a terminal state (10 already \code{PERSISTED}, 2 already \code{REJECTED}); per \code{EffectLifecycleEnforcer.\_reconcile()}, terminal intents return the cached receipt immediately and triggered 0 additional probes.

In \code{V2EffectLifecycleEnforcer.invoke\_write()}, clean synchronous ACKs run one corroborating probe and then settle to \code{PERSISTED} whenever the probe does not return \code{APPLIED}; consequently, all 58 unconfirmed adapter probes settled to \code{PERSISTED}. Every miss was deterministic across its operation, with zero missing readback handlers: (1)~38/58 (\code{rocketchat\_post\_message}) arose from a payload key mismatch (\code{application\_value.message\_id} vs.\ expected \code{\_id}); (2)~9/58 (\code{rocketchat\_channels\_create}~3, \code{rocketchat\_direct\_message\_create}~3, \code{rocketchat\_message\_send}~3) arose from one-layer envelope unwrapping missing inner \code{application\_value.body.*.\_id}; (3)~9/58 (\code{gitlab\_issue\_create}~4, \code{gitlab\_issue\_delete}~2, \code{gitlab\_wiki\_create}~2, \code{gitlab\_file\_delete}~1) had no operation-specific branch in \code{probe\_service\_effect}; and (4)~2/58 (\code{rocketchat\_room\_owner\_add}~1, \code{plane\_cycle\_transfer\_issues}~1) passed valid parameter aliases (\code{room\_name}/\code{username}, \code{workspace}/\code{project}) not extracted by the probe. Crucially, 57/58 unconfirmed intents already carried native Provider \code{effect\_confirmed=true}; only 1/154 (\code{plane\_cycle\_transfer\_issues}, \code{source\_snapshot\_unavailable}) was unconfirmed on both layers.

\vspace{2pt}\noindent\textbf{Catalog coverage and no-probe terminal semantics.}\hspace{0.5em}Table~\ref{tab:app-write-semantics}(b) maps all 123 callable web-service writes in the frozen \code{r2\_003=True} catalog (matching Table~\ref{tab:app-provider-contracts}: GitLab 61, Plane 20, Rocket.Chat 34, ownCloud 8, plus 3 workspace writes). All 123/123 web writes implement native in-service/sidecar verification, whereas \code{probe\_service\_effect} defines 18/123 (14.63\%) web readback branches plus \code{workspace\_write} (10 web ops + \code{workspace\_write} confirmed in v2, 6 web ops unconfirmed due to the extraction mismatches above, and 2 unexercised: \code{gitlab\_project\_create} and \code{gitlab\_commit\_create}). Across the 58 formal tasks, the 18+1 probed branches cover 161/171 (94.15\%) of dispatched WAL intents (97 confirmed-branch + 64 unconfirmed-branch vs.\ 10 no-branch = 5.85\%). Across all 898 runtime write invocations plus client conflicts (915 including harness argument errors), \code{workspace\_exec} accounts for 567 (63.14\%) and bypasses the WAL; of the 127 no-branch calls, 115 were blocked pre-WAL by \code{TaskGrant}. Conditional \code{If-None-Match: *} PUT is accepted optionally by native ownCloud \code{file\_upload} (0/33 Unified~v2 uploads supplied it) and enforced unconditionally in the separate fault-injection proxy. For any no-probe effect-enforced write in Unified v2, clean sync ACK returns \code{PERSISTED}, deterministic 4xx returns \code{REJECTED}, and ambiguous timeout/disconnect/5xx transitions to \code{UNKNOWN\_IN\_FLIGHT} and expires to \code{UNRESOLVED\_ESCALATED} at the deadline.

\vspace{2pt}\noindent\textbf{WAL crash window and \code{UNRESOLVED\_ESCALATED} epoch exit.}\hspace{0.5em}Frozen source inspection (\code{effect\_enforcer.py}, \code{unified\_contract\_adapter\_v2.py}) confirms two edge-case behaviors shared identically by v1 and v2: (1)~if the process crashes \emph{after} \code{IN\_FLIGHT} commits (\code{PRAGMA synchronous=FULL}) and \emph{before} the request leaves the process, restart recovery (\code{bind()}) never re-dispatches; same-argument retries receive \code{DUPLICATE\_IN\_FLIGHT\_BLOCKED} until \code{reconcile\_deadline\_s} and \code{DUPLICATE\_INTENT\_FINALIZED} (\code{UNRESOLVED\_ESCALATED}) thereafter (different arguments hit \code{LOGICAL\_INTENT\_CONFLICT}); (2)~because \code{TERMINAL} includes \code{UNRESOLVED\_ESCALATED}, once that handle and state are recorded in \code{client\_intents.sqlite}, passing it via \code{new\_intent\_after} legitimately increments \code{epoch} to \code{previous["epoch"] + 1} and unblocks the canonical target. If the crash preceded \code{store.remember()} (leaving \code{handle=NULL, state=NULL} in \code{client\_intents.sqlite}), direct \code{new\_intent\_after} fails with \code{INTENT\_EPOCH\_NOT\_READY} until the caller replays the original arguments once (or calls \code{ani\_reconcile} with a handle from in-process \code{recovered\_handles}) to backfill the client row; no same-session delete/reset primitive exists.

\begin{table}[H]
\centering
\vspace{-4pt}
\caption{Read-only Unified v2 write-semantics and catalog audit (58 \code{A2SI\_UNIFIED} v2 cells; \code{r2\_003=True}).}
\label{tab:app-write-semantics}
\scriptsize
\setlength{\tabcolsep}{2.8pt}
\renewcommand{\arraystretch}{0.95}
\resizebox{\textwidth}{!}{%
\begin{tabular}{@{}llrrrrrr@{}}
\toprule
\multicolumn{8}{@{}l}{\textbf{(a) 171 Dispatched WAL Write Intents: Backend ACK Semantics $\times$ Adapter Probe $\times$ Final Status}} \\
\textbf{Backend ACK Semantics} & \textbf{Adapter Probe} & \textbf{\code{PERSISTED}} & \textbf{\code{APPLIED}} & \textbf{\code{REJECTED}} & \textbf{\code{UNK.}} & \textbf{\code{ESCAL.}} & \textbf{Breakdown / Root Cause} \\
\midrule
Clean sync ACK, native \code{true} & Confirmed & 72 & 0 & 0 & 0 & 0 & Plane 33, ownCloud 33, GitLab 6 \\
Clean sync ACK, native \code{false} & Confirmed & 7 & 0 & 0 & 0 & 0 & \code{gitlab\_file\_create/update} 6, \code{plane\_issue\_create} 1 \\
Clean sync ACK, local file (n/a) & Confirmed & 17 & 0 & 0 & 0 & 0 & \code{workspace\_write} 17 \\
Clean sync ACK, native \code{true} & Unconfirmed & \textbf{57} & 0 & 0 & 0 & 0 & 38 RC key mismatch, 9 RC nesting, 9 no-branch GitLab, 1 RC alias \\
Clean sync ACK, native \code{false} & Unconfirmed & \textbf{1} & 0 & 0 & 0 & 0 & \code{plane\_cycle\_transfer\_issues} 1 (alias mismatch + unverified) \\
Deterministic 4xx / refusal (\code{NOT\_SENT}) & Not probed & 0 & 0 & 17 & 0 & 0 & RC 15, \code{gitlab\_branch\_delete} 1, \code{owncloud\_file\_upload} 1 \\
\midrule
\textbf{Total (all 58 formal cells)} & \textbf{154 / 17} & \textbf{154} & \textbf{0} & \textbf{17} & \textbf{0} & \textbf{0} & \textbf{171 WAL intents (12 post-terminal \code{ani\_reconcile}, 0 probes)} \\
\midrule
\multicolumn{8}{@{}l}{\textbf{(b) Callable Write Catalog (\code{r2\_003=True}) vs.\ Unified v2 Probe Branches and 58-Task Real Invocations}} \\
\textbf{Surface} & \textbf{Catalog R / W} & \textbf{v2 Branches} & \textbf{Conf./Unconf./Unex.} & \textbf{No Branch} & \textbf{WAL Intents} & \textbf{RT+Conf.} & \textbf{All Named Calls} \\
\midrule
GitLab & 62 / 61 & 8 (13.1\%) & 6 / 0 / 2 & 53 & 22 (21P, 1R) & 92 & 100 \\
Plane & 19 / 20 & 3 (15.0\%) & 2 / 1 / 0 & 17 & 35 (35P, 0R) & 35 & 35 \\
Rocket.Chat & 19 / 34 & 5 (14.7\%) & 0 / 5 / 0 & 29 & 63 (48P, 15R) & 124 & 124 \\
ownCloud & 10 / 8 & 2 (25.0\%) & 2 / 0 / 0 & 6 & 34 (33P, 1R) & 56 & 57 \\
\textbf{4 Web Services Total} & \textbf{110 / 123} & \textbf{18 (14.6\%)} & \textbf{10 / 6 / 2} & \textbf{105} & \textbf{154 (137P, 17R)} & \textbf{307} & \textbf{316} \\
Workspace (\code{exec} bypasses WAL) & 5 / 3 & 1 (\code{write}) & 1 / 0 / 0 & 1 (+1 \code{exec}) & 17 (17P, 0R) & 591 & 599 \\
\textbf{All Surfaces Total} & \textbf{115 / 126} & \textbf{19 (15.1\%)} & \textbf{11 / 6 / 2} & \textbf{106 (+1)} & \textbf{171 (154P, 17R)} & \textbf{898} & \textbf{915} \\
\bottomrule
\end{tabular}}
\vspace{-6pt}
\end{table}